\pdfoutput=1
\documentclass[10pt,twocolumn]{article}

\usepackage{icml2027_clean}
\usepackage[utf8]{inputenc}
\usepackage[T1]{fontenc}
\usepackage{amsmath,amssymb,amsthm,mathtools}
\usepackage{graphicx}
\usepackage{booktabs}
\usepackage{multirow}
\usepackage{array}
\usepackage{enumitem}
\usepackage{microtype}

\newtheorem{theorem}{Theorem}
\newtheorem{proposition}{Proposition}

\newcommand{\R}{\mathbb{R}}
\newcommand{\C}{\mathbb{C}}
\newcommand{\SO}{\mathrm{SO}(3)}
\newcommand{\SE}{\mathrm{SE}(3)}
\newcommand{\ip}[2]{\langle #1, #2 \rangle}
\newcommand{\best}[1]{{\bfseries\boldmath #1}}

\begin{document}

\icmltitleblock
  {Mackey-$\mathrm{SE}(3)$-RoPE: A Unitary Geometric Encoding for 3D Attention}
  {\textbf{Heyun Zhang}$^{1,2,*}$ \quad \textbf{Yabo Chen}$^{2,*}$ \quad \textbf{Haibin Huang}$^{2}$ \quad \textbf{Chi Zhang}$^{2}$ \quad \textbf{Yuan Shen}$^{3,\dagger}$ \quad \textbf{Xuelong Li}$^{2,\dagger}$}
  {\normalfont\small $^1$Qiuzhen College, Tsinghua University \quad $^2$Institute of Artificial Intelligence, China Telecom (TeleAI) \\[2pt]
   $^3$Department of Electronic Engineering, Tsinghua University \\[2pt]
   \itshape $^*$Equal contribution. \quad $^\dagger$Corresponding authors.}

\begin{figure*}[!t]
  \centering
  \includegraphics[width=\textwidth]{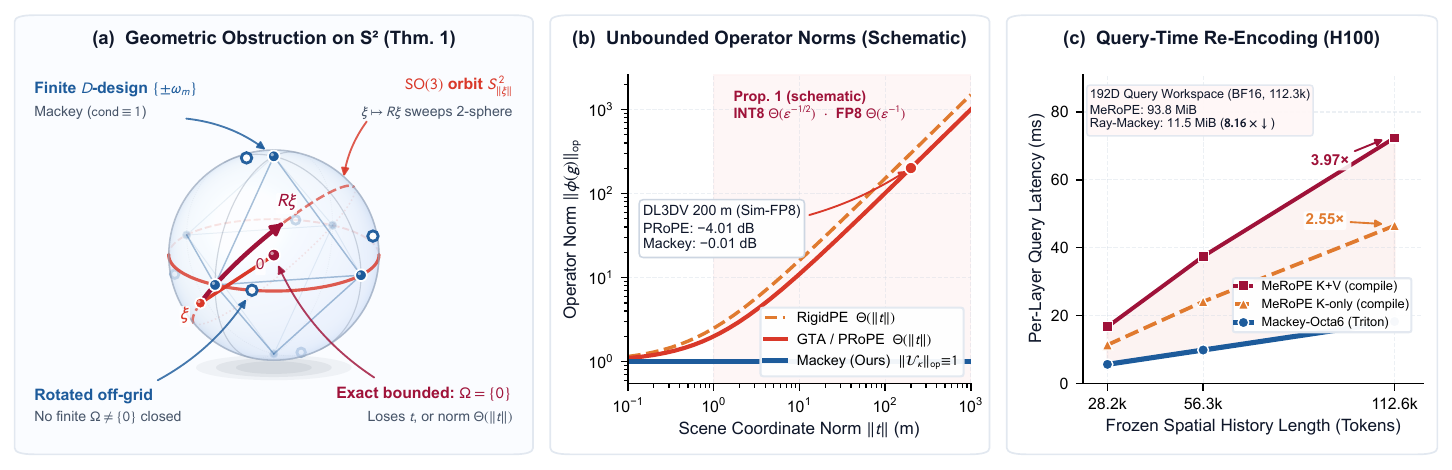}
  \caption{\textbf{Why stable $\mathrm{SE}(3)$ attention is difficult (Theorem~\ref{thm:nogo}).}
\textbf{(a)~Geometric obstruction on $S^2$:} Rotating any non-zero translation frequency $\xi\in\mathbb{R}^3$ sweeps an infinite 2-sphere $S^2_{\|\xi\|}$, so no finite non-zero frequency set $\Omega$ is $\mathrm{SO}(3)$-closed; continuous finite-dimensional pose-separable bilinear encodings with exact left-$\mathrm{SE}(3)$ invariance must therefore either lose translation ($\Omega=\{0\}$) or have query and key operator families that are not uniformly bounded.
\textbf{(b)~Unbounded operator norms (schematic):} Per-token exact-$\mathrm{SE}(3)$ encodings (\textsc{GTA}, \textsc{PRoPE}, \textsc{RigidPE}) consequently incur $\Theta(\|t\|)$ norm growth as scene coordinates expand, crossing FP8/INT8 precision horizons (Proposition~\ref{prop:horizon}) and degrading under low-precision quantization, whereas isometric \textsc{Mackey} stays unit-norm.
\textbf{(c)~Query-time re-encoding (H100):} Bounding norms via query-dependent encoding (\textsc{MeRoPE}) breaks write-once KV caching by re-encoding historical tokens per query, causing query latency and workspace VRAM (inset) to scale with history length.
Together, (a)--(c) illustrate the resulting trade-off: affine per-token exact-$\mathrm{SE}(3)$ encodings grow unboundedly in norm, whereas query-dependent alternatives keep norms bounded by recomputing historical keys per query.}
  \label{fig:impossibility}
\end{figure*}

\begin{abstract}
Encoding relative 3D camera motion in pose-separable bilinear attention faces a fundamental trilemma among (i)~exact left-$\mathrm{SE}(3)$ invariance, (ii)~write-once reusable key--value (KV) caches, and (iii)~uniformly bounded pose-encoding operators. We prove an \emph{asymmetric impossibility theorem} for continuous, translation-dependent kernels with finite-dimensional pose-separable bilinear factorizations. Exact left-$\mathrm{SE}(3)$ invariance forces both the query and key operators to be unbounded over $\mathrm{SE}(3)$. Guided by Mackey's induced unitary representations, we introduce \textbf{Mackey-$\mathrm{SE}(3)$-RoPE}. It discretizes spherical plane waves on centrally symmetric spherical designs and exploits antipodal symmetry to pack complex waves into real-valued vectors. Using spherical quadrature of controllable order, our per-token encoding relaxes (i)~only for continuous $\mathrm{SO}(3)$ rotations while preserving exact global $\mathbb{R}^3$ translation invariance. It supports write-once KV caching with FlashAttention and FP8/INT8 and guarantees exact feature isometry (condition number~$1$). Experiments span camera-controlled video generation, view synthesis, wide-span 3D understanding, and streaming memory. By avoiding query-time re-encoding, Mackey reduces latency and workspace memory for frozen histories relative to query-dependent baselines, with task-dependent in-domain trade-offs. Compared with unbounded per-token encodings, it improves spatial extrapolation and low-precision stability. It also preserves finite predictions on real-world global-coordinate INT8 trajectories and enables zero-shot lifting of pretrained models under coordinate shifts.
\end{abstract}

\section{Introduction}
\label{sec:intro}

Multi-view Transformers, neural renderers, embodied spatial-memory agents, and camera-controlled video generators all rely on encoding relative 3D camera poses inside attention~\citep{miyato2024gta,jin2025lvsm,li2025prope,zhang2025ucpe}. Formally, each camera pose is an element $g = (R, t) \in \SE = \SO \ltimes \R^3$, where $\SE$ is the 3D rigid-motion (Special Euclidean) group combining 3D rotations $R \in \SO$ (the Special Orthogonal group) with 3D translations $t \in \R^3$. Unlike 1D sequence RoPE~\citep{su2024roformer}, where planar rotations are automatically norm-preserving and per-token factorizable, deploying 3D attention in the real world exposes a sharp core problem: \emph{how to simultaneously achieve (i)~exact $\SE$ invariance, (ii)~write-once reusable KV caches (for standard FlashAttention and growing spatial memory), and (iii)~bounded feature norms (for spatial extrapolation and low-precision inference).}

For continuous, finite-dimensional, pose-separable bilinear 3D pose encodings, this difficulty reflects an \textbf{inherent mathematical obstruction}. Figure~\ref{fig:impossibility}(a) illustrates this geometric obstruction in 3D translation-frequency space. A bounded finite-dimensional representation holds at most finitely many spatial frequencies $\Omega \subset \R^3$, yet rotations act on translations in $\SE$ via $\xi \mapsto R\xi$. Because every rotation $R \in \SO$ preserves vector length ($\|R\xi\| = \|\xi\|$) while spanning all 3D orientations continuously, rotating any non-zero frequency $\xi \neq 0$ (red dot and radial line from the origin) moves it across the sphere (dark-red arrow $R\xi$) and sweeps out the entire continuous 2-sphere $S^2_{\|\xi\|}$ of radius $\|\xi\|$ (solid equatorial and dashed geodesic red curves), containing infinitely many distinct frequencies. Thus, no finite non-zero grid is rotation-closed: any discrete frequency set on the sphere (filled blue dots on the light-blue wireframe, illustrating \textsc{Mackey}'s unit-conditioned spherical design $\{\pm\omega_m\}$) rotates off-grid under a generic rotation (hollow blue circles). The only rotation-closed finite set is the trivial origin $\Omega = \{0\}$ (dark-red center dot), which drops translation $t$ altogether; otherwise, an exact left-$\SE$-invariant pose-separable bilinear encoding cannot remain uniformly bounded (with existing degree-1 affine realizations incurring $\Theta(\|t\|)$ operator-norm growth).

Prior work~\citep{qiao2026merope} observed this translation collapse only for symmetric unitary representations, leaving open whether attention could evade it via asymmetric query--key encodings or by bounding only one side (e.g., keeping only keys bounded for KV caching). To settle this question, Theorem~\ref{thm:nogo} (Section~\ref{sec:impossibility}) extends the obstruction to asymmetric pose-separable bilinear kernels: if the kernel is continuous, finite-dimensional, exactly left-$\SE$-invariant, and depends non-trivially on translation, neither the query nor the key operator can remain uniformly bounded over $\SE$.

For translation-dependent kernels, Theorem~\ref{thm:nogo} therefore rules out combining exact left-$\SE$ invariance, finite-dimensional pose-separable bilinear factorization, and uniform operator-norm bounds. First, per-token exact encodings retain~(ii) but violate~(iii) via unbounded norm growth, as illustrated in Figure~\ref{fig:impossibility}(b): as the scene coordinate norm $\|t\|$ expands, the encoding operator norm of affine pose encodings (\textsc{RigidPE}, dashed orange; \textsc{GTA}/\textsc{PRoPE}, solid red) climbs linearly as $\Theta(\|t\|)$, degrading scale generalization and entering the pink-shaded regime beyond the INT8 and FP8 precision horizons (Proposition~\ref{prop:horizon}, analyzed in Section~\ref{sec:impossibility}) where quantization error becomes severe (red marker at $200\,\mathrm{m}$ on \textsc{DL3DV}), whereas isometric \textsc{Mackey} (flat blue line) stays strictly at unit norm across all coordinates. Second, query-dependent encodings (\textsc{MeRoPE}) preserve~(iii) while requiring query-time history re-encoding, as benchmarked on an H100 GPU in Figure~\ref{fig:impossibility}(c): as the frozen spatial history length grows, per-layer query latency climbs steeply for both $K{+}V$ (solid dark-red) and $K$-only (dashed orange) re-encoding, widening the pink-shaded latency gap over write-once \textsc{Mackey} (solid blue), while inflating query workspace VRAM (top-left inset).

\begin{table*}[t]
  \centering
  \caption{\textbf{Key notation for Sections~\ref{sec:impossibility} and~\ref{sec:method}.} See Appendix~\ref{app:notation} (Table~\ref{tab:notation_full}) for the full glossary.}
  \label{tab:sec2_notation}
  \normalsize
  \renewcommand{\arraystretch}{1.16}
  \begin{tabular*}{\textwidth}{@{\extracolsep{\fill}}ll@{}}
    \toprule
    \textbf{Symbol} & \textbf{Meaning} \\
    \midrule
    $g=(R,t)$ & Camera pose with rotation $R\in\SO$ and translation $t\in\R^3$ \\
    $\phi(g),\,\psi(g)$ & Query and key operators, respectively, each in $\C^{d\times r}$ \\
    $\Psi(g_i,g_j)$ & Pairwise kernel $\phi(g_i)^*\psi(g_j)$, with $^*$ denoting the adjoint \\
    $\xi,\,\Omega$ & Translation frequency and the finite set of frequencies in the proof of Theorem~\ref{thm:nogo} \\
    $\kappa,\,\Delta t$ & Frequency magnitude $\kappa=\|\xi\|>0$ for $\xi\ne0$ and displacement $\Delta t=t_j-t_i$ \\
    $\pi_\kappa(g),\,\mathcal U_\kappa(g)$ & Continuous unitary representation and discrete encoder with $\mathcal U_\kappa^*\mathcal U_\kappa=I$ \\
    $\omega_m,\,w_m$ & Direction on the unit sphere and positive quadrature weight at node $m$ \\
    $M,\,M_h$ & Number of nodes and number of antipodal pairs, with $M_h=M/2$ \\
    $L,\,D,\,p$ & Harmonic cutoff, design strength, and local quadrature order $p=D-2L+1$ for $D\ge 2L$ \\
    \bottomrule
  \end{tabular*}
\end{table*}

Thus, for continuous bilinear kernels with non-trivial translation dependence, exact left-$\SE$ invariance is incompatible with finite-dimensional pose-separable factorization and uniformly bounded operators; query-dependent encoders offer one alternative by recomputing historical representations for each query. To retain both~(ii) and~(iii), we draw on harmonic analysis on $\SE$ to propose \textbf{Mackey-$\SE$-RoPE} (Section~\ref{sec:method}), which relaxes~(i) only on continuous $\SO$ rotations via controllable-order spherical quadrature while keeping exact global $\R^3$ translation invariance. Our main contributions are summarized as follows:
\begin{itemize}[leftmargin=1.2em, itemsep=1.2pt, topsep=1.5pt]
  \item We prove that continuous, finite-dimensional, translation-dependent pose-separable bilinear kernels with exact left-$\SE$ invariance have unbounded query and key operators (Theorem~\ref{thm:nogo}), derive stochastic affine FP8/INT8 horizons, and formalize core guarantees in Lean~4.
  \item Spherical-design \textsc{Mackey-$\SE$-RoPE} achieves isometry, exact translation invariance, $\SO$ quadrature bounds, and $1.00\times$ write-once KV width, paired with zero-scratch Triton kernels and camera-ray \texttt{Mackey-Ray}.
  \item Across video, view synthesis, 3D perception, navigation, and memory, we show extrapolation gains, global FP8/INT8 robustness, faster streaming, and zero-shot \textsc{Mackey-T3} shift stability on six pretrained checkpoints.
\end{itemize}

\section{Why Stable \texorpdfstring{$\mathrm{SE}(3)$}{SE(3)} Attention Is Difficult}
\label{sec:impossibility}

Let $G$ be any topological group containing $\SE = \SO \ltimes \R^3$ continuously (such as $\SE$, $\mathrm{Sim}(3)$, or $\mathrm{PGL}(4)$). A per-token factorized attention encoding assigns to each pose $g \in G$ finite-dimensional linear operators $\phi(g), \psi(g) \in \C^{d\times r}$, producing the pairwise geometric kernel
\begin{equation}
  \Psi(g_i, g_j) := \phi(g_i)^* \psi(g_j) \in \C^{r\times r}.
  \label{eq:factorized}
\end{equation}
Exact relative 3D invariance requires left-$G$-invariance: $\Psi(h g_i, h g_j) = \Psi(g_i, g_j)$ for all $h, g_i, g_j \in G$, equivalently $\Psi(g_i, g_j) = \tilde{\Psi}(g_i^{-1}g_j)$. Prior observations noted that symmetric unitary representations of $\SE$ in finite dimensions cannot depend on translation~\citep{qiao2026merope}. The following theorem shows that relaxing symmetry, positive-definiteness, homomorphism structure, and even two-sided boundedness still cannot escape this barrier.

\begin{table*}[t]
  \centering
  \caption{\textbf{3D encoding design space.} For continuous kernels with non-trivial translation dependence, Theorem~\ref{thm:nogo} rules out combining exact left-$\SE$ invariance, finite-dimensional pose-separable bilinear factorization, and uniform operator-norm boundedness ($C_q$: number of query poses requiring history re-encoding; $\Delta t = t_j - t_i$).}
  \label{tab:design_space}
  \footnotesize
  \begin{tabular*}{\textwidth}{@{\extracolsep{\fill}}lccccc@{}}
    \toprule
    \textbf{Method} & \textbf{Per-Token KV} & \textbf{Norm Bounded} & \textbf{3D Symmetry} & \textbf{KV Width} & \textbf{Query Cost} \\
    \midrule
    \textsc{GTA} / \textsc{PRoPE} / \textsc{UCPE} & Yes & No ($\Theta(\|t\|)$) & Exact $\SE$ & $1.00\times$ & $1\times$ \\
    \textsc{RigidPE} & Yes & No ($\Theta(\|t\|)$) & Exact $\SE$ & $1.00\times$ & $1\times$ \\
    \textsc{RayRoPE} / \textsc{WorldRoPE} & No & Yes & Exact / Q-frame & $1.00\times$ & $C_q\times$ \\
    \textsc{MeRoPE} & No & Yes & Exact $\SE$ & $1.00\times$ & $C_q\times$ \\
    \midrule
    \textbf{\textcolor{icmlteal}{\textsc{Mackey}-$\SE$-RoPE}} & \textbf{Yes} & \textbf{Yes ($\mathrm{cond}\equiv 1$)} & \textbf{Exact $\R^3$, $O((\kappa\|\Delta t\|)^p)$ $\SO$} & \textbf{$1.00\times$} & \textbf{$1\times$} \\
    \textbf{\textcolor{icmlteal}{\textsc{Mackey-T3} (0-shot)}} & \textbf{Yes} & \textbf{Yes (variant-dep.)} & \textbf{Exact $\R^3$, local affine rec.\ (Sec.~\ref{sec:t3})} & \textbf{$1.1\text{--}3\times$} & \textbf{$1\times$} \\
    \bottomrule
  \end{tabular*}
  \vspace{-6pt}
\end{table*}

\begin{theorem}[Asymmetric Factorized $\SE$ Impossibility]
\label{thm:nogo}
Let $\phi, \psi : G \to \C^{d\times r}$ induce a continuous, left-$G$-invariant kernel $\Psi(g_i, g_j) = \phi(g_i)^*\psi(g_j) = \tilde{\Psi}(g_i^{-1}g_j)$ on a topological group $G$ containing $\SE$ continuously. If \emph{either} $\phi$ \emph{or} $\psi$ is uniformly bounded in operator norm on $\SE$ ($\sup_{g\in\SE}\|\phi(g)\|_{\mathrm{op}} < \infty$ or $\sup_{g\in\SE}\|\psi(g)\|_{\mathrm{op}} < \infty$), then $\tilde{\Psi}$ is independent of translations:
\begin{equation}
  \tilde{\Psi}(R, t) = \tilde{\Psi}(R, 0) \qquad \forall (R, t) \in \SE.
  \label{eq:nogo}
\end{equation}
Equivalently, any continuous finite-dimensional exact $\SE$-invariant factorized kernel with non-trivial translation dependence must be unbounded on \emph{both} sides: $\sup_{g\in\SE}\|\phi(g)\|_{\mathrm{op}} = \infty$ and $\sup_{g\in\SE}\|\psi(g)\|_{\mathrm{op}} = \infty$.
\end{theorem}

\paragraph{Proof intuition.}
Suppose one side is uniformly bounded on $\SE$, say $\|\phi(g)\|_{\mathrm{op}} \le B$ (the symmetric case of bounded $\psi$ follows by exchanging $\phi$ and $\psi$ via $\Psi(g_i,g_j)^*$). The proof proceeds in three steps. Appendix~\ref{app:notation} lists the proof notation.
\begin{enumerate}[leftmargin=1.3em, itemsep=1pt, topsep=1pt]
  \item \textbf{Boundedness implies unitarizability.} Let $W := \operatorname{span}\{\psi(g)v\}_{g\in\SE}$ and $N := W \cap \bigcap_{h\in\SE} \ker \phi(h)^*$. Discarding key directions invisible to all queries turns left-invariance into a linear action on $V := W/N$ ($\dim V \le d$):
  \begingroup\setlength{\abovedisplayskip}{3pt}\setlength{\belowdisplayskip}{3pt}%
  \begin{align*}
    \rho(h)[\psi(g)v] &:= [\psi(hg)v], \\
    \|[w]\|_V &:= \sup_{g\in\SE}\|\phi(g)^*w\|_2.
  \end{align*}
  \endgroup
  Left-invariance makes $\rho(h)$ well-defined and continuous (from $\Psi$), while quotienting the common kernel makes $\|[w]\|_V < \infty$ a $\rho(\SE)$-invariant norm; thus $\overline{\rho(\SE)} \subset \mathrm{GL}(V)$ is compact and unitarizable by Haar averaging.
  \item \textbf{Rotations act on the translation spectrum.} Because $\rho$ is continuous and unitary on finite-dimensional $V$, restricting it to the normal translation subgroup $\R^3 \trianglelefteq \SE$ decomposes $V$ into at most $d$ distinct spatial frequencies $\Omega \subset \R^3$ ($|\Omega| \le d$). By the semidirect product relation $(R,0)(I,t)(R^{-1},0) = (I, Rt)$, any eigenvector $v$ satisfying $\rho(I,t)v = e^{i\ip{\xi}{t}}v$ maps under $w := \rho(R,0)v$ to $\rho(I,t)w = e^{i\ip{R\xi}{t}}w$, so $R\xi \in \Omega$ for every $R \in \SO$.
  \item \textbf{Spherical orbits collapse $\Omega$ to $\{0\}$.} For any non-zero frequency $\xi \in \R^3 \setminus \{0\}$ with $\kappa := \|\xi\| > 0$, its $\SO$-orbit is the continuous 2-sphere $S^2_\kappa$ (Figure~\ref{fig:impossibility}(a)), which contains infinitely many points and cannot sit inside the finite set $\Omega$. Thus $\Omega \subseteq \{0\}$, so $\rho(I,t) = \mathrm{id}$. Since $C([w]) := \phi(e)^*w$ is well-defined on $V = W/N$, we obtain $\tilde{\Psi}(R,t)v = C(\rho(I,t)[\psi(R,0)v]) = C([\psi(R,0)v]) = \tilde{\Psi}(R,0)v$ (full proof and Lean~4 formalization in Appendix~\ref{app:proofs}).\hfill\qedsymbol
\end{enumerate}

\paragraph{Numerical consequences.}
For any continuous, finite-dimensional, pose-separable bilinear kernel with non-trivial translation dependence, Theorem~\ref{thm:nogo} shows that exact left-$\SE$ invariance forces both per-token operator families to be unbounded (Table~\ref{tab:design_space}). Even on a bounded spatial domain $\|t\|\le T$, existing degree-1 nilpotent-block encodings (\textsc{GTA}, \textsc{PRoPE}, \textsc{UCPE}, \textsc{RigidPE}) incur $\Theta(T)$ operator-norm growth and $\Theta(T^2)$ spectral condition-number growth from their affine translation blocks, forcing large complementary terms to cancel down to $O(1)$ logits for nearby poses and bounded input features. Under an idealized stochastic rounding model with format-dependent relative precision $\varepsilon_{\mathrm{fmt}}$, per-element floating-point error (BF16, block-scaled FP8) grows linearly in $\|t\|$ with horizon $\Theta(\varepsilon_{\mathrm{fmt}}^{-1})$, whereas shared per-token fixed-point quantization (INT8) couples large-norm coordinates into $O(1)$ channels, triggering quadratic $\Theta(\varepsilon_{\mathrm{fmt}}\|t\|^2)$ cancellation and shrinking the usable horizon by a factor $\Theta(\varepsilon_{\mathrm{fmt}}^{1/2})$ to $\Theta(\varepsilon_{\mathrm{fmt}}^{-1/2})$ (Appendix~\ref{app:proofs}, Proposition~\ref{prop:horizon}). Because mathematical norm preservation alone does not guarantee superior downstream accuracy, we evaluate how these horizons interact with strong recentering baselines in Section~\ref{sec:experiments}.

\begin{figure*}[t]
  \centering
  \includegraphics[width=\textwidth]{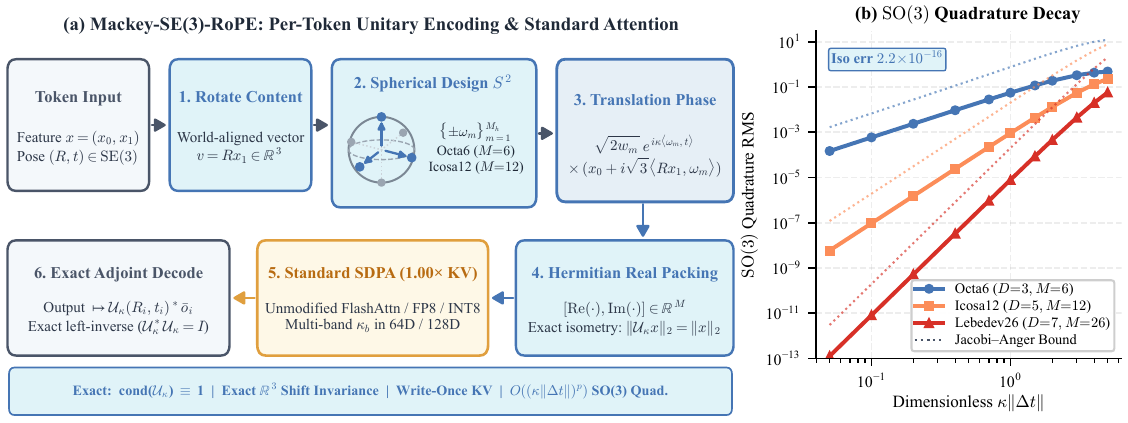}
  \caption{\textbf{Mackey-$\mathrm{SE}(3)$-RoPE architecture and $\mathrm{SO}(3)$ quadrature accuracy.} \textbf{(a)}~Per-token isometric pipeline packing encoded 4D blocks into unexpanded ($1.00\times$-width) KV vectors for unmodified FlashAttention/FP8/INT8, with exact adjoint decoding $\mathcal{U}_\kappa^*$. \textbf{(b)}~FP64 $\mathrm{SO}(3)$ quadrature RMS error (solid) vs.\ exact Jacobi--Anger series bounds (dotted) across \texttt{octa6}, \texttt{icosa12}, and \texttt{lebedev26} (all attaining $2.2\times 10^{-16}$ isometry).}
  \label{fig:method}
  \vspace{-6pt}
\end{figure*}

\paragraph{Summary.}
\textbf{Theorem~\ref{thm:nogo} excludes exact left-$\SE$ invariance for continuous, translation-dependent kernels with finite-dimensional pose-separable bilinear factorizations and uniformly bounded operators.} Architectures whose kernels do not admit such a factorization lie outside its assumptions. Section~\ref{sec:method} retains per-token factorization and exact feature isometry ($\mathcal{U}_\kappa^*\mathcal{U}_\kappa = I$, Table~\ref{tab:sec2_notation}) while replacing exact continuous $\SO$ invariance with an order-$p$ spherical quadrature approximation and keeping global $\R^3$ translation invariance exact.

\section{Mackey-\texorpdfstring{$\mathrm{SE}(3)$}{SE(3)}-RoPE}
\label{sec:method}

By Mackey's imprimitivity theory~\citep{mackey1949imprimitivity,folland2016abstract}, the scalar (helicity-zero) irreducible unitary representations of $\SE$ at frequency $\kappa > 0$ act on the infinite-dimensional Hilbert space $L^2(S^2_\kappa)$. \textbf{Mackey-$\SE$-RoPE} discretizes this continuous representation into a rectangular isometric embedding ($\mathrm{cond}\equiv 1$) that preserves exact global $\R^3$ translation invariance and write-once per-token factorization while approximating $\SO$ equivariance via controllable spherical quadrature (Figure~\ref{fig:method}, Table~\ref{tab:sec2_notation}).

\subsection{Spherical Plane Waves and Real-Valued Packing}
At frequency $\kappa > 0$, the scalar irreducible unitary representation of $\SE$ acts on $f \in L^2(S^2)$ via
\begingroup
\setlength{\abovedisplayskip}{3pt}%
\setlength{\belowdisplayskip}{3pt}%
\setlength{\jot}{1.5pt}%
\begin{equation}
  \big[\pi_\kappa(R, t)\,f\big](\omega) = e^{i\kappa\ip{\omega}{t}}\,f(R^{-1}\omega), \qquad \omega \in S^2.
  \label{eq:mackey_cont}
\end{equation}
We discretize Eq.~\eqref{eq:mackey_cont} via the four-step encoding pipeline in Figure~\ref{fig:method}(a) (Steps~1--4). Restricting to degree $L=1$, each $4\text{D}$ feature slice $x = (x_0, x_1) \in \R \oplus \R^3$ first rotates its vector component into the world-aligned vector $R x_1$ (Figure~\ref{fig:method}(a),~Step~1), mapping to the antipodally conjugate-symmetric spherical function
\begin{equation}
\begin{aligned}
  f_{R,x}(\omega) &:= x_0 + i\sqrt{3}\,\ip{R x_1}{\omega}, \\
  f_{R,x}(-\omega) &= \overline{f_{R,x}(\omega)}, \qquad \omega \in S^2.
\end{aligned}
  \label{eq:f_rx}
\end{equation}
Next, we sample $S^2$ with a centrally symmetric spherical $D$-design (or antipodal cubature rule) $\{(\omega_m, w_m)\}_{m=1}^M \subset S^2$ of strength $D \ge 2L$ (Figure~\ref{fig:method}(a),~Step~2), satisfying
\begin{equation}
\begin{aligned}
  \omega_{m+M_h} &= -\omega_m, &\qquad M_h &= M/2, \\
  w_{m+M_h} &= w_m > 0, &\qquad \sum_{m=1}^M w_m &= 1,
\end{aligned}
  \label{eq:design_cond}
\end{equation}
with antipodal pairs indexed by $m = 1,\dots,M_h$. By antipodal symmetry, evaluating $f_{R,x}$ from Eq.~\eqref{eq:f_rx} on the $M_h$ hemisphere nodes with scaling factors $\sqrt{2w_m}$ and applying the translation phase $e^{i\kappa\ip{\omega_m}{t}}$ (Figure~\ref{fig:method}(a),~Step~3) yields complex coordinates $z \in \C^{M_h}$,
\begin{equation}
\begin{aligned}
  z_m(R, t, x)
  &:= \sqrt{2w_m}\,e^{i\kappa\ip{\omega_m}{t}} \\
  &\quad \times \big(x_0 + i\sqrt{3}\ip{R x_1}{\omega_m}\big),
\end{aligned}
  \label{eq:mackey_op}
\end{equation}
\endgroup
for $m = 1,\dots,M_h$. Packing $z$ into real coordinates $\mathcal{U}_\kappa(R,t)\,x := [\operatorname{Re}(z), \operatorname{Im}(z)] \in \R^M$ (Figure~\ref{fig:method}(a),~Step~4) defines a real isometric embedding $\mathcal{U}_\kappa(R,t) \in \R^{M\times 4}$ whose real dot products equal $\operatorname{Re}\ip{\cdot}{\cdot}_{\C^{M_h}}$ and whose left-inverse real adjoint is its transpose $\mathcal{U}_\kappa^* = \mathcal{U}_\kappa^\top$. For $L=1$, the Delsarte--Goethals--Seidel bound~\citep{delsarte1977spherical,bannai1980tight,bannai1981uniqueness} yields the tight designs \texttt{octa6} ($D\!=\!3, M\!=\!6$, $4\text{D}\!\to\!6\text{D}$) and \texttt{icosa12} ($D\!=\!5, M\!=\!12$, $4\text{D}\!\to\!12\text{D}$; Table~\ref{tab:notation_full}), alongside weighted Lebedev cubature rules~\citep{lebedev1976quadratures} (e.g., \texttt{lebedev26}: $D\!=\!7, M\!=\!26, p\!=\!6$).

\begin{figure*}[t]
  \centering
  \includegraphics[width=\textwidth]{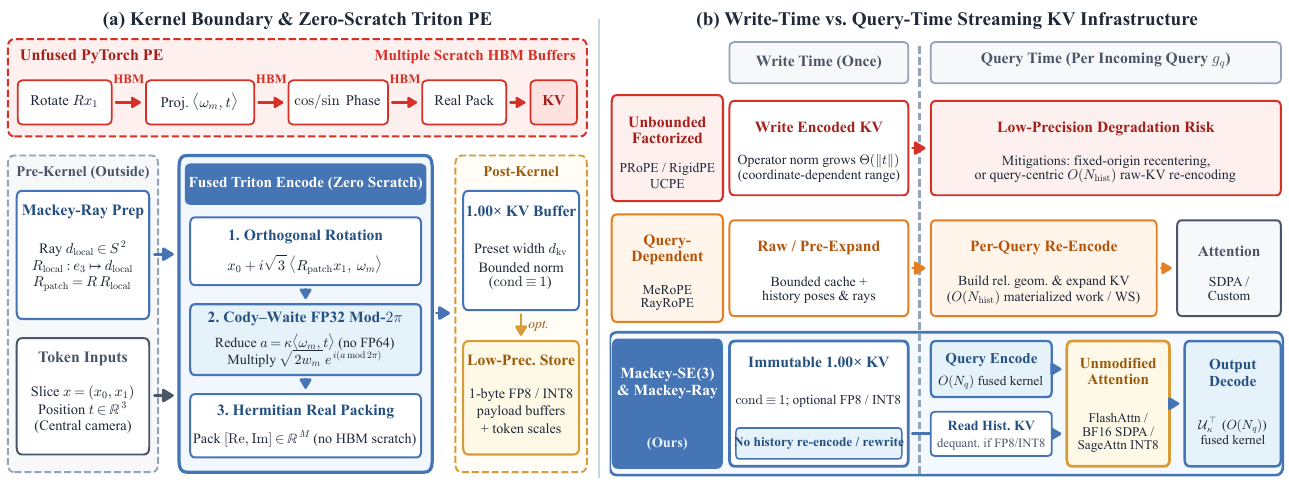}
  \vspace{-4pt}
  \caption{\textbf{GPU systems and streaming KV infrastructure of \texttt{Mackey-Ray} and fused Triton positional encoding.} \textbf{(a)}~\emph{Kernel-level HBM flow:} patch-ray orientation $R_{\mathrm{patch},i}=R_i R_{\mathrm{local},i}$ is prepared outside the positional-encoding kernel; unlike unfused PyTorch, which writes intermediate scratch tensors to HBM, our fused Triton kernel performs rotation, two-step FP32 Cody--Waite modulo-$2\pi$ reduction, and Hermitian packing with zero scratch HBM allocations prior to optional low-precision KV storage. \textbf{(b)}~\emph{Write-time vs.\ query-time streaming KV:} query-independent factorization keeps encoded historical KV buffers immutable (no history re-encoding or rewrite) while isometry bounds activation range; attention reads historical KV (dequantizing if stored in 1-byte FP8/INT8), whereas extra pose encoding and output decoding scale only as $O(N_q)$.}
  \label{fig:infra}
  \vspace{-4pt}
\end{figure*}

\begin{theorem}[Properties of Mackey-$\SE$-RoPE]
\label{thm:mackey}
Let $\{(\omega_m, w_m)\}_{m=1}^M$ be a centrally symmetric spherical $D$-design (or positive-weight antipodal cubature rule) with $D \ge 2L$. For the real-packed operator $\mathcal{U}_\kappa(R,t): \R^{(L+1)^2}\to\R^M$ (Eq.~\eqref{eq:mackey_op} for $L=1$):
\begingroup
\setlength{\abovedisplayskip}{2.5pt}%
\setlength{\belowdisplayskip}{2.5pt}%
\setlength{\jot}{1.5pt}%
\begin{enumerate}[leftmargin=1.15em, itemsep=0.5pt, topsep=1pt]
  \item \textbf{Exact Feature Isometry:} $\mathcal{U}_\kappa(R,t)^\top\mathcal{U}_\kappa(R,t) = I$ (real adjoint $\mathcal{U}_\kappa^* = \mathcal{U}_\kappa^\top$) and $\|\mathcal{U}_\kappa(R,t)x\|_2 = \|x\|_2$ ($\mathrm{cond}\equiv 1$) for all $(R,t)\in\SE$.
  \item \textbf{Exact Global $\R^3$ Translation Invariance:} For every global shift $t_0 \in \R^3$, $\ip{\mathcal{U}_\kappa(R_i, t_i+t_0)q_i}{\mathcal{U}_\kappa(R_j, t_j+t_0)k_j} = \ip{\mathcal{U}_\kappa(R_i, t_i)q_i}{\mathcal{U}_\kappa(R_j, t_j)k_j}$ identically.
  \item \textbf{First-Order Linear $\SE$ Recovery ($L=1$):} With $\Delta t = t_j - t_i$, as $\kappa\|\Delta t\|\to 0$,
  \begin{equation}
  \begin{aligned}
    &\ip{\mathcal{U}_\kappa(g_i)q_i}{\mathcal{U}_\kappa(g_j)k_j}
    \!=\! q_{i,0}k_{j,0} \!+\! \ip{R_i q_{i,1}}{R_j k_{j,1}} \\
    &\;\;-\tfrac{\kappa}{\sqrt{3}}\big(q_{i,0}\ip{R_j k_{j,1}}{\Delta t} - k_{j,0}\ip{R_i q_{i,1}}{\Delta t}\big) \\
    &\;\;+ O(\kappa^2\|\Delta t\|^2).
  \end{aligned}
  \label{eq:first_order}
  \end{equation}
  \item \textbf{Order-$p$ $\SO$ Quadrature Convergence:} Denoting the continuous $\SE$-invariant Mackey inner product of $(q_i, k_j)$ by $\mathcal{I}_\kappa(g_i^{-1}g_j)$ and $p := D - 2L + 1$ ($p=2$ for \texttt{octa6}, $p=4$ for \texttt{icosa12}),
  \begin{equation}
  \begin{aligned}
    &\big|\ip{\mathcal{U}_\kappa(g_i)q_i}{\mathcal{U}_\kappa(g_j)k_j} - \mathcal{I}_\kappa(g_i^{-1}g_j)\big| \\
    &\qquad \le \tfrac{2e}{e-1}\|q_i\|_2\|k_j\|_2\left(\tfrac{e\kappa\|\Delta t\|}{2p}\right)^{\!p}
  \end{aligned}
  \label{eq:jacobi_anger}
  \end{equation}
  uniformly for $\kappa\|\Delta t\| \le 2p/e$.
\end{enumerate}
\endgroup
\end{theorem}

\subsection{Standard Attention Integration and Presets}
Because each band expands $4\text{D}\!\to\!6\text{D}/12\text{D}$, we set $d_{\mathrm{in}}\!<\!d_{\mathrm{kv}}$ so log-spaced bands $\kappa_b \in [\kappa_{\min}, \kappa_{\max}]$ fill standard $d_{\mathrm{kv}} \in \{64, 128, 192\}$---\textbf{zero KV expansion} ($1.00\times$ width; SDPA scale $1/\sqrt{d_{\mathrm{in}}}$); $64\text{D}$ presets ($+4\text{D}$ passthrough, $d_{\mathrm{in}}\!\to\!d_{\mathrm{kv}}$):
\begin{itemize}[leftmargin=0.95em, itemsep=0.5pt, topsep=1pt]
  \item \texttt{Octa6-M64}: $10$\,\texttt{octa6} bands ($44\!\to\!64$);
  \item \texttt{Adaptive-4O3I}: $4$\,\texttt{octa6} $+$ $3$\,\texttt{icosa12} ($32\!\to\!64$);
  \item \texttt{Icosa12-M64}: $5$\,\texttt{icosa12} bands ($24\!\to\!64$).
\end{itemize}
Queries, keys, and values are encoded independently once per token (Figure~\ref{fig:method}(a), Steps~1--4), passed to unmodified FlashAttention~\citep{shah2024flashattention3}, 1-byte FP8 KV storage with BF16 SDPA, or \textsc{SageAttention} INT8 kernels~\citep{zhang2025sageattention,zhang2025sageattention2} (Step~5), and the resulting attention outputs are decoded via the exact left-inverse adjoint $\mathcal{U}(g_i)^*$ (Step~6).

\subsection{Ray Extension (\texttt{Mackey-Ray}) and GPU Systems Design}
\label{sec:systems_design}

To handle calibrated cameras with diverse intrinsics or lens distortion while realizing the systems benefits of bounded per-token encoding, we pair an orthogonal patch-ray extension (\texttt{Mackey-Ray}) with zero-scratch fused Triton positional-encoding kernels (Figure~\ref{fig:infra}).

\paragraph{Patch-ray orientation (\texttt{Mackey-Ray}).}
Camera-level poses $(R_i, t_i) \in \SE$ (camera-to-world) share one orientation across every patch in a frame, whereas varying focal lengths, wide-angle optics, or fisheye lenses require per-patch viewing geometry. For any calibrated central camera with shared origin $t_i$, each patch unprojects to a local unit viewing ray $d_{\mathrm{local},i} \in S^2$ in camera coordinates. Following the minimal-rotation ray-frame construction of \textsc{MeRoPE}~\citep{qiao2026merope} and \textsc{RigidPE}~\citep{guo2026rigidpe}, \texttt{Mackey-Ray} (evaluated as the \textsc{Ray-Mackey} video adapter in Section~\ref{sec:exp_normal}) consumes these rays directly without assuming a specific intrinsic model: it aligns the optical axis $e_3 = (0,0,1)^\top$ to $d_{\mathrm{local},i}$ via a minimal rotation $R_{\mathrm{local},i} \in \SO$ (with a fixed $180^\circ$ branch at $d_{\mathrm{local},i} = -e_3$) and composes it with the camera rotation,
\begin{equation}
  R_{\mathrm{patch},i} := R_i\,R_{\mathrm{local},i} \in \SO.
  \label{eq:mackey_ray}
\end{equation}
Evaluating Eq.~\eqref{eq:f_rx} at the per-token pose $g_i = (R_{\mathrm{patch},i}, t_i)$ couples camera motion and relative viewing directions through $R_{\mathrm{patch},i}^\top R_{\mathrm{patch},j} = R_{\mathrm{local},i}^\top (R_i^\top R_j) R_{\mathrm{local},j}$. Since $R_{\mathrm{patch},i}$ remains orthogonal, Theorem~\ref{thm:mackey} applies directly to $g_i$: exact-arithmetic isometry ($\mathrm{cond}\equiv 1$), global $\R^3$ translation invariance, and the $\SO$ quadrature bound all hold without increasing the KV width of the chosen preset.

\paragraph{Zero-scratch fused Triton kernels.}
Unfused PyTorch implementations of Eqs.~\eqref{eq:f_rx}--\eqref{eq:mackey_op} separate vector rotation, phase projection $\ip{\omega_m}{t}$, trigonometric evaluation, and real packing across multiple launches, streaming intermediate scratch tensors through GPU HBM (Figure~\ref{fig:infra}(a)). Encoding and adjoint decoding each run as a single fused Triton kernel with \textbf{zero scratch HBM allocations}. On H100 across $N=256\text{--}32{,}768$, the fused \textsc{Mackey-Icosa12} standalone operator runs $10.4\text{--}22.6\times$ faster than unfused PyTorch and $5.96\text{--}10.89\times$ faster than official PyTorch \textsc{PRoPE} (Table~\ref{tab:supp_cast_latency}). To maintain FP32 trigonometric accuracy at large phase arguments $a = \kappa\ip{\omega_m}{t}$ without FP64 overhead, the kernel reduces $a$ modulo $2\pi$ in FP32 via a two-step Cody--Waite split~\citep{cody1980software} ($\mathrm{TWO\_PI\_HI}=6.28125$, $\mathrm{TWO\_PI\_LO}=2\pi-6.28125$), keeping $\cos/\sin$ reduction error around $5.2\times 10^{-7}$ for $|a|\le 30{,}000$ (separate from FP64$\to$FP32 coordinate input rounding; Appendix~\ref{app:proofs}).

\paragraph{Write-once streaming KV infrastructure.}
Query-independent factorization keeps encoded historical KV buffers immutable across future queries, while isometry prevents coordinate-driven norm growth under low-precision storage (Figure~\ref{fig:infra}(b)). Historical keys and values across $N_{\mathrm{hist}}$ tokens are encoded once at write time---optionally stored as 1-byte FP8 or INT8 payloads with per-token scales---requiring no history re-encoding or rewrite at query time. Attention reads these immutable buffers (dequantized for BF16 SDPA when stored in low precision), while query encoding and output decoding scale only as $O(N_q)$ with the $N_q$ incoming query tokens. In contrast, query-dependent encodings (\textsc{MeRoPE}, \textsc{RayRoPE}) materialize query-conditioned historical representations over all $N_{\mathrm{hist}}$ tokens per query, whereas unbounded factorized encodings (\textsc{PRoPE}, \textsc{RigidPE}, \textsc{UCPE}) carry coordinate-dependent dynamic ranges that degrade under low precision unless a fixed local origin is available or cached raw KV is re-encoded per query. On H100 with $\approx 112\text{k}$ frozen history tokens, fused Triton \textsc{Mackey-Octa6} runs $2.55\times$ faster than \texttt{torch.compile} K-only \textsc{MeRoPE} and $3.97\times$ faster than K+V \textsc{MeRoPE}; likewise, our $192\text{D}$ \textsc{Ray-Mackey} adapter (using unfused query sub-ops) reduces incremental BF16 query workspace by $8.16\times$ ($11.5$ vs.\ $93.8\,\text{MiB}$; $-37.4\%$ in FP8/INT8) at comparable estimated 30-layer-amortized latency ($0.96\text{--}1.01\times$; $1.36\text{--}1.54\times$ standalone; Section~\ref{sec:exp_memory}, Table~\ref{tab:supp_fair_2x3}).

\section{Experiments}
\label{sec:experiments}

\begin{figure*}[t]
  \centering
  \includegraphics[width=\textwidth]{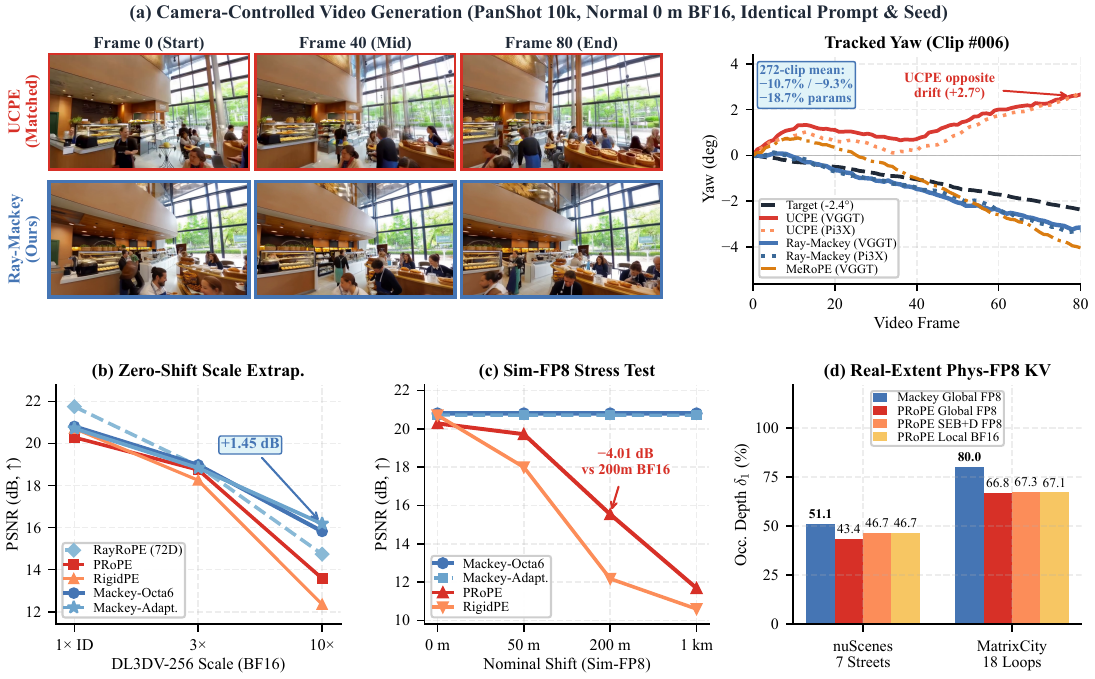}
  \caption{\textbf{Overview of Mackey-$\mathrm{SE}(3)$-RoPE across video generation, geometric generalization, and low-precision stability.} \textbf{(a)}~Single-clip \textsc{PanShot} frames and tracked yaw (Clip~\#006, identical prompt and seed): \textsc{UCPE} drifts opposite to the target trajectory, whereas \textsc{Ray-Mackey} tracks closely with $18.7\%$ fewer adapter parameters. The yaw curve overlays our local \textsc{MeRoPE} reproduction (VGGT), and the inset summarizes \textsc{Ray-Mackey} versus \textsc{UCPE} across all $272$ clips. \textbf{(b)}~Zero-shift BF16 scale extrapolation on \textsc{DL3DV-256} (single seed; \textsc{Mackey-Adaptive} gains $+1.45\,\mathrm{dB}$ over \textsc{RayRoPE} at $10\times$ scale). \textbf{(c)}~Controlled \textsc{DL3DV-256} simulated FP8 world-origin shift stress test ($99$ scenes, single seed), plotting absolute PSNR under simulated FP8 with callouts showing the loss relative to BF16 at the same offset ($\mathrm{PSNR}_{\mathrm{FP8}}-\mathrm{PSNR}_{\mathrm{BF16}}$). \textbf{(d)}~Zero-shift wide-span occluded depth ($\delta_1\%$, mean over seeds and folds) under physical FP8 KV storage on \textsc{nuScenes} and held-out \textsc{MatrixCity} loops.}
  \label{fig:teaser}
\end{figure*}

Sections~\ref{sec:impossibility} and~\ref{sec:method} establish that continuous, translation-dependent, pose-separable bilinear kernels cannot simultaneously achieve exact left-$\SE$ invariance, finite-dimensional per-token factorization, and uniformly bounded operators. \textsc{Mackey-$\SE$-RoPE} addresses this trilemma by preserving exact feature isometry ($\mathrm{cond}\equiv 1$), exact global $\R^3$ translation invariance, and write-once KV factorization at standard per-head widths ($1.00\times$ relative to unmodified attention) while relaxing continuous $\SO$ invariance to a controlled spherical-design quadrature error, paired with zero-scratch fused Triton kernels.

We design our experiments to test each resulting capability and trade-off in turn. Section~\ref{sec:exp_normal} first asks whether exact isometry and unexpanded KV widths incur a fidelity or capacity penalty on standard BF16 video generation and novel-view synthesis. Section~\ref{sec:exp_gen} then separates genuine cross-dataset transfer and real camera motion from uniform coordinate rescaling. Section~\ref{sec:exp_lowprec} tests how the precision behavior analyzed in Proposition~\ref{prop:horizon} manifests under physical FP8 KV storage and real \textsc{SageAttention} INT8 inference across wide-span outdoor driving, city loops, and campus robot navigation without artificial offsets. Section~\ref{sec:exp_memory} evaluates the write-once streaming memory and efficiency trade-offs in Figure~\ref{fig:infra}(b) against query-dependent re-encoding. Finally, Section~\ref{sec:exp_fourier} ablates $\SO$-coupled spherical harmonics against matched generic Fourier features to verify the source of geometric generalization, and Section~\ref{sec:t3} evaluates zero-shot retrofitting (\textsc{Mackey-T3}) on frozen pretrained models. Complete tables, qualitative stress tests, and statistical analyses appear in Appendices~\ref{app:proofs}--\ref{app:cast_nav}.

\subsection{Standard 3D Attention Tasks}
\label{sec:exp_normal}

Before examining scale shifts or low-precision quantization, we evaluate whether enforcing exact feature isometry and standard write-once KV widths sacrifices quality or parameter efficiency on ordinary BF16 tasks (Table~\ref{tab:normal_tasks}).

\begin{table}[t]
  \centering
  \caption{\textbf{Standard 3D benchmarks under normal BF16 coordinates.} \textbf{A:} Matched replacement of the write-once \textsc{UCPE} camera adapter and a local query-dependent \textsc{MeRoPE} reproduction (extended to $192$ dimensions without VGGT-$\Omega$, not directly ranked against its original paper) on frozen \textsc{Wan2.1-T2V-1.3B} (\textsc{PanShot}, $272$ test clips, single-head $192$-dimensional adapter KV cache, single seed; lower camera error is better; \textbf{bold}: overall best, \underline{underline}: best write-once KV). \textbf{B:} Four-view \textsc{LVSM-Base} novel-view synthesis on \textsc{DL3DV-256} ($99$ test scenes, single seed) across $1\times$ in-domain, $3\times$, and $10\times$ coordinate scales (PSNR in dB, higher is better; SSIM and LPIPS in Appendix~\ref{app:dl3dv}).}
  \label{tab:normal_tasks}
  \footnotesize
  \setlength{\tabcolsep}{2.2pt}
  \resizebox{\columnwidth}{!}{%
  \begin{tabular}{@{}lcccc@{}}
    \toprule
    \multicolumn{5}{@{}l}{\textbf{A. PanShot Camera-Controlled Video ($272$ Clips, $\downarrow$)}} \\\addlinespace[2pt]
    \textbf{Camera Adapter} & \textbf{Parameters$\downarrow$} & \textbf{KV Cache} & \textbf{VGGT CamMC} & \textbf{Pi3X CamMC} \\
    \midrule
    \textsc{UCPE} (reference) & $35.45\text{M}$ & Write-once & $26.19$ & $25.91$ \\
    \textbf{\textcolor{icmlteal}{\textsc{Ray-Mackey} (ours)}} & \best{$28.81\text{M}$} & Write-once & \underline{$23.39$} & \underline{$23.49$} \\
    \emph{Change vs.\ \textup{\textsc{UCPE}}} & \emph{$-18.7\%$} & \emph{$1.00\times$ width} & \emph{$-10.7\%$} & \emph{$-9.3\%$} \\
    \midrule
    \textsc{MeRoPE} (local) & $35.45\text{M}$ & Re-encoded & \best{$21.96$} & \best{$21.23$} \\
    \midrule
    \multicolumn{5}{@{}l}{\textbf{B. DL3DV-256 Novel-View Synthesis (PSNR$\uparrow$, $99$ Scenes)}} \\\addlinespace[2pt]
    \textbf{Method (Parameters / KV Width)} & \textbf{$1\times$ In-Domain} & \textbf{$3\times$ Scale} & \textbf{$10\times$ Scale} & \textbf{Change at $10\times$} \\
    \midrule
    \textsc{PRoPE} ($94.1\text{M}$ / $64$) & $20.29$ & $18.74$ & $13.58$ & $-6.71$ \\
    \textsc{RigidPE} ($92.3\text{M}$ / $60$) & $20.71$ & $18.25$ & $12.35$ & $-8.36$ \\
    \textsc{RayRoPE} (official, $97.7\text{M}$ / $72$) & \best{$21.75$} & $18.92$ & $14.73$ & $-7.02$ \\
    \textbf{\textcolor{icmlteal}{\textsc{Mackey-Octa6}}} ($85.3\text{M}$ / $64$) & $20.81$ & \best{$18.98$} & $15.82$ & $-4.99$ \\
    \textbf{\textcolor{icmlteal}{\textsc{Mackey-Adaptive}}} ($79.9\text{M}$ / $64$) & $20.72$ & $18.83$ & $16.18$ & $-4.53$ \\
    \textbf{\textcolor{icmlteal}{\textsc{Mackey-Icosa12}}} ($76.4\text{M}$ / $64$) & $20.28$ & $18.66$ & \best{$16.20$} & \best{$-4.09$} \\
    \bottomrule
  \end{tabular}}
\end{table}

\paragraph{Camera-controlled video generation (\textsc{PanShot}).}
This experiment tests whether our patch-ray encoding (\textsc{Ray-Mackey}) can serve as a drop-in replacement for an existing write-once camera adapter without losing trajectory control or increasing adapter size. On a frozen \textsc{Wan2.1-T2V-1.3B} video backbone~\citep{wan2025}, we replace the single-head, $192$-dimensional \textsc{UCPE} camera adapter with \textsc{Ray-Mackey} and with a local reproduction of query-dependent \textsc{MeRoPE}~\citep{qiao2026merope} (extended to $192$ dimensions without VGGT-$\Omega$). All three adapters are trained for $10{,}000$ steps under an identical budget (single seed) and evaluated on the $272$-clip jitter-filtered \textsc{PanShot} test set using two pose estimators, \textsc{VGGT}~\citep{wang2025vggt} and \textsc{Pi3X}~\citep{wang2025pi3}, reporting camera motion control error (CamMC, lower is better).

Comparing the \textsc{Ray-Mackey} and \textsc{UCPE} rows in Table~\ref{tab:normal_tasks}A directly contrasts two write-once adapters sharing the same $192$-dimensional KV cache width. \textsc{Ray-Mackey} reduces adapter parameters by \textbf{$18.7\%$} ($28.81\text{M}$ versus $35.45\text{M}$) while lowering CamMC by \textbf{$10.7\%$} under \textsc{VGGT} ($23.39$ versus $26.19$) and \textbf{$9.3\%$} under \textsc{Pi3X} ($23.49$ versus $25.91$). Across all $272$ clips, $45$-source clustered $95\%$ confidence intervals favor \textsc{Ray-Mackey} on all six rotation, translation, and combined camera metrics. On the $139$-clip contact-free sensitivity subset, all six point estimates continue to favor \textsc{Ray-Mackey}, though only \textsc{Pi3X} rotation error remains statistically significant after Holm correction; on the $40$-clip diagnostic subset with unseen training sources, the VGGT CamMC margin narrows to $+0.45\%$ (not statistically significant, with translation error reversing direction; Figure~\ref{fig:teaser}(a) and Appendix~\ref{app:panshot}).

Comparing the \textsc{Ray-Mackey} and local \textsc{MeRoPE} rows in Table~\ref{tab:normal_tasks}A then highlights the quality--caching trade-off against query-dependent re-encoding. Using $35.45\text{M}$ parameters and per-query KV re-encoding, \textsc{MeRoPE} reaches lower full-set CamMC ($21.96$ \textsc{VGGT}, $21.23$ \textsc{Pi3X}; the $45$-source $95\%$ confidence interval on \textsc{MeRoPE} minus \textsc{Ray-Mackey} crosses zero for \textsc{VGGT} and excludes zero for \textsc{Pi3X}). Within the write-once KV regime, however, \textsc{Ray-Mackey} clearly improves both camera accuracy and parameter efficiency over \textsc{UCPE} while avoiding query-time history re-encoding (Section~\ref{sec:exp_memory}).

\paragraph{Multi-view novel-view synthesis and scale extrapolation (\textsc{DL3DV-256}).}
We next examine whether isometric multi-band encoding preserves standard feed-forward reconstruction quality while resisting degradation as scene coordinates expand. We train four-view \textsc{LVSM-Base} models~\citep{jin2025lvsm} on \textsc{DL3DV-10K}~\citep{ling2024dl3dv} for $18{,}000$ steps (single seed) and evaluate Peak Signal-to-Noise Ratio (PSNR, higher is better) across $99$ held-out scenes at $1\times$ in-domain scale as well as $3\times$ and $10\times$ coordinate scaling (Table~\ref{tab:normal_tasks}B and Figure~\ref{fig:teaser}(b)).

Comparing the three \textsc{Mackey} rows against the write-once baselines (\textsc{PRoPE} and \textsc{RigidPE}) in the $1\times$ In-Domain column shows that \textsc{Mackey-Octa6} ($20.81\,\mathrm{dB}$) and \textsc{Mackey-Adaptive} ($20.72\,\mathrm{dB}$) achieve slightly higher PSNR point estimates than \textsc{PRoPE} ($20.29\,\mathrm{dB}$) and \textsc{RigidPE} ($20.71\,\mathrm{dB}$) using fewer parameters ($7.0\text{--}8.8\text{M}$ fewer for \textsc{Mackey-Octa6} and $12.4\text{--}14.2\text{M}$ fewer for \textsc{Mackey-Adaptive}), whereas \textsc{Mackey-Icosa12} ($20.28\,\mathrm{dB}$, $76.4\text{M}$ parameters) trades a slight in-domain reduction for higher quadrature order. Comparing all rows across the $1\times$, $3\times$, and $10\times$ columns reveals the divergence under scale expansion: official query-dependent \textsc{RayRoPE} (with $97.7\text{M}$ parameters and a wider $72$-dimensional KV cache) retains the highest $1\times$ fidelity ($21.75\,\mathrm{dB}$), yet loses $7.02\,\mathrm{dB}$ at $10\times$ scale ($14.73\,\mathrm{dB}$), while \textsc{PRoPE} and \textsc{RigidPE} drop by $6.71\,\mathrm{dB}$ and $8.36\,\mathrm{dB}$. In contrast, \textsc{Mackey-Octa6} leads at $3\times$ scale ($18.98\,\mathrm{dB}$), and all three \textsc{Mackey} variants surpass \textsc{RayRoPE} at $10\times$ scale, with \textsc{Mackey-Adaptive} ($16.18\,\mathrm{dB}$, a $4.53\,\mathrm{dB}$ drop) and \textsc{Mackey-Icosa12} ($16.20\,\mathrm{dB}$, a $4.09\,\mathrm{dB}$ drop) outperforming \textsc{RayRoPE} by $+1.45\,\mathrm{dB}$ and $+1.47\,\mathrm{dB}$. Taken together, Table~\ref{tab:normal_tasks}A--B show that \textsc{Mackey-$\SE$-RoPE} remains competitive with or stronger than write-once baselines under normal BF16 coordinates with fewer parameters, while curbing severe scale-extrapolation collapse.

\subsection{Geometric Generalization}
\label{sec:exp_gen}

\begin{figure*}[t]
  \centering
  \includegraphics[width=\textwidth]{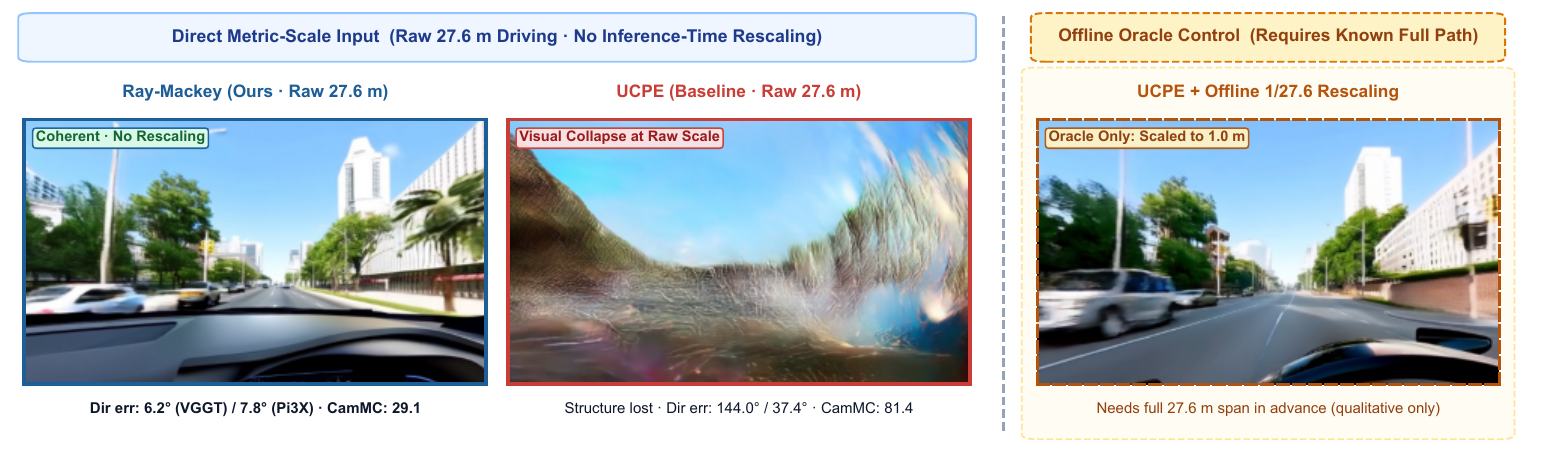}
  \vspace{-4pt}
  \caption{\textbf{Zero-shot real metric-scale driving without inference-time rescaling (\textsc{nuScenes-mini} \texttt{scene-0757}, $27.6\,\mathrm{m}$, frame~60, BF16; single generation, seed variability not assessed).} \textbf{Left (\textsc{Ray-Mackey}, raw metric input):} preserves street structure and forward heading without rescaling ($6.2^\circ$ \textsc{VGGT} and $7.8^\circ$ \textsc{Pi3X} direction error; CamMC $29.06$ and $28.87$; visual coherence and heading do not by themselves certify true metric amplitude). \textbf{Middle (\textsc{UCPE}, raw metric input):} collapses visually at metric scale ($144.0^\circ$ \textsc{VGGT} versus $37.4^\circ$ \textsc{Pi3X} direction error; CamMC $81.41$ and $43.63$). \textbf{Right (offline oracle control):} rescaling \textsc{UCPE}'s trajectory by $1/27.6$ to $1.0\,\mathrm{m}$ visually restores street structure (qualitative reference only), indicating trajectory-scale sensitivity when full path length is known in advance. Full results across all eight raw \textsc{nuScenes-mini} trajectories ($27.6\text{--}251.8\,\mathrm{m}$), including long-drive direction reversals, appear in Table~\ref{tab:supp_nusc_vid} and Appendix~\ref{app:nusc_video} (Figure~\ref{fig:supp_nusc_probe}).}
  \label{fig:nusc_0757_main}
  \vspace{-4pt}
\end{figure*}

Section~\ref{sec:exp_normal} evaluated direct coordinate scaling. To verify that our gains do not stem solely from global unit rescaling, we next examine geometric generalization without artificial coordinate offsets across cross-dataset transfer, real physical camera motion away from a frozen map, and unrescaled metric-scale driving video (Table~\ref{tab:generalization}, Figure~\ref{fig:nusc_0757_main}).

\begin{table}[t]
  \centering
  \caption{\textbf{BF16 cross-dataset transfer and real camera motion without artificial coordinate offsets.} \textbf{A:} Controlled \textsc{RealEstate10K}$\to$\textsc{DL3DV-898} zero-shot transfer (single seed; \textsc{Mackey + 2D RoPE} adds 2D image-plane RoPE). \textbf{B:} Equal-parameter ($41.65\text{M}$, exact $41{,}650{,}764$), equal-INT8-cache-budget ($9.28\,\text{MiB}$) \textsc{RealEstate10K} evaluation ($3$ seeds, $87$ test clips), comparing $10\times$ coordinate scaling with three-reference-camera normalization against real-motion extrapolation after per-model training-set scale calibration ($^*$equal-weight PSNR mean across three scale-calibrated tasks---interpolation, stride-3 extrapolation, and first-3 extrapolation---detailed in Appendix~\ref{app:re10k}).}
  \label{tab:generalization}
  \footnotesize
  \setlength{\tabcolsep}{2.3pt}
  \resizebox{\columnwidth}{!}{%
  \begin{tabular}{@{}lcccc@{}}
    \toprule
    \multicolumn{5}{@{}l}{\textbf{A. Cross-Dataset Transfer (\textsc{RealEstate10K}$\to$\textsc{DL3DV-898}, PSNR$\uparrow$)}} \\
    \textbf{Method} & \textbf{Parameters} & \textbf{In-Domain} & \textbf{Zero-Shot} & \textbf{DL3DV $3\times$} \\
    \midrule
    \textsc{PRoPE} & $28.0\text{M}$ & \best{$23.04$} & $18.98$ & $18.24$ \\
    \textsc{Mackey + 2D RoPE} & $26.4\text{M}$ & $22.82$ & $19.46$ & $18.54$ \\
    \textbf{\textcolor{icmlteal}{\textsc{Mackey-Octa6}}} & \best{$26.0\text{M}$} & $22.55$ & \best{$19.73$} & \best{$18.71$} \\
    \midrule
    \multicolumn{5}{@{}l}{\textbf{B. RealEstate10K Equal-Parameter ($41.65\text{M}$) Real Motion (PSNR$\uparrow$)}} \\
    \textbf{Method} & \begin{tabular}{@{}c@{}}\textbf{Reference-}\\\textbf{Normalized $10\times$}\end{tabular} & \begin{tabular}{@{}c@{}}\textbf{Motion}\\\textbf{$2\text{--}4\times$}\end{tabular} & \begin{tabular}{@{}c@{}}\textbf{Motion}\\\textbf{$\ge 4\times$}\end{tabular} & \begin{tabular}{@{}c@{}}\textbf{Calibrated}\\\textbf{3-Task Mean$^*$}\end{tabular} \\
    \midrule
    \textsc{PRoPE} & \best{$21.13$} & $14.15$ & $12.65$ & $17.67$ \\
    \textsc{Mackey + 2D RoPE} & $20.91$ & $14.62$ & $13.23$ & $17.67$ \\
    \textbf{\textcolor{icmlteal}{\textsc{Mackey-Octa6}}} & $20.82$ & \best{$14.68$} & \best{$13.41$} & \best{$17.96$} \\
    \bottomrule
  \end{tabular}}
\end{table}

\paragraph{Cross-dataset transfer (\textsc{RealEstate10K}$\to$\textsc{DL3DV-898}).}
This experiment tests whether models trained on one multi-view dataset transfer zero-shot to another without artificial coordinate shifts. We train \textsc{PRoPE} ($28.0\text{M}$ parameters), \textsc{Mackey + 2D RoPE} ($26.4\text{M}$, adding 2D image-plane RoPE), and \textsc{Mackey-Octa6} ($26.0\text{M}$) on \textsc{RealEstate10K}~\citep{zhou2018stereo} (single seed) and evaluate BF16 PSNR in-domain, zero-shot on \textsc{DL3DV-898}, and under $3\times$ coordinate scaling on \textsc{DL3DV-898} (Table~\ref{tab:generalization}A).

Across the In-Domain and Zero-Shot columns of Table~\ref{tab:generalization}A, \textsc{PRoPE} and \textsc{Mackey-Octa6} reverse order. In-domain, \textsc{PRoPE} leads at $23.04\,\mathrm{dB}$ versus $22.55\,\mathrm{dB}$ for \textsc{Mackey-Octa6} ($22.82\,\mathrm{dB}$ for \textsc{Mackey + 2D RoPE}). Under zero-shot transfer to \textsc{DL3DV-898}, however, \textsc{Mackey-Octa6} overtakes \textsc{PRoPE} by \textbf{$+0.75\,\mathrm{dB}$} ($19.73$ versus $18.98\,\mathrm{dB}$; \textsc{Mackey + 2D RoPE} $19.46\,\mathrm{dB}$) and retains a $+0.47\,\mathrm{dB}$ margin at $3\times$ scale ($18.71$ versus $18.24\,\mathrm{dB}$) with $2.0\text{M}$ fewer parameters. In this single-seed comparison, \textsc{Mackey-Octa6} achieves higher zero-shot PSNR on \textsc{DL3DV-898}, including under $3\times$ coordinate scaling, despite lower in-domain PSNR.

\paragraph{Real physical camera motion (\textsc{RealEstate10K}).}
When a camera physically moves far beyond a frozen three-frame map, offline reference-view normalization cannot remove the geometric extrapolation challenge of querying from distant viewpoints. To control for capacity and memory, we match all three models at exact equal parameters ($41.65\text{M}$, i.e., $41{,}650{,}764$) and equal INT8 KV cache budget ($9.28\,\text{MiB}$) across three seeds on $87$ \textsc{RealEstate10K} test clips (Appendix~\ref{app:re10k}), evaluating BF16 PSNR under the $10\times$ coordinate-scaling condition with three-reference-camera normalization alongside real-motion relative displacements of $2\text{--}4\times$ and $\ge 4\times$ after per-model scale calibration on the training set (Table~\ref{tab:generalization}B).

In the Reference-Normalized $10\times$ column of Table~\ref{tab:generalization}B, where uniform unit scaling is factored out, \textsc{PRoPE} remains slightly ahead of \textsc{Mackey-Octa6} ($21.13$ versus $20.82\,\mathrm{dB}$; \textsc{Mackey + 2D RoPE} $20.91\,\mathrm{dB}$). Across the Motion $2\text{--}4\times$ and Motion $\ge 4\times$ columns, however, \textsc{Mackey-Octa6} surpasses \textsc{PRoPE} by $+0.53\,\mathrm{dB}$ at $2\text{--}4\times$ displacement ($14.68$ versus $14.15\,\mathrm{dB}$; \textsc{Mackey + 2D RoPE} $14.62\,\mathrm{dB}$) and by $+0.76\,\mathrm{dB}$ at $\ge 4\times$ displacement ($13.41$ versus $12.65\,\mathrm{dB}$; \textsc{Mackey + 2D RoPE} $13.23\,\mathrm{dB}$), alongside a higher equal-weight mean across the three scale-calibrated tasks---interpolation, stride-3 extrapolation, and first-3 extrapolation ($17.96$ versus $17.67\,\mathrm{dB}$; per-task breakdown in Appendix~\ref{app:re10k}). Under matched parameter and cache budgets, \textsc{Mackey-Octa6} achieves higher PSNR across both physical-displacement ranges even after per-model scale calibration on the training set.

\paragraph{Zero-shot metric-scale driving video probe (\textsc{nuScenes-mini}).}
Finally, to probe how the \textsc{PanShot} video adapters from Table~\ref{tab:normal_tasks}A behave on unrescaled real-world metric trajectories and to characterize their failure modes, we evaluate the frozen \textsc{UCPE} and \textsc{Ray-Mackey} checkpoints directly on raw \textsc{nuScenes-mini} driving trajectories ($27.6\text{--}251.8\,\mathrm{m}$, BF16, single generation, no manual offset or rescaling; separate from our \textsc{nuScenes} depth benchmark in Section~\ref{sec:exp_lowprec}).

On \texttt{scene-0757} ($27.6\,\mathrm{m}$, Figure~\ref{fig:nusc_0757_main}), comparing the middle and right panels highlights \textsc{UCPE}'s trajectory-scale sensitivity: direct metric input collapses street structure (CamMC $81.41$ \textsc{VGGT}, $43.63$ \textsc{Pi3X}), whereas rescaling the trajectory offline to $1.0\,\mathrm{m}$ restores coherent frames. Comparing the left and middle panels under identical raw metric input shows that \textsc{Ray-Mackey} preserves coherent street structure and forward heading without rescaling ($6.2^\circ$ \textsc{VGGT} and $7.8^\circ$ \textsc{Pi3X} direction error; CamMC $29.06$ and $28.87$). As a single-case qualitative probe, \texttt{scene-0757} is the shortest of the eight raw \textsc{nuScenes-mini} trajectories and the only drive with clean forward heading under both estimators; across longer trajectories, \textsc{Ray-Mackey} exhibits estimated direction reversal ($>90^\circ$) on seven of eight drives under \textsc{VGGT} and on all three longest drives ($163\text{--}252\,\mathrm{m}$) under both estimators (full eight-trajectory evaluation and failure analysis in Appendix~\ref{app:nusc_video}).

\subsection{Low-Precision Stability over Real Spatial Extent}
\label{sec:exp_lowprec}

Under the quantization model of Proposition~\ref{prop:horizon}, degree-1 unbounded encodings lose precision as global coordinates grow---most sharply under fixed-point quantization---whereas isometric encodings keep feature norms invariant to translation. Here we test how this behavior manifests on real wide-span benchmarks without artificial coordinate offsets, comparing write-once global \textsc{Mackey} against unbounded baselines equipped with strong recentering, scaling, and local re-encoding remedies (Tables~\ref{tab:lowprec_main} and~\ref{tab:cast_nav_main}).

We distinguish three low-precision regimes: simulated FP8 (per-token E4M3FN fake quantization of queries, keys, and values), physical FP8 KV storage (1-byte \texttt{float8\_e4m3fn} KV buffers dequantized for BF16 SDPA, without claiming native FP8 tensor-core speedup), and real \textsc{SageAttention} INT8 (\texttt{v1.0.6}~\citep{zhang2025sageattention}, which executes per-block INT8 $QK$ with FP16 $PV$). To separate pure quantization drop from baseline accuracy, we report the paired interaction $I := Q_{\mathrm{base}} - Q_{\mathrm{Mackey}}$, where $Q_m := \mathrm{Score}_{m,\mathrm{BF16}} - \mathrm{Score}_{m,\mathrm{FP8}}$ is each method's change from BF16 to FP8.

\begin{table}[t]
  \centering
  \caption{\textbf{Physical FP8 KV robustness on occluded depth over real spatial extent without artificial coordinate offsets (threshold accuracy $\delta_1\%$, higher is better).} \textbf{nuScenes:} seven large-span driving streets ($68\text{--}252\,\mathrm{m}$ spans at $1.6\text{--}1.9\,\mathrm{km}$ world norms; causal, three seeds $\times$ two folds; $13.60\text{M}$ parameters for matched \textsc{PRoPE-d44} and \textsc{Mackey-Octa6}, $14.34\text{M}$ for wider \textsc{PRoPE-d64}). \textbf{MatrixCity:} $18$ held-out closed loops ($130\text{--}372\,\mathrm{m}$, Unreal Engine~5 synthetic, two seeds $\times$ two folds; $9.96\text{M}$ for matched \texttt{d44}). \texttt{SEB} denotes causal 3D smallest-enclosing-ball recentering, and $D(\alpha^*)$ denotes training-calibrated diagonal scaling. Extended matrix (including simulated FP8, eight-scene sensitivity, strict zero-overlap holdout, and single-seed \textsc{nuScenes} \textsc{RayRoPE}) appears in Appendix~\ref{app:systems}.}
  \label{tab:lowprec_main}
  \footnotesize
  \setlength{\tabcolsep}{2.2pt}
  \resizebox{\columnwidth}{!}{%
  \begin{tabular}{@{}llcccc@{}}
    \toprule
    & & \multicolumn{2}{c}{\textbf{nuScenes (7 Streets)}} & \multicolumn{2}{c}{\textbf{MatrixCity (18 Loops)}} \\
    \cmidrule(lr){3-4}\cmidrule(lr){5-6}
    \textbf{Method} & \textbf{Coordinate Policy} & \textbf{BF16} & \textbf{Physical FP8} & \textbf{BF16} & \textbf{Physical FP8} \\
    \midrule
    \textbf{\textcolor{icmlteal}{\textsc{Mackey-Octa6}}} & \textbf{Global (frozen)} & \best{$51.13$} & \best{$51.12$} & \best{$80.05$} & \best{$80.05$} \\
    \midrule
    \textsc{PRoPE-d44} (matched) & Global & $46.57$ & $43.44$ & $67.15$ & $66.81$ \\
    \textsc{PRoPE-d44} (matched) & Causal SEB & $46.66$ & $46.65$ & $67.09$ & $67.19$ \\
    \textsc{PRoPE-d44} (matched) & SEB + Scale $D(\alpha^*)$ & --- & $46.67$ & --- & $67.28$ \\
    \textsc{PRoPE-d44} (matched) & Local Re-encoded (BF16) & $46.65$ & --- & $67.11$ & --- \\
    \midrule
    \textsc{PRoPE-d64} (wider) & Global & $47.84$ & $45.37$ & $68.36$ & $67.49$ \\
    \textsc{PRoPE-d64} (wider) & SEB + Scale $D(\alpha^*)$ & $47.74^\dagger$ & $47.71$ & $68.24^\dagger$ & $68.51$ \\
    \midrule
    \textsc{RayRoPE} (query-dependent)$^r$ & Global & ---$^s$ & ---$^s$ & $77.56$ & $77.52$ \\
    \bottomrule
  \end{tabular}}\par\vspace{2pt}
  \noindent\begin{minipage}{\columnwidth}\scriptsize $^\dagger$Causal SEB BF16 reference. $^r$Latency ratios ($6.7\times$ slower on \textsc{MatrixCity}, $10.5\times$ on \textsc{nuScenes}) are from our archived H100 physical-INT8/SageAttention revisit benchmarks (Appendix~\ref{app:systems}), not re-timed in this physical FP8 table. $^s$\textsc{nuScenes} \textsc{RayRoPE} has only Seed~0 ($53.23\%$ versus Seed-0 \textsc{Mackey} $50.56\%$, not statistically significant; full single-seed table in Appendix~\ref{app:systems}).\end{minipage}
\end{table}

\paragraph{Wide-span occluded depth under physical FP8 KV storage (\textsc{nuScenes} and \textsc{MatrixCity}).}
This experiment tests whether physical 1-byte FP8 KV storage degrades unbounded encodings over real outdoor coordinate scales, and whether coordinate recentering closes the downstream accuracy gap against write-once global \textsc{Mackey}. We evaluate occluded depth threshold accuracy ($\delta_1\%$) on seven real \textsc{nuScenes}~\citep{caesar2020nuscenes} streets ($68\text{--}252\,\mathrm{m}$ trajectory spans at $1.6\text{--}1.9\,\mathrm{km}$ world-origin coordinate norms; causal, three seeds $\times$ two folds) and $18$ held-out closed loops in \textsc{MatrixCity}~\citep{li2023matrixcity} ($130\text{--}372\,\mathrm{m}$ spans; two seeds $\times$ two folds; Table~\ref{tab:lowprec_main} and Figure~\ref{fig:teaser}(d)). Write-once global \textsc{Mackey-Octa6} is compared against parameter-matched \textsc{PRoPE-d44}, wider \textsc{PRoPE-d64}, and query-dependent \textsc{RayRoPE}, with \textsc{PRoPE} evaluated under raw global coordinates, causal 3D smallest-enclosing-ball (SEB) recentering, SEB with training-calibrated diagonal scaling $D(\alpha^*)$, and per-query raw-BF16 local re-encoding.

Along the Global rows of Table~\ref{tab:lowprec_main}, comparing the BF16 and Physical FP8 columns separates floating-point exponent headroom from global-coordinate degradation. On kilometer-norm \textsc{nuScenes}, raw global \textsc{PRoPE-d44} drops consistently under physical FP8 ($46.57\% \to 43.44\%$; paired interaction $I = +3.11$ percentage points across all $7/7$ streets, and $+2.93$ percentage points across all $8/8$ scenes in the full-scene sensitivity check; global \textsc{PRoPE-d64} similarly drops $47.84\% \to 45.37\%$). Over the same streets, write-once global \textsc{Mackey-Octa6} changes by only $0.014$ percentage points in unrounded accuracy ($51.13\% \to 51.12\%$) while preserving append-only prefix bit-immutability across all $24/24$ scene-seeds in the eight-scene benchmark. On \textsc{MatrixCity} ($130\text{--}372\,\mathrm{m}$), FP8's 4-bit exponent absorbs most of the coordinate range, leaving the pure FP8 interaction small and statistically inconclusive ($I=+0.33$ percentage points). Likewise, in the Causal SEB rows, recentering renders the pure FP8 interaction between SEB-recentered \textsc{PRoPE-d44} and SEB-recentered \textsc{Mackey-Octa6} statistically inconclusive on both datasets ($+0.016$ percentage points on \textsc{nuScenes} and $-0.084$ percentage points on \textsc{MatrixCity}; full paired significance tests in Appendix~\ref{app:systems}).

Across the Physical FP8 columns, contrasting the \textsc{Mackey-Octa6} row with every \textsc{PRoPE} row shows that write-once global \textsc{Mackey-Octa6} retains wide downstream margins even after recentering. On \textsc{nuScenes}, global \textsc{Mackey-Octa6} ($51.12\%$) leads recentered \textsc{PRoPE-d44} ($46.65\text{--}46.67\%$) by $+4.45\text{--}4.47$ percentage points on all $7/7$ streets, leads global \textsc{PRoPE-d44} by $+7.68$ percentage points, and leads recentered \textsc{PRoPE-d64} ($47.71\%$) by about $3.4$ percentage points ($+3.42$ unrounded). On \textsc{MatrixCity}, global \textsc{Mackey-Octa6} ($80.05\%$) exceeds every Table~\ref{tab:lowprec_main} \textsc{PRoPE-d44} baseline ($66.81\text{--}67.28\%$) by $+12.77\text{--}13.24$ percentage points on $17/18$ loops (statistically significant after multiple-testing correction; Appendix~\ref{app:systems}), exceeds \textsc{PRoPE-d64} by $+11.54\text{--}12.56$ percentage points, and reaches $68.10\%$ versus $44.18\%$ for recentered and scaled \textsc{PRoPE-d44} on the strict zero-overlap holdout (Table~\ref{tab:supp_fp8_full}).

Finally, comparing \textsc{Mackey-Octa6} with the query-dependent \textsc{RayRoPE} row highlights the accuracy--latency trade-off: global \textsc{Mackey-Octa6} outperforms two-seed \textsc{RayRoPE} on \textsc{MatrixCity} ($80.05\%$ versus $77.52\%$, $+2.53$ percentage points on $14/18$ loops, significant after multiple-testing correction, with $6.7\times$ faster revisit timing in archived H100 physical-INT8 runs), whereas on Seed-0 \textsc{nuScenes} \textsc{RayRoPE} scores higher ($53.23\%$ versus $50.56\%$, not statistically significant, at $10.5\times$ slower revisit timing; Appendix~\ref{app:systems}). Overall, Table~\ref{tab:lowprec_main} shows that write-once global \textsc{Mackey-Octa6} avoids kilometer-scale FP8 degradation and maintains strong downstream accuracy without coordinate recentering.

\paragraph{Real \textsc{SageAttention} INT8 and controlled origin-shift stress tests.}
We next probe two regimes where quantization stress is sharper than moderate-span FP8: real fixed-point \textsc{SageAttention} INT8 attention over \textsc{nuScenes}, and larger controlled world-origin shifts under simulated FP8 on \textsc{DL3DV-256}.

On the seven real \textsc{nuScenes} streets inside unmodified \textsc{SageAttention} (\texttt{v1.0.6}), Figure~\ref{fig:pareto}(a) contrasts native global \textsc{Mackey-Octa6} against \textsc{PRoPE} equipped with exact causal SEB recentering and oracle scaling $D(\alpha^*)$. Consistent with Proposition~\ref{prop:horizon}'s sharper fixed-point sensitivity, Layer-0 relative $\ell_2$ output error remains \textbf{$0.52\%$} for \textsc{Mackey-Octa6} versus $6.99\%$ for recentered \textsc{PRoPE}. Separately, on \textsc{DL3DV-256} ($99$ scenes, single seed; Figure~\ref{fig:teaser}(c), full $0\text{--}1{,}000\,\mathrm{m}$ results in Table~\ref{tab:supp_dl3dv_fp8}), shifting scene coordinates by a $200\,\mathrm{m}$ nominal offset ($256.9\,\mathrm{m}$ Euclidean norm) produces BF16-to-simulated-FP8 PSNR losses $Q$ of $4.011\,\mathrm{dB}$ for \textsc{PRoPE} and $7.353\,\mathrm{dB}$ for \textsc{RigidPE}, compared with $0.011\,\mathrm{dB}$ for \textsc{Mackey-Octa6}. In both diagnostics, isometric encoding keeps quantization error near zero where recentered INT8 and large global offsets otherwise degrade attention accuracy.

\paragraph{Real-world campus robot navigation (\textsc{CAST/GNM}).}
To test whether end-to-end policy failures occur under native-global \textsc{SageAttention} mixed-precision inference---and whether isometric encoding avoids them on held-out routes---we evaluate offline mobile robot trajectory prediction in unmodified global Simultaneous Localization and Mapping (SLAM) frames without artificial offsets. On real-world campus trajectories from \textsc{CAST/GNM}~\citep{shah2023gnm,glossop2025cast}, we train streaming goal-conditioned visual navigation policies sharing an identical \textsc{ResNet-18} encoder and four-layer Transformer ($d=384$, six attention heads, frozen streaming KV cache) for $8{,}000$ steps across three seeds on episode-start-recentered BF16 inputs (\textsc{Mackey-Icosa12} uses FP64 phase reduction before modulo-$2\pi$; Appendix~\ref{app:cast_nav}). Offline evaluation covers $804$ query positions across $268$ held-out trajectories from the shared campus split ($2{,}412$ total predictions across three seeds; native global query norms span $<20\,\mathrm{m}$ to $1{,}216\,\mathrm{m}$, median $62.3\,\mathrm{m}$), reporting five-step Average Displacement Error (ADE, in meters, lower is better) and \texttt{NaN} failure rate under FP32 and native global \textsc{SageAttention} (\texttt{v1.0.6}) INT8 across distance regimes (Table~\ref{tab:cast_nav_main} and Figure~\ref{fig:cast_nav_qual}; full FDE, shift-sweep, and recentering controls appear in Appendix~\ref{app:cast_nav}).

\begin{table}[t]
  \centering
  \caption{\textbf{Real-world \textsc{CAST/GNM} campus mobile robot navigation under native global SLAM coordinates ($<20\,\mathrm{m}$ to $1.22\,\mathrm{km}$, without artificial coordinate offsets).} Offline evaluation over $804$ query positions $\times$ three seeds ($2{,}412$ predictions across $268$ trajectories); reports five-step Average Displacement Error (ADE, in meters, lower is better; three-seed mean) and \texttt{NaN} rate (\%). Pose-only baselines (using goal pose): Zero-Motion $1.0739\,\mathrm{m}$, Constant-Velocity $0.2257\,\mathrm{m}$, Straight-to-Goal $0.2229\,\mathrm{m}$. Full Final Displacement Error (FDE), distance buckets, shift sweeps, and latency tables appear in Appendix~\ref{app:cast_nav}.}
  \label{tab:cast_nav_main}
  \footnotesize
  \setlength{\tabcolsep}{2.2pt}
  \resizebox{\columnwidth}{!}{%
  \begin{tabular}{@{}lcccc@{}}
    \toprule
    \textbf{Method (Parameters)} & \begin{tabular}{@{}c@{}}\textbf{FP32}\\\textbf{Native}\end{tabular} & \begin{tabular}{@{}c@{}}\textbf{Native INT8}\\\textbf{(NaN\%)}\end{tabular} & \begin{tabular}{@{}c@{}}\textbf{$20\text{--}100\,\mathrm{m}$}\\\textbf{INT8 (NaN\%)}\end{tabular} & \begin{tabular}{@{}c@{}}\textbf{$\ge 100\,\mathrm{m}$ INT8}\\\textbf{(NaN\%)}\end{tabular} \\
    \midrule
    \textbf{\textcolor{icmlteal}{\textsc{Mackey-Icosa12}}} ($17.9\text{M}$) & $0.1865$ & \best{$0.1877$ ($0.0\%$)} & \best{$0.1033$ ($0\%$)} & \best{$0.3618$ ($0.0\%$)} \\
    \textsc{PRoPE} ($18.8\text{M}$) & \best{$0.1778$} & $0.2792^\dagger$ ($18.9\%$) & $0.1833$ ($0\%$) & $0.8170^\dagger$ ($54.9\%$) \\
    \textsc{RigidPE} ($18.6\text{M}$) & $0.1799$ & $0.3721^\dagger$ ($21.6\%$) & $0.3259$ ($0\%$) & $1.0066^\dagger$ ($62.8\%$) \\
    \textsc{Pl\"ucker} ($18.8\text{M}$) & $1.1710$ & $1.1405$ ($0.0\%$) & $0.7872$ ($0\%$) & $1.5888$ ($0.0\%$) \\
    \textsc{No-Pose Memory} ($18.8\text{M}$) & $0.3440$ & $0.3443$ ($0.0\%$) & $0.1743$ ($0\%$) & $0.6846$ ($0.0\%$) \\
    \bottomrule
  \end{tabular}}\par\vspace{2pt}
  \noindent\begin{minipage}{\columnwidth}\scriptsize $^\dagger$Computed on surviving finite predictions only (across the full Native INT8 evaluation: $1{,}956$ pairs from $222$ trajectories for \textsc{PRoPE} and $1{,}890$ pairs from $214$ trajectories for \textsc{RigidPE}; across the $277$ $\ge 100\,\mathrm{m}$ query positions, $54.9\%/62.8\%$ of predictions are \texttt{NaN}), which may underestimate the practical gap due to survivor bias. Under FP32 Native, the paired ADE differences between \textsc{Mackey-Icosa12} and each of \textsc{PRoPE} and \textsc{RigidPE} have $95\%$ confidence intervals that include zero under a $268$-trajectory clustered bootstrap (full endpoints in Appendix Table~\ref{tab:supp_cast_buckets}).\end{minipage}
\end{table}

In the FP32 Native column of Table~\ref{tab:cast_nav_main}, \textsc{Mackey-Icosa12} ($17.9\text{M}$ parameters; $0.1865\,\mathrm{m}$) clearly outperforms both the pose-only straight-to-goal baseline ($0.2229\,\mathrm{m}$) and the no-pose memory baseline ($0.3440\,\mathrm{m}$), with no statistically detectable difference from \textsc{PRoPE} ($0.1778\,\mathrm{m}$) or \textsc{RigidPE} ($0.1799\,\mathrm{m}$; $268$-trajectory clustered bootstrap $95\%$ confidence intervals include zero). By contrast, \textsc{Pl\"ucker} ray encoding already fails in native FP32 ($1.1710\,\mathrm{m}$), consistent with sensitivity to the global coordinate frame rather than quantization alone.

Under unmodified global coordinates in the Native INT8, $20\text{--}100\,\mathrm{m}$ INT8, and $\ge 100\,\mathrm{m}$ INT8 columns, however, \textsc{Mackey-Icosa12} diverges sharply from \textsc{PRoPE} and \textsc{RigidPE}. In the $20\text{--}100\,\mathrm{m}$ bucket, all methods produce finite outputs, yet ADE reaches $0.1833\,\mathrm{m}$ for \textsc{PRoPE} and $0.3259\,\mathrm{m}$ for \textsc{RigidPE} versus $0.1033\,\mathrm{m}$ for \textsc{Mackey-Icosa12} (which also leads the $<20\,\mathrm{m}$ bucket at $0.0820\,\mathrm{m}$; Table~\ref{tab:supp_cast_buckets}). Across all $2{,}412$ predictions, \textsc{Mackey-Icosa12} produces \textbf{$0.0\%$} non-finite outputs ($0.1877\,\mathrm{m}$ overall ADE and $0.3618\,\mathrm{m}$ across the $277$ native $\ge 100\,\mathrm{m}$ query positions, i.e., $831$ predictions), matching its episode-start-recentered INT8 ADE without recentering. Meanwhile, \textsc{PRoPE} and \textsc{RigidPE} incur \textbf{$18.9\%$} and \textbf{$21.6\%$} \texttt{NaN} failure rates overall, rising to \textbf{$54.9\%$} and \textbf{$62.8\%$} on $\ge 100\,\mathrm{m}$ queries. Even restricted to surviving finite predictions across the full test set, \textsc{Mackey-Icosa12} lowers ADE by $0.153\,\mathrm{m}$ relative to \textsc{PRoPE} ($95\%$ confidence interval $[-0.198, -0.113]\,\mathrm{m}$ over $1{,}956$ paired predictions from $222$ trajectories) and by $0.256\,\mathrm{m}$ relative to \textsc{RigidPE} ($[-0.310, -0.207]\,\mathrm{m}$ over $1{,}890$ paired predictions from $214$ trajectories), a conditional estimate that excludes failed queries and may therefore underestimate the practical gap due to survivor bias.

Figure~\ref{fig:cast_nav_qual} illustrates this behavior on three selected illustrative examples: near the origin ($19.8\,\mathrm{m}$) all three relative-pose methods track closely, by mid-campus ($72.8\,\mathrm{m}$) \textsc{PRoPE} and \textsc{RigidPE} drift, and at $836.0\,\mathrm{m}$ both output \texttt{NaN} while \textsc{Mackey-Icosa12} ($0.06\,\mathrm{m}$ ADE) stays aligned with the human trajectory.

\begin{figure}[t]
  \centering
  \includegraphics[width=\columnwidth]{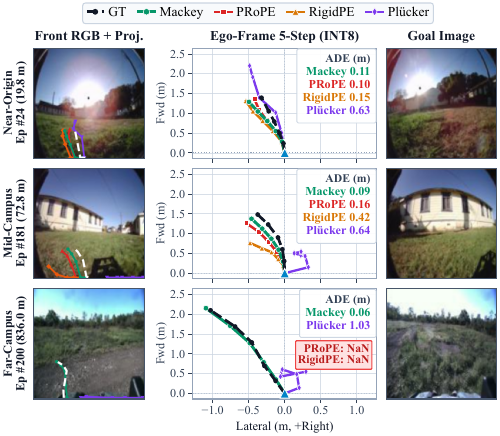}
  \vspace{-6pt}
  \caption{\textbf{Illustrative offline trajectory predictions on real-world \textsc{CAST/GNM} campus routes under native global SLAM coordinates and real \textsc{SageAttention} (\texttt{v1.0.6}) INT8.} Evaluated at each episode's middle benchmark query frame (relative fraction $0.50$) using separately saved seed-42 visualization checkpoints trained with the identical recipe (all four methods evaluated on the same query frame per row), spanning near-origin ($19.8\,\mathrm{m}$), mid-campus ($72.8\,\mathrm{m}$), and far-campus ($836.0\,\mathrm{m}$) global query positions with a frozen streaming KV cache. \textbf{Left:} front-view RGB with projected five-step trajectories. \textbf{Middle:} ego-frame five-step trajectories versus human ground truth (black dashed in bird's-eye view, white dashed in RGB). \textbf{Right:} goal image token. All methods except \textsc{Pl\"ucker} track closely at $19.8\,\mathrm{m}$; by $72.8\,\mathrm{m}$ \textsc{PRoPE} and \textsc{RigidPE} drift; at $836.0\,\mathrm{m}$ both produce \texttt{NaN} outputs while \textsc{Mackey-Icosa12} ($0.06\,\mathrm{m}$ ADE) remains aligned with ground truth.}
  \label{fig:cast_nav_qual}
  \vspace{-4pt}
\end{figure}

Appendix~\ref{app:cast_nav} reports full Final Displacement Error (FDE) metrics, controlled shift sweeps, a single-layer quantization probe, and H100 streaming timings ($6.38\text{--}6.88\,\mathrm{ms}$ end-to-end for our fused Triton \textsc{Mackey-Icosa12} implementation, with measured speedups of $1.25\text{--}1.35\times$ over unfused PyTorch \textsc{RigidPE} and $1.75\text{--}1.96\times$ over unfused PyTorch \textsc{PRoPE} under query-centric raw-KV re-encoding). On the $2\text{--}8$-frame \textsc{CAST/GNM} histories, episode-start recentering removes the observed INT8 failures of \textsc{PRoPE} and \textsc{RigidPE} (Table~\ref{tab:supp_cast_buckets}, $+0\,\mathrm{m}$). A fixed origin does not, however, bound coordinates as spatial extent grows: in the wider-span \textsc{nuScenes} diagnostic under real \textsc{SageAttention}, first-frame-recentered \textsc{PRoPE} incurs more than $40\%$ Layer-0 relative $\ell_2$ output error across all seven streets (Figure~\ref{fig:pareto}(a)), while recentering to each incoming query pose forfeits write-once KV reuse (Table~\ref{tab:supp_cast_latency} and Section~\ref{sec:exp_memory}). In our offline \textsc{CAST/GNM} evaluation, \textsc{Mackey-Icosa12} achieves $0.1877\,\mathrm{m}$ overall ADE with zero non-finite outputs at native global query-coordinate norms up to $1.22\,\mathrm{km}$ without history re-encoding.

\subsection{Reusable Spatial Memory and Streaming Efficiency}
\label{sec:exp_memory}

\begin{figure*}[t]
  \centering
  \includegraphics[width=\textwidth]{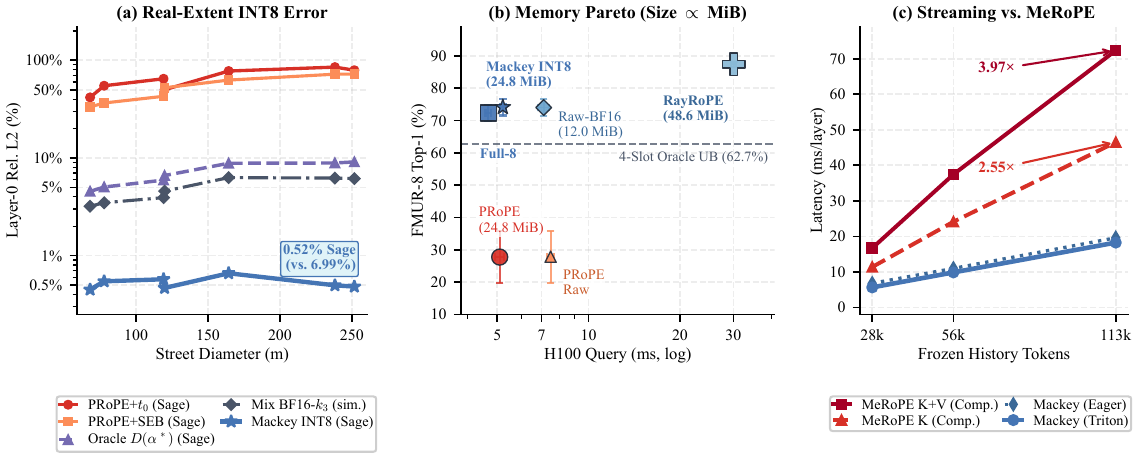}
  \caption{\textbf{Real-\textsc{SageAttention} stability, reusable spatial memory Pareto, and H100 streaming latency.} \textbf{(a)}~Layer-0 relative $\ell_2$ output error across seven real \textsc{nuScenes} streets ($68\text{--}252\,\mathrm{m}$) under real \textsc{SageAttention} INT8, alongside a simulated mixed-precision control (\texttt{Mix BF16-$k_3,v_3$}, keeping $k_3$ and $v_3$ in BF16). \textbf{(b)}~\textsc{FMUR-8} isolated H100 Top-1 accuracy versus log query latency (marker size parameter scales with memory in MiB; horizontal error bars show $\pm 1$ standard deviation of latency across loops and vertical error bars show $\pm 1$ standard deviation of accuracy across seeds). \textbf{(c)}~Per-layer frozen-history operator latency across $28.2\text{k}$ to $112.6\text{k}$ tokens versus \texttt{torch.compile} \textsc{MeRoPE}.}
  \label{fig:pareto}
\end{figure*}

When a spatial map is built once and queried repeatedly from unknown future viewpoints, neither first-frame recentering nor per-query re-encoding is free. We evaluate the resulting accuracy--latency--memory trade-offs on reusable spatial memory and benchmark long-history streaming reuse directly against \textsc{MeRoPE} (Figure~\ref{fig:pareto}).

\paragraph{Reusable spatial memory (\textsc{FMUR-8}).}
This benchmark tests whether write-once frozen INT8 spatial maps maintain high landmark retrieval accuracy from unseen future viewpoints without paying query-time re-encoding costs. On \textsc{FMUR-8} ($16$ disjoint city loops, $64$ maps, three seeds, $4{,}608$ evaluations per arm on an isolated H100 GPU; Figure~\ref{fig:pareto}(b), full table in Table~\ref{tab:supp_fmur8_full}), we evaluate matched two-nearest-neighbor pose retrieval (\texttt{Pose-KNN-2}) across frozen INT8, frozen BF16, and raw-BF16 local re-encoding, alongside full eight-anchor attention without retrieval (\texttt{Full-8}).

In Figure~\ref{fig:pareto}(b), contrasting the \textsc{Mackey} and \textsc{PRoPE} markers shows that \textsc{Mackey} Frozen INT8 with \texttt{Pose-KNN-2} reaches \textbf{$74.13\%$} Top-1 accuracy at $5.22\,\mathrm{ms}$ query latency and $24.76\,\text{MiB}$ memory (matching Frozen BF16 at $74.09\%$ and Raw-BF16 local re-encoding at $74.02\%$, while \texttt{Full-8} without retrieval scores $72.33\%$ at $4.67\,\mathrm{ms}$). Across the same three modes, \textsc{PRoPE-d44} ($t/50$) stays at $27.76\%$, $27.99\%$, and $27.86\%$, showing that the accuracy gap reflects geometric representation beyond INT8 error alone. Shifting the write-time origin from $0$ to $1{,}000\,\mathrm{m}$ further shows that pose retrieval cannot repair write-time quantization (\textsc{PRoPE} Layer-0 Triton error jumps from $2.21\%$ to $70.17\%$, versus $0.98\text{--}1.02\%$ for \textsc{Mackey}).

Two additional comparisons clarify memory retention and cache-mode trade-offs. Retaining all eight anchors (with \texttt{Pose-KNN-2}) beats every tested query-blind eviction policy on all $16/16$ loops and exceeds each loop's four-slot offline conditional expected-accuracy upper bound ($62.69\%$ overall) on $14/16$ loops (Appendix~\ref{app:systems}). Against the query-dependent \textsc{RayRoPE} marker in Figure~\ref{fig:pareto}(b), \textsc{RayRoPE} attains higher Top-1 accuracy ($87.39\%$) at $5.77\times$ query latency ($30.11\,\mathrm{ms}$) and $1.96\times$ memory ($48.57\,\text{MiB}$), while \textsc{Mackey} Raw-BF16 local re-encoding approximately halves cache memory ($12.01\,\text{MiB}$) and wins amortized time for up to $12$ queries before Frozen INT8 becomes faster from $13$ queries onward.

\paragraph{Streaming operator efficiency against \textsc{MeRoPE}.}
To measure the query-time scaling advantage of write-once KV caching (Figure~\ref{fig:infra}(b)) directly against query-dependent history expansion, we run three H100 benchmarks: a compiled frozen-history operator benchmark scaling from $28.2\text{k}$ to $112.6\text{k}$ tokens (Figure~\ref{fig:pareto}(c)); an exclusive-H100 two-method, three-precision microbenchmark on our $192$-dimensional single-head \textsc{PanShot} camera adapter comparing unfused \textsc{Ray-Mackey} query operations against Triton \textsc{MeRoPE} (\texttt{Expand.apply}) at $112.3\text{k}$ history tokens (Table~\ref{tab:supp_fair_2x3}); and a non-cached full-sequence forward pass ($32{,}760$ tokens, BF16; Appendix~\ref{app:panshot}).

In Figure~\ref{fig:pareto}(c), the fused Triton \textsc{Mackey-Octa6} curve grows much more slowly with history length than compiled \textsc{MeRoPE}: \textsc{Mackey-Octa6} runs in $5.62$, $9.85$, and $18.24\,\mathrm{ms}$ per layer across the three tested history lengths, achieving \textbf{$2.55\times$} lower latency at $112.6\text{k}$ tokens than \texttt{torch.compile} key-only \textsc{MeRoPE} ($46.50\,\mathrm{ms}$) and \textbf{$3.97\times$} lower latency than compiled key-and-value \textsc{MeRoPE} ($72.35\,\mathrm{ms}$). In the synthetic-tensor $192$-dimensional adapter microbenchmark at $112.3\text{k}$ tokens, matched-precision persistent KV storage differs by about $1.5\%$ in BF16 and $3.0\%$ in FP8/INT8, yet \textsc{Ray-Mackey} cuts incremental query workspace memory by \textbf{$8.16\times$} in BF16 ($11.5$ versus $93.8\,\text{MiB}$) and by \textbf{$37.4\%$} in FP8 and INT8 ($206.2$ versus $329.6\,\text{MiB}$), running $1.36\text{--}1.54\times$ faster standalone and matching estimated $30$-layer-amortized Triton \textsc{MeRoPE} ($0.96\text{--}1.01\times$, amortizing shared query geometry preparation across $30$ layers) without fusing its five query sub-operations. In non-cached full-sequence forward passes, throughput is comparable under the tested implementations while \textsc{Ray-Mackey} uses $24.6\%$ less peak VRAM.

\paragraph{Low-precision history replay against \textsc{MeRoPE}.}
We also check whether write-once caching compromises low-precision numerical accuracy relative to \textsc{MeRoPE}'s pre-expansion history cache. We evaluate both single-step flow-matching quantization across $16$ paired clips ($14$ sources at $0\,\mathrm{m}$ and $200\,\mathrm{m}$) and non-causal frozen-cache replay on full-context activations extracted from the $10{,}000$-step \textsc{PanShot} checkpoints ($16$ clips across $14$ sources, layers $0$, $15$, and $29$, with $31.2\text{k}$ history tokens querying frame~$20$; Appendix~\ref{app:panshot}).

\begin{figure*}[t]
  \centering
  \includegraphics[width=0.92\textwidth]{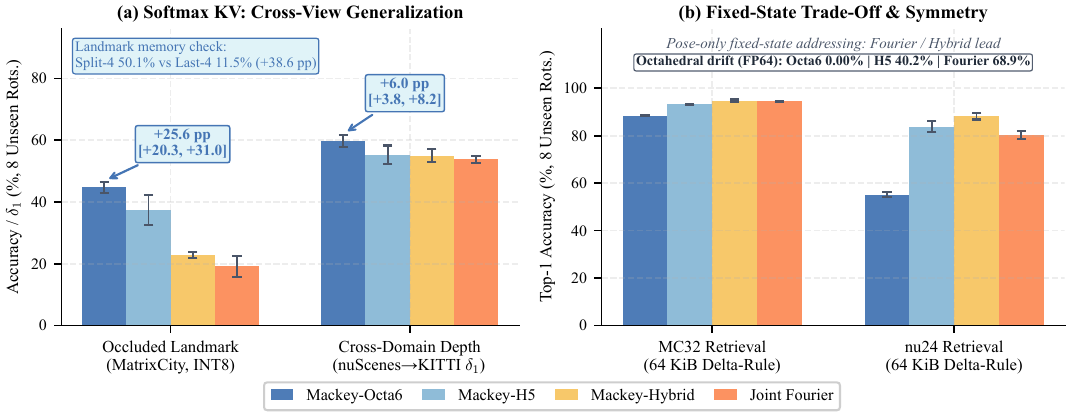}
  \vspace{-4pt}
  \caption{\textbf{$\SO$-coupling ablation against matched-compute-graph generic Fourier features across eight unseen global 3D rotations.} Bars show mean $\pm$ standard deviation across rotations; callouts report $95\%$ confidence intervals of the difference in percentage points. \texttt{Mackey-H5} uses a non-symmetric $5$-direction design, \texttt{Mackey-Hybrid} adds uncoupled translation Fourier channels, and octahedral drift measures FP64 attention drift under octahedral symmetry rotations (general $\SO$ drift is also reported in Table~\ref{tab:supp_fourier}). \textbf{(a)}~Softmax KV cross-view generalization, where \textsc{Mackey-Octa6} leads. \textbf{(b)}~Pose-only $64\,\text{KiB}$ Delta-Rule retrieval (\texttt{MC32} and \texttt{nu24}), illustrating the trade-off with high-frequency pose addressing.}
  \label{fig:mechanism}
  \vspace{-6pt}
\end{figure*}

On single-step flow-matching loss, both methods show small quantization changes with no statistically detectable difference (which does not establish equivalence; full-video low-precision CamMC remains untested). On three-layer physical-cache replay, both methods maintain cosine similarity $\ge 0.99991$, while relative output error depends on depth. Under physical FP8, \textsc{Ray-Mackey} reduces error by \textbf{$35.0\%$} at Layer~$0$ and \textbf{$12.0\%$} at Layer~$15$ with a small point-estimate increase at Layer~$29$ ($+3.3\%$), yielding a $15.2\%$ lower three-layer mean ($0.447\%$ versus $0.528\%$, lower on all $14/14$ sources). Under physical INT8, \textsc{Ray-Mackey} lowers error by \textbf{$33.6\%$} at Layer~$0$, shows a point-estimate increase at Layer~$15$ ($+4.9\%$), and has consistently higher error at Layer~$29$ ($+7.4\%$ across all $14/14$ sources), yielding a $6.8\%$ lower three-layer mean ($0.212\%$ versus $0.228\%$, lower on $13/14$ sources; full tests in Appendix~\ref{app:panshot}). Together, Section~\ref{sec:exp_memory} shows that write-once \textsc{Mackey} caching substantially reduces long-history query latency and workspace memory while maintaining competitive low-precision replay fidelity.

\subsection{Mechanistic Ablation: \texorpdfstring{$\SO$}{SO(3)} Coupling versus Generic Fourier Features}
\label{sec:exp_fourier}

To determine whether \textsc{Mackey-$\SE$-RoPE}'s cross-view generalization stems merely from bounded periodic features or specifically from coupling spherical harmonics to $\SO$ via symmetric spherical designs, we ablate four encodings with identical compute graphs and parameter counts across eight unseen global 3D rotations (Figure~\ref{fig:mechanism} and Table~\ref{tab:supp_fourier}). We compare \textsc{Mackey-Octa6} (symmetric $6$-node octahedral design), \textsc{Mackey-H5} (non-symmetric $5$-direction design), \textsc{Mackey-Hybrid} (adding uncoupled translation Fourier channels), and \textsc{Joint Fourier} (generic uncoupled periodic features) across two Softmax KV cross-view benchmarks (occluded landmark recall on \textsc{MatrixCity} and \textsc{nuScenes}$\to$\textsc{KITTI}~\citep{geiger2012kitti} depth $\delta_1$) and two pose-only $64\,\text{KiB}$ fixed-state Delta-Rule retrieval benchmarks (\texttt{MC32} and \texttt{nu24}).

In Figure~\ref{fig:mechanism}(a), breaking octahedral $\SO$ coupling lowers accuracy on both Softmax KV benchmarks under unseen rotations. On occluded landmark recall, \textsc{Mackey-Octa6} outperforms \textsc{Joint Fourier} by \textbf{$+25.58$ percentage points} ($44.73\%$ versus $19.15\%$, $95\%$ confidence interval $[+20.28, +31.04]$ percentage points; a budget-matched check comparing split-horizon versus recent-only frames confirms early-memory use at $50.1\%$ versus $11.5\%$). On \textsc{nuScenes}$\to$\textsc{KITTI} depth, \textsc{Mackey-Octa6} leads by \textbf{$+5.98$ percentage points} ($59.75\%$ versus $53.77\%$, $95\%$ confidence interval $[+3.82, +8.20]$ percentage points, reflecting rotational generalization rather than history-value dependence; Appendix~\ref{app:fourier}). Consistently, FP64 octahedral-symmetry attention drift rises from $0.00\%$ for \textsc{Mackey-Octa6} to $40.15\%$ for \textsc{Mackey-H5} and $68.90\%$ for \textsc{Joint Fourier}, and general $\SO$ drift is likewise lowest for \textsc{Mackey-Octa6} ($52.56\%$ versus $71.10\%$; Table~\ref{tab:supp_fourier}).

Figure~\ref{fig:mechanism}(b) reveals the complementary trade-off: on pose-only $64\,\text{KiB}$ fixed-state Delta-Rule retrieval, \textsc{Joint Fourier} and \textsc{Mackey-Hybrid} outperform \textsc{Mackey-Octa6} ($94.45\%$ and $94.84\%$ versus $88.49\%$ on \texttt{MC32}; $80.29\%$ and $88.18\%$ versus $55.17\%$ on \texttt{nu24}). These matched-graph results support a contribution of octahedral $\SO$ coupling to rotational cross-view generalization in Softmax KV attention, whereas uncoupled high-frequency Fourier channels favor pose-only fixed-state addressing (Appendix~\ref{app:fourier} further details framing sensitivity on \textsc{Argoverse~2}~\citep{wilson2023argoverse} and value-zeroing controls on \textsc{KITTI}).

\subsection{Zero-Shot Extension to Pretrained Models (\texorpdfstring{\textsc{Mackey-T3}}{Mackey-T3})}
\label{sec:t3}

Retraining multi-billion-parameter 3D world models from scratch is expensive, so we ask whether existing frozen models built on degree-1 nilpotent-translation blocks (\textsc{GTA}, \textsc{PRoPE}, \textsc{E-PRoPE}, \textsc{RigidPE}) can be protected against coordinate-shift quantization collapse without retraining. Our zero-shot lifting wrapper, \textbf{Mackey-T3}, constructs paired oscillatory phase features $\kappa^{-1/2}e^{i\kappa t_m}$ to approximate the pretrained translation blocks locally with zero retraining and zero extra parameters (Appendix~\ref{app:t3}, Figure~\ref{fig:supp_t3_stress}): \texttt{T3-Sin} and \texttt{T3-Adj} achieve $O(\kappa^2\|\Delta t\|^3)$ local recovery at $1.75\text{--}3.00\times$ KV width, whereas \texttt{T3-Octa6} folds this into $1.10\text{--}1.50\times$ KV width with $O(\kappa^2(\|\Delta t\|+\|\Delta t\|^2+\|\Delta t\|^3))$ recovery.

We evaluate \textsc{Mackey-T3} in controlled coordinate-shift stress tests targeting local sliding windows ($\|\Delta t\| \lesssim 20\,\mathrm{m}$) across six frozen pretrained checkpoints: \textsc{HY-WorldPlay-5.29B} and \textsc{8.56B}~\citep{worldplay2025}, \textsc{Matrix-Game-3.5-5B}~\citep{qian2026matrixgame35}, \textsc{DreamX-World-5B}~\citep{dreamx2026world}, \textsc{HandQuery}~\citep{gu2026handquery}, and \textsc{GTA}~\citep{miyato2024gta} (complete per-model results in Table~\ref{tab:supp_t3_six}). Under real \textsc{SageAttention} (\texttt{v1.0.6}) INT8 on \textsc{DreamX-World-5B} ($1.10\times$ KV width), \texttt{T3-Octa6} keeps velocity-field error at $2.9\text{--}3.5\%$ from $0\,\mathrm{m}$ to $10\,\mathrm{km}$, whereas unmodified \textsc{E-PRoPE} degrades to $21.58\text{--}22.47\%$ at $200\,\mathrm{m}$ and produces non-finite outputs at $1\,\mathrm{km}$ and $10\,\mathrm{km}$. Similarly, on \textsc{HandQuery} under real \textsc{SageAttention} INT8, \texttt{T3-Octa6} retains $0.2\,\mathrm{mm}$ mean per-vertex position error out to $1{,}000\,\mathrm{m}$, while \textsc{PRoPE} collapses at $100\text{--}200\,\mathrm{m}$ and outputs \texttt{NaN/Inf} at $500\,\mathrm{m}$. Across these tested local-window configurations, \textsc{Mackey-T3} mitigates coordinate-shift quantization collapse without retraining, while native \textsc{Mackey-$\SE$-RoPE} remains preferable when training from scratch.

\section{Related Work}
\label{sec:related}

\paragraph{Rotary and geometric positional encodings.}
Rotary Position Embedding (\textsc{RoPE})~\citep{su2024roformer} and length-extrapolation methods such as \textsc{ALiBi}~\citep{press2022alibi}, Positional Interpolation~\citep{chen2023pi}, and \textsc{YaRN}~\citep{peng2024yarn} established relative phase encoding for 1D sequences, later extended to 2D images~\citep{heo2024ropevit}, multimodal grids (\textsc{M-RoPE}~\citealp{wang2024qwen2vl}), video (\textsc{VideoRoPE}~\citealp{wei2025videorope}), and separable multi-dimensional translation-invariant attention (\textsc{STRING}~\citealp{schenck2025string}). For 3D camera geometry, Pl\"ucker-ray conditioning~\citep{sitzmann2021lfn,he2025cameractrl} injects per-pixel rays into features without explicit relative-pose attention, whereas existing relative 3D encodings split across two conflicting families. \emph{Linearly factorized encodings}---\textsc{GTA}~\citep{miyato2024gta}, \textsc{PRoPE}~\citep{li2025prope}, \textsc{UCPE}~\citep{zhang2025ucpe}, and \textsc{RigidPE}~\citep{guo2026rigidpe}---provide exact finite-dimensional $\SE$/$\mathrm{PGL}(4)$ geometry and per-token caching via homogeneous or adjoint matrices. However, Theorem~\ref{thm:nogo} forces any such scheme to be unbounded, and their degree-1 affine blocks incur $\Theta(\|t\|)$ norm growth; recentering around an initial frame $t_0$ helps isolated short clips, whereas wide-span persistent memory with unknown future queries often requires repeated history rewrites or query-time re-encoding to keep coordinates bounded. Conversely, \emph{query-dependent encodings}---\textsc{RayRoPE}~\citep{wu2026rayrope}, \textsc{WorldRoPE}~\citep{kim2026worldrope}, and \textsc{MeRoPE}~\citep{qiao2026merope}---bound activations by transforming every historical key relative to each incoming query pose, sacrificing write-once KV caching and adding $O(C_q)$ re-encoding overhead. Orthogonal Lie-group encodings (\textsc{LieRE}~\citealp{ostmeier2024liere}; \textsc{SO(3)-RoPE}~\citealp{libner2026so3rope}) act on compact or abelian domains; \textsc{Mackey-$\SE$-RoPE} unifies $\SO$ and $\R^3$ via spherical $D$-designs.

\paragraph{3D reconstruction and multi-view geometry.}
Neural scene representations progressed from per-scene optimization in \textsc{NeRF}~\citep{mildenhall2020nerf} and 3D Gaussian Splatting~\citep{kerbl20233dgs} to feed-forward geometric Transformers including \textsc{SRT}~\citep{sajjadi2022srt}, \textsc{LRM}~\citep{hong2024lrm}, \textsc{LVSM}~\citep{jin2025lvsm}, \textsc{pixelSplat}~\citep{charatan2024pixelsplat}, \textsc{MVSplat}~\citep{chen2024mvsplat}, \textsc{DUSt3R}~\citep{wang2024dust3r}, \textsc{MASt3R}~\citep{leroy2024mast3r}, \textsc{VGGT}~\citep{wang2025vggt}, \textsc{$\pi^3$}~\citep{wang2025pi3}, and persistent-state streaming perception in \textsc{CUT3R}~\citep{wang2025cut3r}, alongside single-image, monocular-depth, 4D, and 3D-world benchmark works~\citep{chen2024cascadezero123imagehighlyconsistent,chen2024liftimage3dliftingsingleimage,wen2025metricsolverslidinganchoredmetric,chen2026full4dgeneratingfullscope4d,xiang2026videoweaveunlockinggeometricconsistency,gu2026searchtoworldevaluation3dworld}. As these models scale to hundreds of views and streaming scene memory, norm-preserving per-token 3D pose encodings can improve numerical stability in cross-view attention.

\paragraph{World models, controllable video, and efficient deployment.}
World modeling spans model-based RL~\citep{ha2018worldmodels,hafner2025dreamerv3}, interactive neural game engines and video simulators~\citep{bruce2024genie,alonso2024diamond,valevski2025gamengen,brooks2024sora,nvidia2025cosmos}, and history- or geometry-aware long-horizon world models such as \textsc{DFoT}~\citep{song2025dfot}, \textsc{Aether}~\citep{aether2025}, \textsc{WorldMem}~\citep{xiao2025worldmem}, \textsc{Voyager}~\citep{huang2025voyager}, \textsc{WorldPlay}~\citep{worldplay2025}, \textsc{Matrix-Game~3.5}~\citep{qian2026matrixgame35}, and \textsc{DreamX-World}~\citep{dreamx2026world}, as well as interactive physics-grounded simulation~\citep{chen2025teleworlddynamicmultimodalsynthesis,zhang2026physomniphysicsgroundedmultiobjectscene,zhang2026tourphysicsbringingphysicsworld,zhang2026uniworldunifiedworldmodel} and controllable or long-horizon autoregressive video synthesis, planning, and few-step distillation~\citep{huang2025zero,xiang2025macrofrommicroplanninghighqualityparallelized,Zhang_2026_CVPR,xiang2026pathwisetesttimecorrectionautoregressive,wang2026directingworldfastautoregressive,huang2026cineweavertrainingfreereferencecontrollablemultishot,duan2026uncertaintydmdrestoringdiversity,duan2026learningautoregressivedirectscoredifference}. From a systems perspective, norm-preserving low-precision KV reuse complements cross-domain generalization~\citep{huang2024domainfusion}, dynamic sparse attention~\citep{xiang2025makeefficientdynamicsparse}, and orchestrated edge-ready AI workflows under the AI Flow paradigm~\citep{shao2025aiflownetworkedge,an2025aiflowperspectivesscenarios}.

\clearpage
\section{Limitations and Conclusion}
\label{sec:conclusion}

\paragraph{Limitations.}
\textsc{Mackey-$\SE$-RoPE} uses fixed-width, write-once per-token keys and a finite spherical quadrature over a chosen frequency band $[\kappa_{\min}, \kappa_{\max}]$, approximating continuous $\SO$ invariance. The order-$p$ error bound of Theorem~\ref{thm:mackey} applies locally ($\kappa\|\Delta t\|\le 2p/e$). Increasing the design strength from \texttt{Octa6} to \texttt{Icosa12} raises the approximation order at the cost of more output dimensions per band, and norm preservation alone does not ensure accurate geometric control at arbitrary ranges.
Theorem~\ref{thm:nogo} applies to continuous kernels admitting finite-dimensional pose-separable bilinear factorizations; query-dependent encoders such as \textsc{RayRoPE} and \textsc{MeRoPE} use a different factorization, achieve higher accuracy on several evaluated in-domain tasks, and remain natural alternatives when additional query-time computation and memory are acceptable.
For short clips or bounded local scenes, pose recentering and, where appropriate, scale normalization remain simple alternatives; our study targets persistent, wide-span, global-coordinate, and multi-query streaming 3D settings.
Integrating native FP8 tensor-core attention kernels, evaluating higher-order spherical harmonic degrees ($L>1$), and deploying in closed-loop embodied settings remain directions for future work (additional protocol details and diagnostics appear in Appendices~\ref{app:t3}--\ref{app:cast_nav}).

\paragraph{Conclusion.}
We prove an impossibility theorem that allows the query and key encoders to differ. Consider a continuous kernel with nontrivial translation dependence and a finite-dimensional, pose-separable bilinear factorization. Exact left-$\SE$ invariance then forces both the query and key operator norms to be unbounded over $\SE$. We construct \textbf{Mackey-$\SE$-RoPE} by discretizing Mackey's unitary representations with spherical designs. The encoding preserves feature norms and global translation invariance exactly. It approximates invariance under continuous rotations through spherical quadrature. In our experiments, Mackey improved robustness to changes in spatial scale and low-precision quantization. Reusing its write-once KV cache reduced query latency compared with re-encoding the same history for each query. Query-dependent encodings still achieved higher fidelity on some in-domain tasks.

\clearpage
\onecolumn
\appendix
\setcounter{figure}{0}
\renewcommand{\thefigure}{S\arabic{figure}}
\setcounter{table}{0}
\renewcommand{\thetable}{S\arabic{table}}
\begin{center}
  {\noindent\rule{\textwidth}{1.2pt}}\par\vspace{6pt}
  {\Large\bfseries Appendix / Supplementary Material\par}
  \vspace{4pt}
  {\noindent\rule{\textwidth}{0.8pt}}\par
\end{center}
\vspace{4pt}

\section{Complete Mathematical Proofs and Formal Verification Summary}
\label{app:proofs}

\subsection{Proof of Theorem~1 (Asymmetric Factorized \texorpdfstring{$\SE$}{SE(3)} Impossibility)}

\begin{proof}
Let $\phi, \psi : G \to \C^{d\times r}$ induce a continuous left-$G$-invariant kernel $\Psi(g_i, g_j) = \phi(g_i)^* \psi(g_j) = \tilde{\Psi}(g_i^{-1}g_j)$ on a topological group $G$ receiving a continuous homomorphism $\SE \hookrightarrow G$. Restricting to $\SE$, assume $\sup_{g\in\SE}\|\phi(g)\|_{\mathrm{op}} \le M < \infty$ (if instead $\psi$ is bounded, swap $\phi$ and $\psi$ via $\tilde{\Psi}(g^{-1})^* = \psi(e)^*\phi(g)$).

\textbf{Step 1 (Minimal realization quotient).} Define the finite-dimensional subspace
\[
  W := \operatorname{span}_\C\{\psi(g)v : g\in\SE, v\in\C^r\} \subseteq \C^d,
  \qquad
  N := \{w \in W : \phi(h)^* w = 0 \ \forall h\in\SE\},
\]
and set $V := W / N$ with $\dim_\C V = m \le d$. For any $h \in \SE$, define $\rho(h): V \to V$ on spanning elements by $\rho(h)[\psi(g)v] := [\psi(hg)v]$. To verify well-definedness, suppose $w = \sum_a \psi(g_a)v_a \in N$; then for every $h_0 \in \SE$,
\[
  \phi(h_0)^*\!\left(\sum_a \psi(h g_a)v_a\right)
  = \sum_a \tilde{\Psi}(h_0^{-1} h g_a) v_a
  = \phi(h^{-1} h_0)^* w = 0,
\]
so $\sum_a \psi(h g_a)v_a \in N$. Hence $\rho : \SE \to \mathrm{GL}(V)$ is a well-defined group homomorphism. By picking a basis $\{[\psi(g_\alpha)v_\alpha]\}_{\alpha=1}^m$ of $V$ and scalar linear functionals $\lambda_\beta([w]) := u_\beta^*\phi(h_\beta)^* w$ ($u_\beta \in \C^r$, $\beta=1,\dots,m$) that separate $V$, continuity of $h \mapsto \lambda_\beta(\rho(h)[\psi(g_\alpha)v_\alpha]) = u_\beta^*\tilde{\Psi}(h_\beta^{-1} h g_\alpha)v_\alpha$ implies continuity of $h \mapsto \rho(h)$ in $\mathrm{GL}(V)$.

\textbf{Step 2 (Invariant norm and compactness).} For any $[w] \in V$, set
\[
  \|[w]\|_V := \sup_{h_0 \in \SE} \|\phi(h_0)^* w\|_2.
\]
This is well-defined on $W/N$, positive-definite (since $[w]=0 \iff w\in N$), homogeneous, subadditive, and finite because $\|\phi(h_0)^* w\|_2 \le M\|w\|_2$. Moreover, for any $h \in \SE$,
\[
  \|\rho(h)[w]\|_V = \sup_{h_0\in\SE} \|\phi(h^{-1}h_0)^* w\|_2 = \sup_{h'\in\SE}\|\phi(h')^* w\|_2 = \|[w]\|_V.
\]
Thus $\rho(\SE)$ lies in the compact isometry group $\mathrm{Iso}(V, \|\cdot\|_V)$ of the finite-dimensional normed space $(V, \|\cdot\|_V)$, so $K := \overline{\rho(\SE)}$ is compact. Averaging any Hermitian inner product on $V$ over the normalized Haar measure of $K$ (Weyl's unitary trick) yields a $K$-invariant inner product $\ip{\cdot}{\cdot}_K$ making $\rho : \SE \to \mathrm{U}(V, \ip{\cdot}{\cdot}_K)$ unitary.

\textbf{Step 3 ($\SO$-invariance of the translation spectrum).} Restricting $\rho$ to the abelian normal subgroup $\R^3 \trianglelefteq \SE$ gives a continuous finite-dimensional unitary representation of $\R^3$. By Stone--SNAG / spectral decomposition of commuting unitary matrices, $V$ decomposes orthogonally into finitely many joint character eigenspaces:
\[
  V = \bigoplus_{\xi \in \Omega} V_\xi, \qquad \rho(I, t)|_{V_\xi} = e^{i\ip{\xi}{t}}\,\mathrm{id}_{V_\xi},
\]
with $|\Omega| \le m < \infty$. In $\SE$, conjugation satisfies $(R,0)(I,t)(R^{-1},0) = (I, Rt)$ for all $R \in \SO$ and $t \in \R^3$. Hence for $v \in V_\xi$,
\[
  \rho(I, t)\big(\rho(R,0)v\big) = \rho(R,0)\rho(I, R^{-1}t)v = e^{i\ip{\xi}{R^{-1}t}}\rho(R,0)v = e^{i\ip{R\xi}{t}}\rho(R,0)v,
\]
showing $\rho(R,0)V_\xi = V_{R\xi}$ and therefore $R\Omega = \Omega$ for every $R \in \SO$. Every non-zero orbit $\{R\xi : R\in\SO\}$ in $\R^3$ is a 2-sphere of radius $\|\xi\|_2 > 0$, which is infinite. Since $\Omega$ is finite, we must have $\Omega \subseteq \{0\}$. Consequently $\rho(I, t) = \mathrm{id}_V$ for all $t \in \R^3$. Since $C([w]) := \phi(e)^*w$ is well-defined on $V = W/N$ (as $N \subseteq \ker\phi(e)^*$), for all $(R, t) \in \SE$ and $v \in \C^r$,
\[
  \tilde{\Psi}(R, t)v = \phi(e)^*\psi(R, t)v = C\big(\rho(I, t)[\psi(R,0)v]\big) = C\big([\psi(R,0)v]\big) = \tilde{\Psi}(R,0)v. \qedhere
\]
\end{proof}

\subsection{Proposition~1: Stochastic RMS Scaling Law (Floating-Point vs.\ Fixed-Point Horizons)}

\begin{proposition}[Float Linear Drift vs.\ Fixed-Point Quadratic Collapse]
\label{prop:horizon}
Fix head dimension $d$ and intrinsic scale $c>0$ as relative precision $\varepsilon\to 0$. Consider a degree-1 nilpotent-translation exact $\SE$ representation (\textnormal{\textsc{GTA}}, \textnormal{\textsc{PRoPE}}, \textnormal{\textsc{RigidPE}}) in the non-saturated large-translation regime $1 \le c\|t_i\|, c\|t_j\| \le \varepsilon^{-1}$ whose transformed vectors split into complementary blocks $\tilde{q}_i = (\tilde{q}_{i,\mathrm{A}}, \tilde{q}_{i,\mathrm{B}})$ and $\tilde{k}_j = (\tilde{k}_{j,\mathrm{A}}, \tilde{k}_{j,\mathrm{B}})$ with $\|\tilde{q}_{i,\mathrm{A}}\|_2 = \Theta(\|q_i\|_2)$, $\|\tilde{q}_{i,\mathrm{B}}\|_2 = \Theta(c\|t_i\|\|q_i\|_2)$, $\|\tilde{k}_{j,\mathrm{A}}\|_2 = \Theta(c\|t_j\|\|k_j\|_2)$, and $\|\tilde{k}_{j,\mathrm{B}}\|_2 = \Theta(\|k_j\|_2)$, canceling to $|s_{ij}| = \Theta(\|q_i\|_2\|k_j\|_2)$ for nearby cameras ($\|t_i - t_j\| = O(1)$). Under zero-mean coordinate-wise and $Q/K$-independent quantization noise $(\eta_i, \zeta_j)$ with precision $\varepsilon \in (0,1)$ and non-degenerate overlap $\sum_a |\tilde{q}_{i,a}|^2|\tilde{k}_{j,a}|^2 = \Theta(c^2(\|t_i\|^2+\|t_j\|^2)\|q_i\|_2^2\|k_j\|_2^2)$:
\begin{enumerate}[leftmargin=1.4em, itemsep=2pt]
  \item \textbf{Per-element floating-point (e.g., BF16 $\varepsilon = 2^{-7}$, block-scaled FP8 $\varepsilon = 2^{-3}$):} Coordinate-wise noise $\mathbb{E}[|\eta_{i,a}|^2] = \varepsilon^2|\tilde{q}_{i,a}|^2$ yields linear error $\mathbb{E}[|\hat{s}_{ij}-s_{ij}|^2]^{1/2} = \Theta(\varepsilon c(\|t_i\|+\|t_j\|)\|q_i\|_2\|k_j\|_2)$ and critical horizon $\|t\|_{\mathrm{crit}}^{\mathrm{fp}} = \Theta(c^{-1}\varepsilon^{-1})$.
  \item \textbf{Shared per-token fixed-point (e.g., INT8, $L_\varepsilon = \Theta(\varepsilon^{-1})$):} Given the inputs, a shared per-token step $\Delta_i \propto \|\tilde{q}_i\|_\infty / L_\varepsilon = \Theta(\varepsilon c\|t_i\|\|q_i\|_2)$ bounds every coordinate's noise variance by $O(\Delta_i^2)$ and injects $\Theta(\Delta_i^2)$ variance across the $O(1)$ block $\tilde{q}_{i,\mathrm{A}}$ overlapping with the $\Theta(c\|t_j\|\|k_j\|_2)$ block $\tilde{k}_{j,\mathrm{A}}$, producing quadratic cancellation $\mathbb{E}[|\hat{s}_{ij}-s_{ij}|^2]^{1/2} = \Theta(\varepsilon c^2\|t_i\|\|t_j\|\|q_i\|_2\|k_j\|_2)$ and critical horizon $\|t\|_{\mathrm{crit}}^{\mathrm{int8}} = \Theta(c^{-1}\varepsilon^{-1/2})$.
\end{enumerate}
Hence fixed-point and floating-point horizons separate asymptotically by $\Theta(\varepsilon^{-1/2})$, whereas any isometric encoding ($\|\mathcal{U}(g)x\|_2 \equiv \|x\|_2$) achieves a uniform $O(\varepsilon\|q_i\|_2\|k_j\|_2)$ bound ($\|t\|_{\mathrm{crit}} = \infty$) under both regimes.
\end{proposition}

\begin{proof}
Expanding $\hat{s}_{ij} - s_{ij} = \ip{\eta_i}{\tilde{k}_j} + \ip{\tilde{q}_i}{\zeta_j} + \ip{\eta_i}{\zeta_j}$ and using zero-mean independence gives
\[
  \mathbb{E}[|\hat{s}_{ij}-s_{ij}|^2]
  = \sum_a \mathbb{E}[|\eta_{i,a}|^2]\,|\tilde{k}_{j,a}|^2 + \sum_a |\tilde{q}_{i,a}|^2\,\mathbb{E}[|\zeta_{j,a}|^2] + \sum_a \mathbb{E}[|\eta_{i,a}|^2]\,\mathbb{E}[|\zeta_{j,a}|^2].
\]
In Case~(1), $\mathbb{E}[|\eta_{i,a}|^2] = \varepsilon^2|\tilde{q}_{i,a}|^2$ and $\mathbb{E}[|\zeta_{j,a}|^2] = \varepsilon^2|\tilde{k}_{j,a}|^2$, so the leading two terms equal $2\varepsilon^2\sum_a |\tilde{q}_{i,a}|^2|\tilde{k}_{j,a}|^2 = \Theta(\varepsilon^2 c^2(\|t_i\|^2+\|t_j\|^2)\|q_i\|_2^2\|k_j\|_2^2)$, while the third term is smaller by $\varepsilon^2$. Taking square roots gives $\Theta(\varepsilon c(\|t_i\|+\|t_j\|)\|q_i\|_2\|k_j\|_2)$ and $\|t\|_{\mathrm{crit}}^{\mathrm{fp}} = \Theta(c^{-1}\varepsilon^{-1})$.

In Case~(2), conditional on $(\tilde{q}_i, \tilde{k}_j)$, each coordinate satisfies $\mathbb{E}[|\eta_{i,a}|^2] = O(\Delta_i^2)$ with $\Theta(\Delta_i^2)$ variance on the overlapping $O(1)$ block $\tilde{q}_{i,\mathrm{A}}$, so summing against $|\tilde{k}_{j,a}|^2$ yields $\Theta(\varepsilon^2 c^2\|t_i\|^2\|q_i\|_2^2 \cdot c^2\|t_j\|^2\|k_j\|_2^2)$ (and identically for the second term; the third term is $O(\varepsilon^4 c^4\|t_i\|^2\|t_j\|^2) = o(\cdot)$). Taking square roots gives $\Theta(\varepsilon c^2\|t_i\|\|t_j\|\|q_i\|_2\|k_j\|_2)$ and $\|t\|_{\mathrm{crit}}^{\mathrm{int8}} = \Theta(c^{-1}\varepsilon^{-1/2})$. For an isometry, $\|\tilde{q}_i\|_2 = \|q_i\|_2$ and $\|\tilde{k}_j\|_2 = \|k_j\|_2$ identically, yielding $O(\varepsilon\|q_i\|_2\|k_j\|_2)$ in both cases.
\end{proof}

\subsection{Proof of Theorem~2, Proposition~2 (Uniqueness), and Cody--Waite Reduction}

\begin{proof}[Proof of Theorem~2]
Let $\{(\omega_m, w_m)\}_{m=1}^M$ be a centrally symmetric spherical $D$-design (or positive-weight antipodal degree-$D$ cubature rule with paired weights $w_{m+M_h} = w_m$) with $D \ge 2L$, hemisphere nodes $m=1,\dots,M_h$, and real-valued spherical harmonics $\{Y_{\ell m'}\}$ orthonormal with respect to $d\omega/(4\pi)$. Define $f_{R,x}(\omega) = \sum_{\ell=0}^L \sum_{m'} i^\ell x_{\ell m'} Y_{\ell m'}(R^{-1}\omega)$ and $[\mathcal{U}_\kappa(R,t)x]_m := \sqrt{2w_m}\,e^{i\kappa\ip{\omega_m}{t}}f_{R,x}(\omega_m)$. Since $Y_{\ell m'}(-\omega) = (-1)^\ell Y_{\ell m'}(\omega)$, $f_{R,x}(-\omega) = \overline{f_{R,x}(\omega)}$, and $e^{i\kappa\ip{-\omega}{t}} = \overline{e^{i\kappa\ip{\omega}{t}}}$.

\textbf{(1) Exact Isometry.} For any $x, y \in \R^{(L+1)^2}$, using antipodal pairing and $|e^{i\kappa\ip{\omega_m}{t}}|=1$,
\begin{align*}
  \operatorname{Re}\ip{\mathcal{U}_\kappa(R,t)x}{\mathcal{U}_\kappa(R,t)y}_{\C^{M_h}}
  &= \sum_{m=1}^{M_h} 2w_m \operatorname{Re}\!\big(\overline{f_{R,x}(\omega_m)}\,f_{R,y}(\omega_m)\big)
   = \sum_{m=1}^M w_m\,\overline{f_{R,x}(\omega_m)}\,f_{R,y}(\omega_m) \\
  &= \frac{1}{4\pi}\int_{S^2} \overline{f_{R,x}(\omega)}\,f_{R,y}(\omega)\,d\omega
   = \ip{x}{y}_{\R^{(L+1)^2}},
\end{align*}
where the third equality is exact because $\overline{f_{R,x}}f_{R,y}$ is a spherical polynomial of degree $\le 2L \le D$, and the fourth uses $\SO$-invariance of surface measure $d\omega$ and orthonormality of $\{Y_{\ell m'}\}$. Hence $\mathcal{U}_\kappa^*\mathcal{U}_\kappa = I$.

\textbf{(2) Exact Global $\R^3$ Translation Invariance.} Replacing $t_i, t_j$ by $t_i + t_0, t_j + t_0$ multiplies $\overline{[\mathcal{U}_\kappa(g_i)q_i]_m}[\mathcal{U}_\kappa(g_j)k_j]_m$ by $e^{-i\kappa\ip{\omega_m}{t_0}} e^{i\kappa\ip{\omega_m}{t_0}} = 1$ at every node $m$.

\textbf{(3) First-Order Recovery ($L=1$).} Expanding $e^{i\kappa\ip{\omega_m}{\Delta t}} = 1 + i\kappa\ip{\omega_m}{\Delta t} + O(\kappa^2\|\Delta t\|^2)$ in the discrete inner product $\sum_{m=1}^M w_m e^{i\kappa\ip{\omega_m}{\Delta t}}\overline{f_{R_i,q_i}(\omega_m)}f_{R_j,k_j}(\omega_m)$ and applying exact degree-3 integration ($\sum_m w_m \omega_m = 0$, $\sum_m w_m \omega_m\omega_m^\top = \frac{1}{3}I_3$, $\sum_m w_m \omega_{m,a}\omega_{m,b}\omega_{m,c} = 0$) gives
\[
  q_{i,0}k_{j,0} + \ip{R_i q_{i,1}}{R_j k_{j,1}} - \tfrac{\kappa}{\sqrt{3}}\big(q_{i,0}\ip{R_j k_{j,1}}{\Delta t} - k_{j,0}\ip{R_i q_{i,1}}{\Delta t}\big) + O(\kappa^2\|\Delta t\|^2).
\]

\textbf{(4) Order-$p$ $\SO$ Quadrature Bound (Super-Exponential in $D$).} If $\Delta t = 0$, the error vanishes identically by exact degree-$D$ integration ($D \ge 2L$). For $r = \kappa\|\Delta t\| > 0$, write $F(\omega) := \overline{f_{R_i,q_i}(\omega)}f_{R_j,k_j}(\omega)$ (degree $\le 2L$) and expand $e^{i\kappa\ip{\omega}{\Delta t}}$ via the Jacobi--Anger plane-wave series:
\[
  e^{i\kappa\ip{\omega}{\Delta t}} = \sum_{\ell=0}^\infty (2\ell+1)i^\ell j_\ell(\kappa\|\Delta t\|)\,P_\ell(\ip{\omega}{\widehat{\Delta t}}).
\]
Every term with $\ell \le D - 2L$ produces a product $P_\ell(\cdot)F(\omega)$ of total degree $\le D$, which the degree-$D$ cubature integrates identically to $\frac{1}{4\pi}\int_{S^2}$. For $\ell \ge p := D - 2L + 1$, $|P_\ell|\le 1$, and Cauchy--Schwarz with exact isometry bounds both the discrete sum $\sum_m w_m |F(\omega_m)|$ and integral $\frac{1}{4\pi}\int |F(\omega)|d\omega$ by $\|q_i\|_2\|k_j\|_2$, giving a triangle-inequality prefactor $C_L = 2$:
\[
  \big|\operatorname{Re}\ip{\mathcal{U}_\kappa(g_i)q_i}{\mathcal{U}_\kappa(g_j)k_j} - \mathcal{I}_\kappa(g_i^{-1}g_j)\big|
  \le 2\|q_i\|_2\|k_j\|_2 \sum_{\ell \ge p} (2\ell+1)\,|j_\ell(\kappa\|\Delta t\|)|.
\]
Applying the spherical Bessel bound $|j_\ell(r)| \le \frac{r^\ell}{(2\ell+1)!!}$ gives $(2\ell+1)|j_\ell(r)| \le \frac{r^\ell}{(2\ell-1)!!} =: a_\ell$. For $\ell \ge p := D - 2L + 1 \ge 1$, consecutive terms satisfy $a_{\ell+1}/a_\ell = r/(2\ell+1) \le r/(2p+1) < r/(2p)$, so for $r = \kappa\|\Delta t\| \le 2p/e$ the tail is bounded by a geometric series with ratio at most $1/e$: $\sum_{\ell\ge p} a_\ell \le \frac{e}{e-1}\frac{r^p}{(2p-1)!!}$. Applying the non-asymptotic Stirling bound $(2p-1)!! = \frac{(2p)!}{2^p p!} \ge \frac{\sqrt{4\pi p}(2p/e)^{2p}}{2^p e\sqrt{p}(p/e)^p} = \frac{2\sqrt{\pi}}{e}(2p/e)^p \ge (2p/e)^p$ to the leading term yields $\le \frac{2e}{e-1}\|q_i\|_2\|k_j\|_2 (e\kappa\|\Delta t\|/(2p))^p$.
\end{proof}

\begin{proposition}[Delsarte--Goethals--Seidel Minimality and Uniqueness]
Any centrally symmetric spherical $(2k+1)$-design (or positive-weight antipodal degree-$(2k+1)$ cubature rule) on $S^2$ has $M \ge 2\binom{k+2}{2} = (k+1)(k+2)$~\citep{delsarte1977spherical}. For $L=1$ ($k=1, D=3$), $M=6$ is uniquely attained up to $\mathrm{O}(3)$ by \texttt{octa6} ($w_m=1/6$, orthogonal axes: setting $U=[\sqrt{6w_1}\omega_1, \sqrt{6w_2}\omega_2, \sqrt{6w_3}\omega_3]$ gives $UU^\top=I_3 \implies U\in\mathrm{O}(3) \implies U^\top U = I_3$). For $k=2$ ($D=5$), $M=12$ is uniquely attained up to $\mathrm{O}(3)$ by \texttt{icosa12}~\citep{delsarte1977spherical,bannai1980tight}.
\end{proposition}

\paragraph{Cody--Waite FP32 Range Reduction.} In our fused Triton kernels, phase arguments $a = \kappa\ip{\omega_m}{t}$ are reduced modulo $2\pi$ in FP32 using a two-step Cody--Waite split~\citep{cody1980software} with 16 zero trailing mantissa bits ($\mathrm{TWO\_PI\_HI} = 6.28125$, $\mathrm{TWO\_PI\_LO} = 2\pi - 6.28125$), retaining $\approx 5.2\times 10^{-7}$ $\cos/\sin$ accuracy across $|a| \le 30{,}000$ (distinct from FP64$\to$FP32 input coordinate rounding at $t=10\,\text{km}$).

\paragraph{Lean 4 Formal Verification Summary and Scope.} Forty-eight declarations across 11 Lean~4 modules (covering Theorem~1, Proposition~1, Theorem~2 instantiated at $L=1$, Proposition~2 including 3D equiangular-line rigidity for \texttt{icosa12}, Theorem~3, and Corollaries~3a--3b, using explicit constants such as $6$ and a $(1-r)^{-1}$ geometric-tail factor for $r<1$, distinct from the tighter $\frac{2e}{e-1}$ analytic constant proved in the paper text) were cleanly compiled from scratch against only the three standard Lean axioms (\texttt{propext}, \texttt{Classical.choice}, \texttt{Quot.sound}) with zero \texttt{sorry}s. General $L>1$ spherical-harmonic specializations and all empirical or hardware claims lie outside the Lean theorem list.

\section{Zero-Shot Asymptotic Gauge Lifting (\textsc{Mackey-T3}) and Six-Model Diagnostics}
\label{app:t3}

A broad family of deployed non-unitary factorized $\SE$ encodings (\textsc{GTA}, \textsc{PRoPE}, \textsc{E-PRoPE}, \textsc{RigidPE}) acts on each $d_b$-dimensional feature block via a degree-1 nilpotent-translation representation (optionally conjugated by per-view intrinsics $K_i$):
\[
  \rho(R, t) = \Big(I + \sum_{m=1}^3 t_m N_m\Big)\rho_0(R), \qquad N_a N_b = 0, \qquad \rho_0(R) N_a \rho_0(R)^\top = \sum_b R_{ba} N_b.
\]
Here $\rho_0 : \SO \to \mathrm{O}(d_b)$ is an orthogonal representation. For invertible per-view intrinsic matrices $K_i$, we define the effective relative representation $\rho_{\mathrm{eff}}(g_i)^{-1}\rho_{\mathrm{eff}}(g_j) := K_i \rho(g_i)^{-1}\rho(g_j) K_j^{-1}$.

\begin{theorem}[Unified Zero-Shot Asymptotic Gauge Lifting]
Let $N_m = U_m\Sigma_m V_m^\top$ be compact SVDs of rank $r_m$, and absorb optional intrinsics into $\hat{q}_i = K_i^\top q_i$, $\hat{k}_j = K_j^{-1}k_j$, $\hat{v}_j = K_j^{-1}v_j$. For $\kappa > 0$, define \texttt{T3-Sin} into $\R^{d_b}\oplus\bigoplus_{m=1}^3 \C^{r_m} \cong \R^{d_b + 2\sum_m r_m}$ by
\begin{align*}
  \Phi_\kappa(g_i)q_i &:= \Big(\rho_0(R_i)\hat{q}_i,\;\big\{\kappa^{-1/2}e^{i\kappa t_{i,m}}\Sigma_m^{1/2}U_m^\top\rho_0(R_i)\hat{q}_i\big\}_{m=1}^3\Big), \\
  \Psi_\kappa(g_j)k_j &:= \Big(\rho_0(R_j)\hat{k}_j,\;\big\{-i\kappa^{-1/2}e^{i\kappa t_{j,m}}\Sigma_m^{1/2}V_m^\top\rho_0(R_j)\hat{k}_j\big\}_{m=1}^3\Big),
\end{align*}
with identical key/value map $\Psi_\kappa(g_j)v_j$ and output decoder
\[
  \mathcal{D}_\kappa(g_i)\big(\bar{o}_0,\{\bar{o}_m\}\big)
  := K_i\rho_0(R_i)^\top\!\Big(\bar{o}_0 + \sum_{m=1}^3 U_m\Sigma_m^{1/2}\operatorname{Re}\big(\kappa^{-1/2}e^{-i\kappa t_{i,m}}\bar{o}_m\big)\Big).
\] Then with $\Delta t = t_j - t_i$:
\begin{enumerate}[leftmargin=1.4em, itemsep=1.5pt]
  \item \textbf{Third-order recovery:} $\operatorname{Re}\ip{\Phi_\kappa(g_i)q_i}{\Psi_\kappa(g_j)k_j} = q_i^\top \rho_{\mathrm{eff}}(g_i)^{-1}\rho_{\mathrm{eff}}(g_j)k_j - \frac{\kappa^2}{6}\sum_m \Delta t_m^3 \ip{\rho_0(R_i)\hat{q}_i}{N_m\rho_0(R_j)\hat{k}_j} + O(\kappa^4\|\Delta t\|^5)$ and $\mathcal{D}_\kappa(g_i)(\Psi_\kappa(g_j)v_j) = \rho_{\mathrm{eff}}(g_i)^{-1}\rho_{\mathrm{eff}}(g_j)v_j + O(\kappa^2\|\Delta t\|^3)$.
  \item \textbf{Exact global $\R^3$ invariance and bounded norm:} $\|\Phi_\kappa(g)x\|_2, \|\Psi_\kappa(g)x\|_2 \le \sqrt{1 + \kappa^{-1}\sum_m\|N_m\|_2}\,\|\hat{x}\|_2 = O(\kappa^{-1/2})$, independent of $t\in\R^3$.
\end{enumerate}
\end{theorem}

\begin{proof}
Using $\operatorname{Re}\big(\overline{e^{i\kappa t_{i,m}}}(-i e^{i\kappa t_{j,m}})\big) = \operatorname{Re}(-i e^{i\kappa\Delta t_m}) = \sin(\kappa\Delta t_m)$ and $U_m\Sigma_m V_m^\top = N_m$,
\[
  \operatorname{Re}\ip{\Phi_\kappa(g_i)q_i}{\Psi_\kappa(g_j)k_j}
  = \ip{\rho_0(R_i)\hat{q}_i}{\rho_0(R_j)\hat{k}_j} + \sum_{m=1}^3 \frac{\sin(\kappa\Delta t_m)}{\kappa}\,\ip{\rho_0(R_i)\hat{q}_i}{N_m\rho_0(R_j)\hat{k}_j}.
\]
Substituting $\sin(\kappa\Delta t_m)/\kappa = \Delta t_m - \frac{\kappa^2}{6}\Delta t_m^3 + O(\kappa^4\Delta t_m^5)$ yields the logit identity; the value decoder uses the same $\sin(\kappa\Delta t_m)/\kappa$ expansion. Norm boundedness follows directly from $|e^{i\kappa t_{i,m}}| = 1$ and $\|U_m\Sigma_m^{1/2}\|_2^2 = \|N_m\|_2$.
\end{proof}

\paragraph{Specializations (Corollaries~3a--3b), Explicit \texttt{T3-Octa6} Construction, and Error-Order Distinction.}
Let $d := \|\Delta t\|$. For \textsc{GTA}/\textsc{PRoPE}/\textsc{E-PRoPE} ($d_b=4, r_m=1$, with $\rho_0(R)=\operatorname{diag}(R,1)$ and $N_m = e_m e_4^\top$), symmetric \texttt{T3-Sin} maps $4\text{D}\!\to\!10\text{D}$ ($1.75\times$ KV on $32\text{D}$-$\SE$/$64\text{D}$ heads) with pure third-order recovery $O(\kappa^2 d^3)$ and symmetric $O(\kappa^{-1/2})$ norm. To reduce KV expansion further, \texttt{T3-Octa6} folds the $0$-th and $1$-st order terms into a single \texttt{octa6} block ($4\text{D}\!\to\!6\text{D}$ via $\C^3 \cong \R^6$): writing $u_i := R_i\hat{q}_{i,1:3}$ and $u_j := R_j\hat{k}_{j,1:3}$,
\begin{align*}
  \Phi_\kappa^{\mathrm{octa}}(g_i)q_i &:= \Big\{e^{i\kappa t_{i,m}}\big(\tfrac{\kappa}{3}\hat{q}_{i,4} + i\,u_{i,m}\big)\Big\}_{m=1}^3, \\
  \Psi_\kappa^{\mathrm{octa}}(g_j)k_j &:= \Big\{e^{i\kappa t_{j,m}}\big(\tfrac{1}{\kappa}\hat{k}_{j,4} + i\,u_{j,m}\big)\Big\}_{m=1}^3,
\end{align*}
with identical value map $\Psi_\kappa^{\mathrm{octa}}(g_j)v_j$ and adjoint decoder $\mathcal{D}_\kappa^{\mathrm{octa}}(g_i)(\{\bar{o}_m\}) := K_i\big(R_i^\top \operatorname{Im}(\tilde{o}),\,\frac{\kappa}{3}\sum_{m=1}^3 \operatorname{Re}(\tilde{o}_m)\big)$, where $\tilde{o}_m := e^{-i\kappa t_{i,m}}\bar{o}_m$. Expanding the real inner product yields
\[
  \operatorname{Re}\ip{\Phi_\kappa^{\mathrm{octa}}(g_i)q_i}{\Psi_\kappa^{\mathrm{octa}}(g_j)k_j}
  = \sum_{m=1}^3 \Big[\big(\tfrac{1}{3}\hat{q}_{i,4}\hat{k}_{j,4} + u_{i,m}u_{j,m}\big)\cos(\kappa\Delta t_m) + u_{i,m}\hat{k}_{j,4}\frac{\sin(\kappa\Delta t_m)}{\kappa} - \tfrac{\kappa}{3}\hat{q}_{i,4}u_{j,m}\sin(\kappa\Delta t_m)\Big],
\]
which preserves exact global $\R^3$ translation invariance and bounded norms ($O(1)$ on queries and $O(\kappa^{-1})$ on keys/values) while reducing KV overhead to $1.10\times$ (\textsc{DreamX-World-5B}), $1.125\times$ (\textsc{Matrix-Game-3.5} \texttt{sf13}), and $1.25\times$ (\textsc{HY-WorldPlay-5.29B/8.56B}, \textsc{GTA}). Compared with \texttt{T3-Sin}, the cosine attenuation ($1-\cos(\kappa\Delta t_m)=O(\kappa^2 d^2)$) and reverse cross-term ($-\frac{\kappa}{3}\sin(\kappa\Delta t_m)=O(\kappa^2 d)$) trade pure $O(\kappa^2 d^3)$ accuracy for $O(\kappa^2(d + d^2 + d^3))$ local recovery (and analogously for $\mathcal{D}_\kappa^{\mathrm{octa}}(g_i)(\Psi_\kappa^{\mathrm{octa}}(g_j)v_j)$). For \textsc{RigidPE} ($d_b=6, r_m=2$), \texttt{T3-Adj} lifts $6\text{D}\!\to\!18\text{D}$ ($3.00\times$ KV) with pure $O(\kappa^2 d^3)$ recovery and $O(\kappa^{-1/2})$ norm. Passing \texttt{scale}=$1/\sqrt{d_{\mathrm{orig}}}$ preserves pretrained softmax temperature with zero extra parameters. On 5.29B \textsc{HY-WorldPlay} ($20\,\text{m}$ single windows), $\kappa=0.20$ phase-wraps ($\Delta\cos=0.470/0.360$); lowering $\kappa=0.02$ restores $0\,\text{m}$ alignment (\texttt{T3-Sin} $\Delta\cos=0.9975$ vs.\ \texttt{T3-Octa6} $0.9825$) while both incur elevated per-token \texttt{Sim-QK-INT8} error ($36.4\text{--}55.1\%$) via $O(\varepsilon\kappa^{-1})$ scaling---illustrating the recovery--quantization trade-off of these \texttt{T3} constructions.

\begin{table}[!ht]
  \centering
  \caption{\textbf{Zero-shot \textsc{Mackey-T3} across six frozen third-party pretrained checkpoints (zero retraining, zero learned parameters).} Isolated short clips can recenter poses in FP32/FP64 before BF16 inference; \textsc{Mackey-T3} targets sliding-window contexts ($d \lesssim 20\,\text{m}$) with drifting world coordinates.}
  \label{tab:supp_t3_six}
  \footnotesize
  \renewcommand{\arraystretch}{1.08}
  \setlength{\tabcolsep}{4.0pt}
  \begin{tabular}{@{} >{\raggedright\arraybackslash}p{0.21\textwidth} c >{\raggedright\arraybackslash}p{0.15\textwidth} >{\raggedright\arraybackslash}p{0.48\textwidth} @{}}
    \toprule
    \textbf{Pretrained Model} & \textbf{Base} & \textbf{T3 (KV)} & \textbf{Verified Matched-Condition Zero-Shot Result} \\
    \midrule
    \textsc{HY-WorldPlay-5.29B} (10 scenes) & \textsc{PRoPE} & \texttt{T3-Octa6} ($1.25\times$) & \texttt{Sim-QK-INT8}: $200\,\text{m}$ $31.19$ vs.\ $15.26\,\text{dB}$; $500\,\text{m}$ $31.85$ vs.\ $15.89\,\text{dB}$; $10\,\text{km}$ $29.73\,\text{dB}$ (\textsc{PRoPE} not evaluated at $10\,\text{km}$ in this config). \\
    \textsc{HY-WorldPlay-8.56B} & \textsc{PRoPE} & \texttt{T3-Octa6} ($1.25\times$) & \texttt{Sim-QK-INT8}: mitigates coordinate-shift drift out to $10\,\text{km}$. \\
    \textsc{Matrix-Game-3.5-5B} & \textsc{PRoPE} & \texttt{T3-Octa6} ($1.125\times$/$1.5\times$) & Real \textsc{SageAttention} / INT8: stabilizes sliding-window shift. \\
    \textsc{DreamX-World-5B} (30L, 3-chunk) & \textsc{E-PRoPE} & \texttt{T3-Octa6} ($1.10\times$) & Real \texttt{sageattention==1.0.6}: \texttt{T3} holds $2.9\text{--}3.5\%$ velocity err.\ across $0\,\text{m}\text{--}10\,\text{km}$ ($2.94\text{--}3.15\%$ at $10\,\text{km}$); base is $21.58\text{--}22.47\%$ at $200\,\text{m}$ and \textbf{non-finite (\texttt{NaN/Inf})} at $1\,\text{km}$ \& $10\,\text{km}$. \\
    \textsc{HandQuery} (4D Hand) & \textsc{PRoPE} & \texttt{T3-Octa6}/\texttt{Sin} ($1.5\times$/$2.5\times$) & Real \textsc{SageAttention~1.0.6} INT8: retains $0.2\,\text{mm}$ MPVPE to $1{,}000\,\text{m}$ vs.\ \textsc{PRoPE} collapse at $100\text{--}200\,\text{m}$ and \texttt{NaN/Inf} at $500\,\text{m}$. \\
    \textsc{GTA} Multi-View & \textsc{GTA} & \texttt{T3-Octa6}/\texttt{Sin} ($1.25\times$/$1.75\times$) & INT8 / global shift: preserves multi-view attention logits. \\
    \bottomrule
  \end{tabular}
\end{table}

\begin{figure}[!ht]
  \centering
  \includegraphics[width=0.98\textwidth]{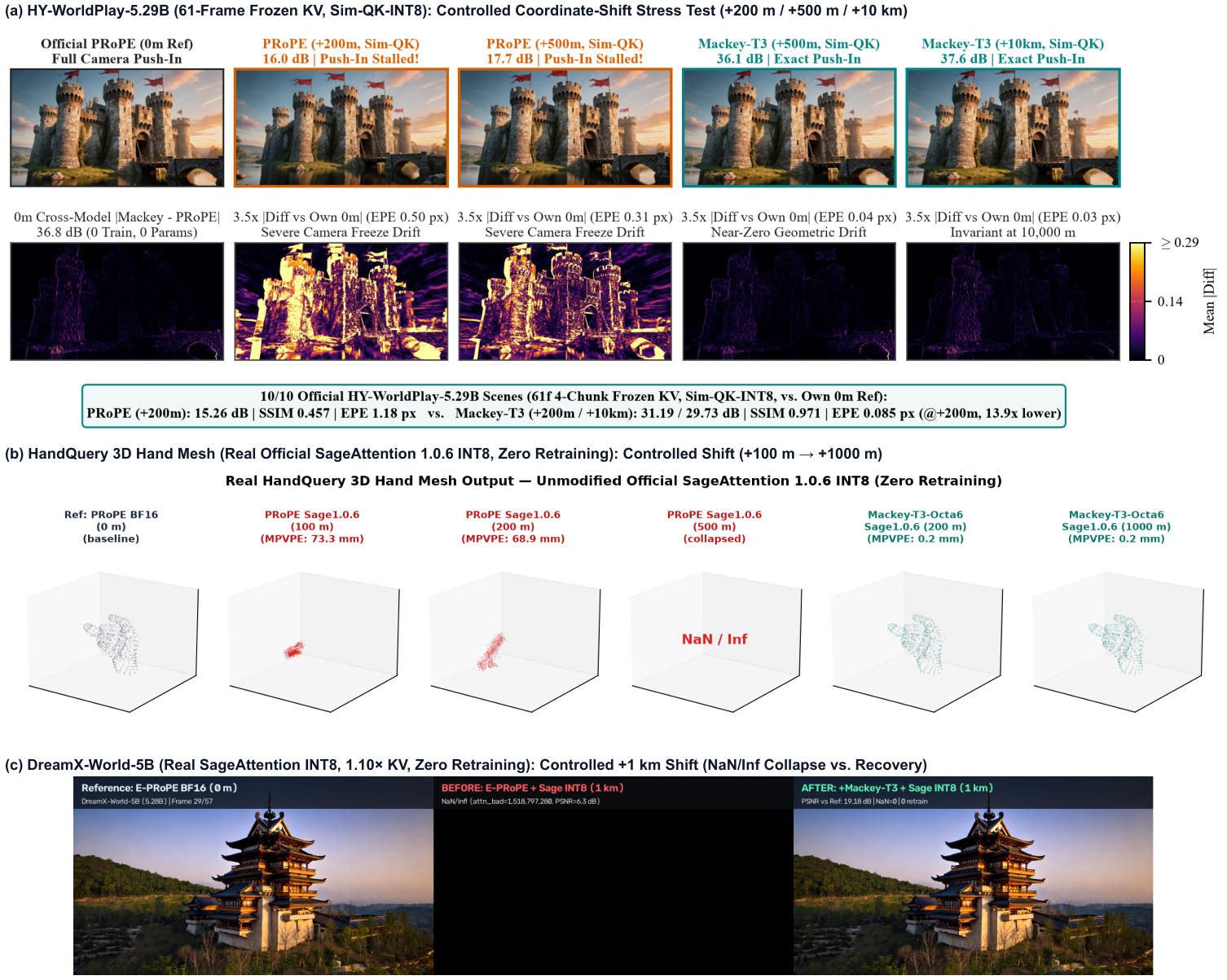}
  \caption{\textbf{Controlled coordinate-shift stress tests for zero-shot \textsc{Mackey-T3} across three unmodified pretrained models (zero retraining, zero learned parameters).} These stress tests emulate global coordinate drift in write-once frozen KV caches where per-clip recentering is unavailable. \textbf{(a)}~\textsc{HY-WorldPlay-5.29B} 61-frame frozen-KV camera push-in (\texttt{Sim-QK-INT8}): \textsc{PRoPE} stalls under $+200\text{--}500\,\mathrm{m}$ offsets (bright $3.5\times|\text{Diff}|$ heatmaps), whereas \textsc{Mackey-T3} preserves the push-in out to $+10\,\mathrm{km}$. \textbf{(b)}~\textsc{HandQuery} 3D hand mesh under unmodified official \textsc{SageAttention~1.0.6} INT8: \textsc{PRoPE} collapses at $100\text{--}200\,\mathrm{m}$ and produces \texttt{NaN/Inf} at $500\,\mathrm{m}$, whereas \textsc{Mackey-T3-Octa6} retains $0.2\,\mathrm{mm}$ MPVPE to $1{,}000\,\mathrm{m}$. \textbf{(c)}~\textsc{DreamX-World-5B} under real \textsc{SageAttention} INT8 ($1.10\times$ KV): \textsc{E-PRoPE} produces non-finite black frames at $+1\,\mathrm{km}$, which zero-shot \textsc{Mackey-T3} restores.}
  \label{fig:supp_t3_stress}
\end{figure}

\paragraph{Hardware Failure Attribution Ladder.}
To separate FP16 accumulation overflow from per-block INT8 $Q/K$ quantization error inside \textsc{SageAttention} (\texttt{v1.0.6}), we evaluate a matched control ladder spanning the production Triton kernel (arm~\texttt{A}), a one-line FP32 $P@V$ modification in Triton (arm~\texttt{B}), matched PyTorch reference implementations (\texttt{B\_ref}, \texttt{C}, \texttt{D}, \texttt{E}), and standard SDPA (\texttt{F}).

Replacing FP16 with FP32 in the $P@V$ accumulation (arm~\texttt{B}) restores finite outputs in all $15/15$ tested failing production-kernel configurations at $200\text{--}1{,}000\,\text{m}$, showing that production \texttt{NaN/Inf} failures depend on actual $P@V$ products and accumulations rather than a universal $V$-magnitude threshold. The matched reference arms (\texttt{B\_ref}--\texttt{E}, holding \texttt{smooth\_k} fixed within each comparison) further isolate residual per-block INT8 $Q/K$ quantization error, while revealing cross-implementation gaps between production and reference kernels at both mid-range offsets (up to $48.52\%$ output discrepancy at $200\,\text{m}$) and extreme offsets (for example, on \textsc{DreamX-World-5B} at $10\,\text{km}$, Triton arm~\texttt{B} is non-finite whereas \texttt{B\_ref} remains finite at $\approx 90.41\%$ relative error).

\section{\textsc{PanShot} 10k Complete Provenance, Ten-Subset Statistics, Quality Proxies, and Matched-16 Shift Control}
\label{app:panshot}

This section archives the complete provenance, ten-subset pose evaluation, 14-metric RGB quality proxy audit, and matched-16 five-condition shift/quantization controls underlying Section~\ref{sec:exp_normal} of the main paper.

\begin{table}[!ht]
  \centering
  \caption{\textbf{\textsc{PanShot} 10k Split Lineage and Four-Level Overlap.} Official \textsc{PanShot} splits by \texttt{scene\_segment\_id}, yielding $0$ video/pose/scene-segment overlap between all $47{,}920$ official training clips and \texttt{test-340}, while $29/45$ test source videos share recordings with distinct training segments.}
  \label{tab:supp_ps_lineage}
  \scriptsize
  \setlength{\tabcolsep}{4pt}
  \begin{tabular}{@{} >{\raggedright\arraybackslash}p{0.28\textwidth} c c >{\raggedright\arraybackslash}p{0.42\textwidth} @{}}
    \toprule
    \textbf{Split Lineage Set} & \textbf{Count (340 / 272)} & \textbf{Segs / Srcs} & \textbf{Provenance \& Interpretation Boundary} \\
    \midrule
    Official test / jitter-filtered eval & $340$ / $272$ & $56/51 \to 49/45$ & Lowest-$272$ max rotation ($\le 1.599^\circ$, max $1.5987^\circ$; excluded $68 > 1.620^\circ$, min $1.6206^\circ$). \\
    Early pilot train / pilot validation & $120$ ($102$) / $24$ ($14$) & $10/9$ (val) & Zero pilot weights loaded into formal 10k training. \\
    Formal 10k non-grad monitor ($0\,\text{m}$ / shift) & $32$ ($28$) / $16$ ($15$) & --- & Logged every $1\text{k}$ steps; fixed step-$10{,}000$ endpoint (no checkpoint selection). \\
    Contacted union vs.\ sensitivity subset & --- / $133$ vs.\ $139$ & $47/44$ vs.\ $48/44$ & $139$ shares $46/48$ segments and $43/44$ sources with $133$ (not fully independent). \\
    Reused 8-clip pilot generations & --- / $8$ ($8$ in $139$) & $8/8$ & Identical step-10k checkpoint; removing ($n=264$) preserves $6/6$ Holm $\le .0270$. \\
    Train ($47{,}920$) vs.\ eval-272 overlap & $0/0/0$ (vid/pose/seg) & $29/45$ shared srcs & Leaves $92$ unseen-train-source clips and $40$ unseen-both clips (Table~\ref{tab:supp_ps_subsets}). \\
    \bottomrule
  \end{tabular}
\end{table}

\begin{table}[!ht]
  \centering
  \caption{\textbf{Complete Ten-Subset Dual-Grouping \textsc{PanShot} 10k Pose Statistics.} $\Delta = \text{\textsc{UCPE}} - \text{\textsc{Ray-Mackey}}$ ($>0$ favors \textsc{Ray-Mackey}); $10{,}000\times$ cluster bootstrap $95\%$ CIs and 6-test Holm cluster sign $p$-values (exact $2^G$ enumeration for $G \le 16$) under both scene-segment (\texttt{Seg}) and source-video (\texttt{Src}) clustering.}
  \label{tab:supp_ps_subsets}
  \scriptsize
  \setlength{\tabcolsep}{3.3pt}
  \begin{tabular}{@{}llcccccc@{}}
    \toprule
    \multicolumn{8}{@{}l}{\textbf{Panel A: Primary Evaluation (\texttt{all\_272}) \& Contact-Exclusion Sensitivity (\texttt{sens\_139}) Subsets}} \\
    \textbf{Subset ($n$, Seg/Src)} & \textbf{Metric} & \textbf{RM / UCPE} & \textbf{$\Delta$ (Rel.\ \%)} & \textbf{Seg 95\% CI} & \textbf{Src 95\% CI} & \textbf{Seg Holm $p_6$} & \textbf{Src Holm $p_6$} \\
    \midrule
    \texttt{all\_272} ($272$, $49/45$) & \textsc{VGGT} \texttt{RotErr} & $6.44$ / $6.97$ & $+0.53$ ($7.60$) & $[+0.17, +0.86]$ & $[+0.16, +0.87]$ & $.0077$ & $.0127$ \\
     & \textsc{VGGT} \texttt{TransErr} & $19.64$ / $22.16$ & $+2.51$ ($11.35$) & $[+0.70, +4.29]$ & $[+0.72, +4.35]$ & $.0180$ & $.0186$ \\
     & \textsc{VGGT} \texttt{CamMC} & $23.39$ / $26.19$ & $+2.80$ ($10.69$) & $[+1.24, +4.37]$ & $[+1.25, +4.44]$ & $.0051$ & $.0053$ \\
     & \textsc{Pi3X} \texttt{RotErr} & $6.18$ / $6.82$ & $+0.64$ ($9.40$) & $[+0.32, +0.99]$ & $[+0.31, +0.98]$ & $.0024$ & $.0025$ \\
     & \textsc{Pi3X} \texttt{TransErr} & $19.86$ / $21.76$ & $+1.89$ ($8.70$) & $[+0.25, +3.60]$ & $[+0.26, +3.62]$ & $.0312$ & $.0306$ \\
     & \textsc{Pi3X} \texttt{CamMC} & $23.49$ / $25.91$ & $+2.42$ ($9.33$) & $[+1.02, +3.93]$ & $[+1.01, +3.98]$ & $.0064$ & $.0069$ \\
    \midrule
    \texttt{sens\_139} ($139$, $48/44$) & \textsc{VGGT} \texttt{RotErr} & $6.74$ / $7.38$ & $+0.64$ ($8.67$) & $[+0.14, +1.15]$ & $[+0.14, +1.14]$ & $.0570$ & $.0688$ \\
     & \textsc{VGGT} \texttt{TransErr} & $21.32$ / $23.12$ & $+1.80$ ($7.78$) & $[-0.56, +4.22]$ & $[-0.54, +4.26]$ & $.2849$ & $.2870$ \\
     & \textsc{VGGT} \texttt{CamMC} & $25.21$ / $27.50$ & $+2.29$ ($8.32$) & $[+0.04, +4.58]$ & $[+0.02, +4.62]$ & $.1538$ & $.1528$ \\
     & \textsc{Pi3X} \texttt{RotErr} & $6.43$ / $7.21$ & $+0.78$ ($10.84$) & $[+0.37, +1.22]$ & $[+0.37, +1.24]$ & $.0021$ & $.0029$ \\
     & \textsc{Pi3X} \texttt{TransErr} & $20.33$ / $21.97$ & $+1.65$ ($7.49$) & $[-0.52, +3.85]$ & $[-0.49, +3.90]$ & $.2849$ & $.2870$ \\
     & \textsc{Pi3X} \texttt{CamMC} & $24.23$ / $26.50$ & $+2.27$ ($8.58$) & $[+0.31, +4.29]$ & $[+0.32, +4.35]$ & $.1025$ & $.1052$ \\
    \midrule
    \multicolumn{8}{@{}l}{\textbf{Panel B: Eight Exploratory Diagnostic Subsets (\textsc{VGGT} \texttt{CamMC} unless labeled \textsc{Pi3X}; Total 6-Metric Holm-Sig / 6)}} \\
    \texttt{prior\_133} ($133$, $47/44$) & \textsc{VGGT} \texttt{CamMC} & $21.49/24.82$ & $+3.34$ ($13.44\%$) & $[+1.86, +4.91]$ & $[+1.86, +4.95]$ & $.0008$ ($3/6$) & $.0009$ \\
     & \textsc{Pi3X} \texttt{CamMC} & $22.72/25.30$ & $+2.57$ ($10.16\%$) & $[+0.91, +4.27]$ & $[+0.93, +4.30]$ & $.0177$ & $.0169$ \\
    \texttt{excl8\_264} ($264$, $49/45$) & \textsc{VGGT} \texttt{CamMC} & $23.68/26.56$ & $+2.88$ ($10.85\%$) & $[+1.32, +4.46]$ & $[+1.33, +4.53]$ & $.0041$ ($6/6$) & $.0044$ \\
    \texttt{turn10\_124} ($124$, $45/41$) & \textsc{VGGT} \texttt{CamMC} & $25.60/28.73$ & $+3.13$ ($10.88\%$) & $[+1.23, +5.15]$ & $[+1.28, +5.17]$ & $.0048$ ($5/6$) & $.0044$ \\
    \texttt{turn30\_52} ($52$, $30/29$) & \textsc{VGGT} \texttt{CamMC} & $30.99/34.74$ & $+3.74$ ($10.78\%$) & $[+1.31, +6.51]$ & $[+1.33, +6.54]$ & $.0312$ ($3/6$) & $.0295$ \\
    \texttt{disp\_ge005} ($225$, $40/36$) & \textsc{VGGT} \texttt{CamMC} & $18.34/20.20$ & $+1.86$ ($9.21\%$) & $[+0.55, +3.12]$ & $[+0.51, +3.17]$ & $.0308$ ($3/6$) & $.0376$ \\
    \texttt{disp\_lt005} ($47$, $9/9$) & \textsc{VGGT} \texttt{CamMC} & $47.55/54.85$ & $+7.30$ ($13.31\%$) & $[+1.08, +12.49]$ & $[+1.08, +12.49]$ & $.2812$ ($0/6$) & $.2812$ \\
    \texttt{unseen\_src\_92} ($92$, $19/16$) & \textsc{VGGT} \texttt{CamMC} & $26.25/27.35$ & $+1.11$ ($4.04\%$) & $[-1.96, +3.97]$ & $[-1.92, +4.21]$ & $1.000$ ($0/6$) & $1.000$ \\
    \texttt{unseen\_both\_40} ($40$, $18/15$)$^\star$ & \textsc{VGGT} \texttt{CamMC} & $31.33/31.47$ & $+0.14$ ($0.45\%$) & $[-4.79, +4.70]$ & $[-4.61, +4.89]$ & $1.000$ ($0/6$) & $1.000$ \\
    \bottomrule
  \end{tabular}\par\vspace{3pt}
  \noindent\begin{minipage}{\textwidth}\scriptsize $^\star$On \texttt{unseen\_both\_40}, \texttt{RotErr} still improves ($+0.88/+11.4\%$ VGGT, $+1.27/+16.6\%$ Pi3X) while \texttt{TransErr} reverses ($-0.80 / -1.09$); all $18/18$ segments and $15/15$ sources of \texttt{unseen\_both\_40} still overlap the 133 contacted clips.\end{minipage}
\end{table}

\paragraph{Three-Way \textsc{PanShot} 10k Comparison (\textsc{UCPE}, \textsc{Ray-Mackey}, and Local \textsc{MeRoPE}).}
To compare write-once and query-dependent camera adapters under an identical $10{,}000$-step training budget on \textsc{Wan2.1-T2V-1.3B} ($272$ clips, single-head $192$-dimensional KV cache, single seed), Table~\ref{tab:supp_ps_3way} summarizes the full three-way pose evaluation (\textsc{MeRoPE} is locally reproduced per appendix channel ratios without VGGT-$\Omega$).

Comparing the rows of Table~\ref{tab:supp_ps_3way} with $45$-source clustered bootstrap ($10{,}000$ replicates), \textsc{Ray-Mackey} ($28.81\text{M}$ parameters) lowers CamMC by $10.69\%$ under \textsc{VGGT} and $9.33\%$ under \textsc{Pi3X} relative to write-once \textsc{UCPE} ($35.45\text{M}$). Query-dependent local \textsc{MeRoPE} ($35.45\text{M}$) achieves $6.12\%$ lower \textsc{VGGT} CamMC and $9.63\%$ lower \textsc{Pi3X} CamMC than \textsc{Ray-Mackey}, with $45$-source $95\%$ confidence intervals on \textsc{MeRoPE} minus \textsc{Ray-Mackey} of $[-3.21, +0.16]$ on \textsc{VGGT} (crossing zero) and $[-4.14, -0.60]$ on \textsc{Pi3X} (excluding zero); on the $139$-clip contact-free sensitivity subset, \textsc{VGGT} CamMC is $22.346$ for \textsc{MeRoPE}, $25.209$ for \textsc{Ray-Mackey}, and $27.498$ for \textsc{UCPE}. In a non-cached $192$-dimensional full-sequence forward pass ($N=32{,}760$, BF16), local \textsc{MeRoPE} runs in $4.59\,\text{ms}$ versus $4.77\,\text{ms}$ for Triton \textsc{Ray-Mackey} while using $+32.6\%$ more peak VRAM ($2{,}447$ versus $1{,}845\,\text{MiB}$, i.e., $24.6\%$ less peak VRAM for \textsc{Ray-Mackey}).

\paragraph{Pure-$Z$ Motion-Amplitude Rollover Diagnostic.}
To probe the translation dynamic range of the frozen $10{,}000$-step \textsc{Ray-Mackey} checkpoint, we apply controlled pure-$Z$ forward translations across six seeds. Output motion amplitude exhibits a reproducible rollover from $D=1\,\text{m}$ to $D=2\,\text{m}$ ($D_2/D_1 = 0.804$) governed by QK--VD path coherence. Post-hoc VD frequency scaling ($\alpha_{\mathrm{VD}}=0.75$) recovers $D=2\,\text{m}$ amplitude ($+18.2\%$, $6/6$ seeds, $p=.031$) but reduces $D=0.25\,\text{m}$ amplitude by $14.3\%$, suggesting that expanding effective motion range likely benefits from joint retraining with a wider shared frequency spectrum rather than post-hoc rescaling alone.

\begin{table}[!ht]
  \centering
  \caption{\textbf{Complete Three-Way \textsc{PanShot}~10k Comparison ($272$ clips, $H=1, d=192$ KV, single seed; lower is better).} \textsc{MeRoPE} is our local reproduction extended to $192\text{D}$ per appendix ratios without VGGT-$\Omega$ (not directly ranked against its original paper table).}
  \label{tab:supp_ps_3way}
  \scriptsize
  \setlength{\tabcolsep}{4.0pt}
  \begin{tabular}{@{}lccccccc@{}}
    \toprule
    \textbf{Camera Adapter} & \textbf{Params} & \textbf{VGGT RotErr} & \textbf{VGGT TransErr} & \textbf{VGGT CamMC} & \textbf{Pi3X RotErr} & \textbf{Pi3X TransErr} & \textbf{Pi3X CamMC} \\
    \midrule
    \textsc{UCPE} (matched repro) & $35.45\text{M}$ & $6.973$ & $22.156$ & $26.190$ & $6.825$ & $21.756$ & $25.911$ \\
    \textbf{\textsc{Ray-Mackey} (Frozen KV)} & \best{$28.81\text{M}$} & $6.444$ & $19.641$ & $23.390$ & $6.183$ & $19.862$ & $23.492$ \\
    \textsc{MeRoPE} (local repro, Q-dep.) & $35.45\text{M}$ & \best{$6.273$} & \best{$18.279$} & \best{$21.959$} & \best{$5.962$} & \best{$17.670$} & \best{$21.229$} \\
    \bottomrule
  \end{tabular}
\end{table}

\paragraph{14-Metric Uncompressed RGB Visual Quality Summary.}
To verify that replacing \textsc{UCPE} with \textsc{Ray-Mackey} does not degrade visual fidelity, we audit $14$ uncompressed RGB quality metrics across all $272$ paired clips. Sharpness (\texttt{lap\_var} $-0.20\%$, \texttt{tenengrad} $-0.57\%$) and temporal perceptual drift (\texttt{adj\_lpips} $-0.66\%$, \texttt{stride4\_lpips} $-1.42\%$, \texttt{first\_last\_lpips} $-0.90\%$) show no statistically significant degradation (all five metrics yield $14$-test Holm-adjusted $p_{14} = 1.000$). \textsc{Ray-Mackey} reduces dark and bright clipping (\texttt{black\_pct} $-1.01$ percentage points, unadjusted $p=.00003$; \texttt{white\_pct} $-0.60$ percentage points, $p=.0188$) while showing a small $+0.59\%$ rise in \texttt{flicker\_ratio} ($1.539$ versus $1.530$; unadjusted $p=.0198$ segment-clustered, $p=.0151$ source-clustered; non-significant on $n=139$, $p=.4279$).

\paragraph{Matched-16 Pose-Shift and Single-Step Quantization Controls.}
To isolate coordinate-shift and low-precision sensitivity on the video adapters, we evaluate single-step flow-matching loss on the first $16$ official test clips across $14$ source clusters ($16$ clips $\times$ $3$ fixed timesteps $= 48$ evaluations per condition) across shifts ($0$, $200$, and $500\,\text{m}$) and quantization modes (\texttt{BF16}, \texttt{Sim-QKV-INT8}, \texttt{Sim-FP8}, \texttt{Phys-FP8 KV}, and \texttt{Phys-INT8 KV}).

\textsc{Ray-Mackey}'s loss remains invariant within $\le 6\times 10^{-6}$ across all shifts and quantization modes. For \textsc{UCPE}, pure BF16 mean loss rises by $+88.94\%$ at $200\,\text{m}$ and $+105.95\%$ at $500\,\text{m}$, \textbf{but $99.94\%$ and $99.54\%$ of those aggregate increases come from a single extreme clip} (excluding that clip lowers the BF16 mean shift to $+0.060\%$ and $+0.523\%$, medians $+0.031\%$ and $+0.483\%$, though $15/16$ and $16/16$ clips remain positive). By contrast, \textsc{UCPE}'s \texttt{Sim-QKV-INT8} collapse at $200\,\text{m}$ ($+1{,}672.3\%$) is \textbf{universal across all $16/16$ clips} (median $+1{,}708.9\%$, top clip share only $7.57\%$).

Directly comparing the $10{,}000$-step \textsc{Ray-Mackey} ($0.102123$ BF16 at $0\,\text{m}$) and \textsc{MeRoPE} ($0.101967$ BF16 at $0\,\text{m}$) adapters across all eight matched conditions (\texttt{BF16}, \texttt{Sim-FP8}, \texttt{Phys-FP8 KV}, and \texttt{Phys-INT8 KV} at $0\,\text{m}$ and $200\,\text{m}$) reveals no statistically significant difference in single-step flow-matching quantization degradation (all source-clustered interactions $|I| \le 5.4\times 10^{-6}$, exact $2^{14}$ sign-flip $p \in [0.256, 0.928]$; prior \texttt{Sim-QKV-INT8} $p = .864 / .898$). Non-significance does not establish strict equivalence, and full-video low-precision CamMC remains untested.

\paragraph{Exclusive-H100 Symmetric $2\times 3$ Operator Microbenchmark (Table~\ref{tab:supp_fair_2x3}).}
To measure deployment systems cost on the exact $H=1, d=192$ camera adapter path on an exclusive idle H100 GPU ($0$ external PIDs verified), we run a synthetic-tensor real-operator microbenchmark measuring unknown-future-query latency, incremental query workspace VRAM, and live-tensor persistent KV storage across $\{15.6\text{k}, 31.2\text{k}, 62.4\text{k}, 112.3\text{k}\}$ frozen history tokens using Triton \texttt{Expand.apply} for \textsc{MeRoPE}, real query encode/decode for both methods, and identical dynamic per-token \texttt{amax} quantization. At $112.3\text{k}$ tokens, matched-precision persistent KV storage is nearly identical ($82.27$ versus $83.55\,\text{MiB}$ BF16; $41.99$ versus $43.28\,\text{MiB}$ FP8/INT8), whereas \textsc{Ray-Mackey} reduces incremental query workspace VRAM by $8.16\times$ in BF16 ($11.5$ versus $93.8\,\text{MiB}$) and $37.4\%$ in FP8/INT8 ($206.2$ versus $329.6\,\text{MiB}$). Standalone latency is $1.36\text{--}1.54\times$ faster for \textsc{Ray-Mackey}, and estimated $30$-layer-amortized latency (per-layer median $+ 1/30$ geometry preparation) matches Triton \textsc{MeRoPE} ($0.96\text{--}1.01\times$) even though \textsc{Ray-Mackey}'s $192$-dimensional adapter runs five unfused query sub-operations (compare the fused single-kernel Triton \texttt{Mackey-Octa6} $2.55\text{--}3.97\times$ compiled streaming speedup in Figure~\ref{fig:pareto}(c)).

\paragraph{Three-Layer Frozen-Cache Pre-\texttt{Expand} Physical History Replay.}
To evaluate multi-layer numerical fidelity on real activations, we run non-causal frozen-cache pre-\texttt{Expand} replay on full-context activations extracted from the $10{,}000$-step checkpoints across all $16$ \textsc{PanShot} test clips ($14$ sources) and layers $0, 15, 29$ ($31{,}200$ frozen history tokens querying frame~$20$; history-only cache construction and post-freeze query geometry, noting that Layer~$15/29$ tokens come from full-context bidirectional DiT passes prior to the split; $100\%$ \texttt{uint8} data and \texttt{int32} FP32-scale bit-immutability verified).
\begin{itemize}[leftmargin=1.4em, itemsep=1.5pt, topsep=1.5pt]
  \item \textbf{Three-layer aggregate:} All cosine similarities remain $\ge 0.999916$. \textsc{Ray-Mackey} lowers three-layer mean relative output error by $15.2\%$ in FP8 ($0.4471\%$ versus $0.5275\%$, $14/14$ sources, exact $p=1.22\times 10^{-4}$) and by $6.8\%$ in INT8 ($0.2121\%$ versus $0.2275\%$, $13/14$ sources, $p=.0011$).
  \item \textbf{Layer-by-layer breakdown:} Error differences show clear depth dependence: \emph{Layer~$0$} favors \textsc{Ray-Mackey} strongly ($-35.0\%$ in FP8: $0.2496\%$ versus $0.3838\%$, $14/14$, $p=1.2\times 10^{-4}$; $-33.6\%$ in INT8: $0.1446\%$ versus $0.2177\%$, $14/14$); \emph{Layer~$15$} improves in FP8 ($-12.0\%$: $0.8408\%$ versus $0.9557\%$, $9/14$, $p=.013$) while INT8 shows a $+4.9\%$ point-estimate increase ($0.3200\%$ versus $0.3051\%$, $4/14$, $p=.087$); \emph{Layer~$29$} is higher for \textsc{Ray-Mackey} by $+3.3\%$ in FP8 ($0.2509\%$ versus $0.2429\%$, $5/14$, $p=.056$) and $+7.4\%$ in INT8 ($0.1716\%$ versus $0.1597\%$, $0/14$, $p=1.2\times 10^{-4}$).
\end{itemize}

\begin{table}[!ht]
  \centering
  \caption{\textbf{Symmetric $2\times 3$ Unknown-Future-Query Frozen-KV Operator Microbenchmark on Exclusive H100 ($H=1, d=192, N_q=1{,}560, N_{\mathrm{hist}}=112{,}320$, synthetic tensors).} Both methods include real query encode, dynamic per-token \texttt{amax} dequantization, SDPA, and output decode; \textsc{MeRoPE} uses its optimized Triton \texttt{Expand.apply} kernel. Reports estimated 30-layer-amortized (per-layer median $+ 1/30$ geometry prep) and 1-layer-standalone latency (ms), peak incremental query workspace (MiB), and live-tensor persistent KV storage (MiB).}
  \label{tab:supp_fair_2x3}
  \scriptsize
  \setlength{\tabcolsep}{4.0pt}
  \begin{tabular}{@{}lcccccc@{}}
    \toprule
    \textbf{Precision} & \textbf{RM ms (WS / KV)} & \textbf{MeRoPE 30L-est ms (WS / KV)} & \textbf{MeRoPE 1L ms} & \textbf{30L-est} & \textbf{1L Spd} & \textbf{WS Ratio} \\
    \midrule
    BF16 & $0.961$ (\best{$11.5\,\text{MiB}$} / $82.27\,\text{MiB}$) & $0.975$ ($93.8\,\text{MiB}$ / $83.55\,\text{MiB}$) & $1.485$ & $1.01\times$ & \best{$1.54\times$} & \best{$8.16\times$ less} \\
    Phys-FP8 & $1.313$ (\best{$206.2\,\text{MiB}$} / $41.99\,\text{MiB}$) & $1.283$ ($329.6\,\text{MiB}$ / $43.28\,\text{MiB}$) & $1.793$ & $0.98\times$ & \best{$1.37\times$} & \best{$37.4\%$ less} \\
    Phys-INT8 & $1.293$ (\best{$206.2\,\text{MiB}$} / $41.99\,\text{MiB}$) & $1.245$ ($329.6\,\text{MiB}$ / $43.28\,\text{MiB}$) & $1.755$ & $0.96\times$ & \best{$1.36\times$} & \best{$37.4\%$ less} \\
    \bottomrule
  \end{tabular}
\end{table}

\section{Extreme Motion-Scale Extrapolation and Failure Modes}
\label{app:nusc_video}

To probe extreme out-of-distribution motion-scale extrapolation without retraining, we evaluate our \textsc{PanShot}-trained \textsc{Ray-Mackey} and \textsc{UCPE} checkpoints on real \textsc{nuScenes-mini} driving trajectories ($27.6\text{--}251.8\,\text{m}$ path lengths, where $20\,\text{s}$ drives are uniformly sampled into $81$ frames at $16\,\text{fps}$, introducing $\approx 4\times$ temporal compression) as well as extended multi-scale trajectory sweeps ($64$ generated videos $= 32$ dual-method pairs across scales and scenes). This diagnostic study requires separating four distinct axes rather than collapsing them into one metric: (i)~\emph{visual structure stability}, (ii)~\emph{rotation control}, (iii)~\emph{translation direction control}, and (iv)~\emph{true metric motion amplitude}.

\begin{table}[!ht]
  \centering
  \caption{\textbf{Zero-shot transfer of \textsc{PanShot} adapters to all $8$ raw \textsc{nuScenes-mini} driving trajectories ($27.6\text{--}251.8\,\text{m}$, BF16).} While \textsc{Ray-Mackey} preserves recognizable street frames across all trajectories and accurate forward direction on $27.6\,\text{m}$ \texttt{scene-0757} ($6.2^\circ / 7.8^\circ$), longer $163\text{--}252\,\text{m}$ drives exhibit reverse camera direction ($134\text{--}172^\circ$ error) and higher Pi3X mean \texttt{TransErr} ($+7.1\%$ across all $8$ trajectories; $+24.9\%$ across the $4$ paired-video trajectories marked $^\star$; $+38.8\%$ across the $3$ long $163\text{--}252\,\text{m}$ drives).}
  \label{tab:supp_nusc_vid}
  \scriptsize
  \setlength{\tabcolsep}{3.0pt}
  \resizebox{\textwidth}{!}{%
  \begin{tabular}{@{}lccccccc@{}}
    \toprule
    \textbf{Scene} & \textbf{Path (m)} & \textbf{VGGT CamMC (RM/UCPE)} & \textbf{Pi3X CamMC (RM/UCPE)} & \textbf{VGGT Dir.\ (RM/UCPE)} & \textbf{Pi3X Dir.\ (RM/UCPE)} & \textbf{Pi3X TransErr (RM/UCPE)} & \textbf{Observation} \\
    \midrule
    \texttt{scene-0757}$^\star$ & $27.6$ & \best{$29.06$} / $81.41$ & \best{$28.87$} / $43.63$ & \best{$6.2^\circ$} / $144.0^\circ$ & \best{$7.8^\circ$} / $37.4^\circ$ & \best{$26.8$} / $39.6$ & Only clean forward drive \\
    \texttt{scene-0061} & $91.5$ & $80.59$ / $137.90$ & $66.66$ / $114.38$ & $128.0^\circ$ / $148.2^\circ$ & $38.0^\circ$ / $46.9^\circ$ & $23.1$ / $63.0$ & Sharp turn; estimators split \\
    \texttt{scene-0916} & $93.9$ & $143.29$ / $181.20$ & $143.73$ / $178.78$ & $94.8^\circ$ / $75.4^\circ$ & $92.9^\circ$ / $161.4^\circ$ & $51.2$ / $65.0$ & Large turn; high error both \\
    \texttt{scene-0103} & $117.9$ & $82.78$ / $111.36$ & $81.23$ / $46.33$ & \textcolor{icmlred}{$175.7^\circ$} / $169.9^\circ$ & \textcolor{icmlred}{$175.7^\circ$} / $64.0^\circ$ & $79.2$ / $44.7$ & RM sharp; reversed direction \\
    \texttt{scene-1094} & $126.1$ & $73.57$ / $129.03$ & $71.68$ / $106.70$ & $127.3^\circ$ / $123.2^\circ$ & $76.1^\circ$ / $122.5^\circ$ & $40.6$ / $42.3$ & Wide turn; partial tracking \\
    \texttt{scene-0655}$^\star$ & $162.9$ & $78.64$ / $112.64$ & $77.57$ / $42.47$ & \textcolor{icmlred}{$169.2^\circ$} / $176.0^\circ$ & \textcolor{icmlred}{$167.2^\circ$} / $65.6^\circ$ & $77.5$ / $41.8$ & RM sharp; reversed direction \\
    \texttt{scene-0796}$^\star$ & $236.9$ & $80.60$ / $116.68$ & $79.81$ / $172.40$ & \textcolor{icmlred}{$171.7^\circ$} / $173.5^\circ$ & \textcolor{icmlred}{$170.2^\circ$} / $75.8^\circ$ & $79.5$ / $54.1$ & RM sharp; reversed direction \\
    \texttt{scene-1077}$^\star$ & $251.8$ & $103.37$ / $141.36$ & $103.39$ / $201.14$ & \textcolor{icmlred}{$136.6^\circ$} / $135.8^\circ$ & \textcolor{icmlred}{$133.7^\circ$} / $71.9^\circ$ & $68.5$ / $66.4$ & RM sharp; reversed direction \\
    \bottomrule
  \end{tabular}}
\end{table}

\paragraph{Failure Modes and Non-Causality of the Lowest-Frequency Half-Period.}
Extended 64-video ($32$ dual-method pairs) multi-scale sweeps show that the lowest-frequency half-period ($\pi / \kappa_{\min} = 15.7\,\text{m}$ for $\kappa_{\min} = 0.2$) is \emph{not} a universal reversal threshold or effective-range theorem, and enforcing $\kappa_{\min} \le \pi / D_{\max}$ does not by itself guarantee non-reversing motion:
\begin{itemize}[leftmargin=1.4em, itemsep=1.5pt]
  \item \textbf{Counterexamples above and below $15.7\,\text{m}$ (from the extended 64-video rescaled multi-scale sweep):} Real driving scene \texttt{scene-1094} still retains $7.44^\circ$ direction error at $57.53\,\text{m}$ ($>3.6\times$ the half-period, $40/40$ outward flow); rescaled \texttt{scene-0103} ($43.28\,\text{m}$, $5.85^\circ$ forward) and rescaled \texttt{scene-0655} ($43.56\,\text{m}$, $172.91^\circ$ reversed; distinct from its raw $162.9\,\text{m}$ path in Table~\ref{tab:supp_nusc_vid}) produce opposite directional outcomes at matched $\approx 43\,\text{m}$ scale; and on turning clip \texttt{scene-0061} at only $10.0\,\text{m}$ ($<15.7\,\text{m}$), direction error already reaches $139.85^\circ$ while radial optical flow shows \textbf{$40/40$ outward expansion} ($40$ outward frames, $0$ inward, median radial flow $+1.426$)---demonstrating that optical-flow direction and estimated camera translation direction can diverge sharply, so radial flow alone cannot certify camera control.
  \item \textbf{Measurement and attribution boundaries:} Because reference-relative \textsc{LPIPS} (for example, relative to $1\,\text{m}$ generations) conflates scene layout shift with perceptual degradation, it should not be treated as quantitative ground truth for visual collapse. Likewise, while scaling \textsc{UCPE}'s \texttt{scene-0757} trajectory down to $1.0\,\text{m}$ restores coherent frames (confirming strong translation-scale sensitivity), these inference-only sweeps do not establish internal BF16 norm explosion as the sole proven cause of \textsc{UCPE}'s visual failure.
\end{itemize}

\clearpage
\begin{figure}[!ht]
  \centering
  \includegraphics[width=0.92\textwidth]{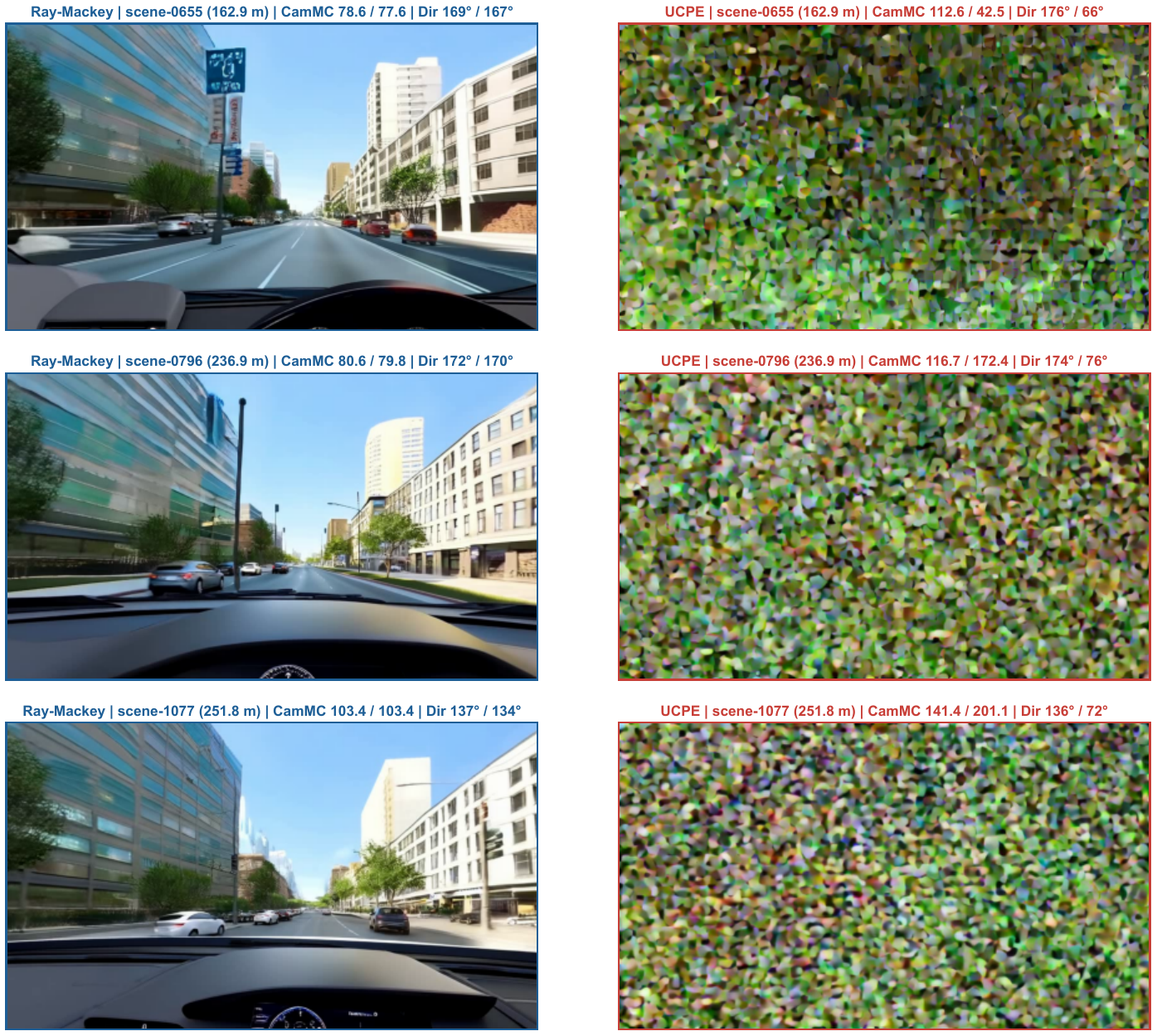}
  \caption{\textbf{Failure-mode visual diagnostics on the three longer raw \textsc{nuScenes-mini} driving trajectories ($162.9\text{--}251.8\,\mathrm{m}$, frame~60, BF16).} Companion to Figure~\ref{fig:nusc_0757_main} (\texttt{scene-0757}, $27.6\,\mathrm{m}$) and Table~\ref{tab:supp_nusc_vid}. Although \textsc{Ray-Mackey} preserves recognizable street frames where raw \textsc{UCPE} collapses into mosaic artifacts, all three $163\text{--}252\,\mathrm{m}$ clips exhibit estimated camera direction reversal ($134\text{--}172^\circ$ direction error, accompanied by $40/40$ radial contraction; Table~\ref{tab:supp_nusc_vid}), \textsc{UCPE} achieves lower Pi3X \texttt{CamMC} and direction error on \texttt{scene-0655} ($42.47$ vs.\ $77.57$; $65.6^\circ$ vs.\ $167.2^\circ$), and neither method preserves accurate forward direction. These clips are reported strictly as failure-mode diagnostics rather than positive evidence.}
  \label{fig:supp_nusc_probe}
\end{figure}

\section{Extended Multi-View, Generalization, Mechanism, and Reusable Memory Results}
\label{app:extended}

\subsection{Full \textsc{DL3DV-256} Novel View Synthesis Benchmark (Including Official \textsc{RayRoPE})}
\label{app:dl3dv}

\begin{table}[!ht]
  \centering
  \caption{\textbf{Full \textsc{DL3DV-256} 4-view \textsc{LVSM-Base} results ($99$ test scenes, $18\text{k}$ steps, seed 42; PSNR$\uparrow$, with SSIM$\uparrow$/LPIPS$\downarrow$ for $1\times$, $3\times$, and $10\times$ scale).} All $6$ models share the unified \texttt{int8\_tok\_200m} per-token INT8 protocol (except \textsc{Icosa12}, noted below). Official \textsc{RayRoPE} ($97.66\text{M}$, $72\text{D}$ KV, $12{,}678\,\text{s}$ train vs.\ $\approx 6.5\text{k}\,\text{s}$) leads $0\,\text{m}$ ID and $0\,\text{m}$ fisheye fidelity, while native \textsc{Mackey-Octa6} and \textsc{Mackey-Adaptive} lead the write-once per-token-cache baselines in-domain, and native \textsc{Mackey} leads $10\times$ scale extrapolation and shifted low-precision stability.}
  \label{tab:supp_dl3dv}
  \scriptsize
  \setlength{\tabcolsep}{3.5pt}
  \resizebox{\textwidth}{!}{%
  \begin{tabular}{@{}lccccccccccc@{}}
    \toprule
    \textbf{Method} & \textbf{Params / KV} & \textbf{0m ID} & \textbf{3$\times$ Scale} & \textbf{10$\times$ Scale} & \textbf{BF16 200m} & \textbf{INT8 200m} & \textbf{Fish.\ 0m} & \textbf{Fish.\ 500m} & \textbf{1$\times$ SSIM/LPIPS} & \textbf{3$\times$ SSIM/LPIPS} & \textbf{10$\times$ SSIM/LPIPS} \\
    \midrule
    \textsc{PRoPE} & $94.10\text{M}$ / $64\text{D}$ & $20.29$ & $18.74$ & $13.58$ & $19.55$ & $11.26$ & $19.66$ & $18.27$ & $.537/.405$ & $.453/.457$ & $.310/.702$ \\
    \textsc{RigidPE} & $92.33\text{M}$ / $60\text{D}$ & $20.71$ & $18.25$ & $12.35$ & $19.53$ & $10.78$ & $20.11$ & $17.87$ & $.560/.403$ & $.428/.490$ & $.217/.725$ \\
    \textsc{Mackey-Octa6} & $85.25\text{M}$ / $64\text{D}$ & $20.81$ & \best{$18.98$} & $15.82$ & \best{$20.81$} & \best{$20.81$} & $20.18$ & \best{$20.18$} & $.563/.399$ & $.463/.450$ & $.345/$\best{$.571$} \\
    \textsc{Mackey-Adaptive} & $79.94\text{M}$ / $64\text{D}$ & $20.72$ & $18.83$ & $16.18$ & $20.72$ & $20.72$ & $20.11$ & $20.11$ & $.558/.407$ & $.451/.459$ & \best{$.354$}$/.572$ \\
    \textsc{Mackey-Icosa12} & $76.40\text{M}$ / $64\text{D}$ & $20.28$ & $18.66$ & \best{$16.20$} & ---$^*$ & ---$^*$ & $19.81$ & $19.81$ & $.529/.427$ & $.440/.468$ & $.352/.575$ \\
    \textsc{RayRoPE} (off.) & $97.66\text{M}$ / $72\text{D}$ & \best{$21.75$} & $18.92$ & $14.73$ & $17.20$ & $17.20$ & \best{$20.63$} & $16.15$ & \best{$.622/.339$} & \best{$.488/.418$} & $.321/.584$ \\
    \bottomrule
  \end{tabular}}\par\vspace{2pt}
  \noindent\begin{minipage}{\textwidth}\scriptsize $^*$\textsc{Mackey-Icosa12} evaluated \texttt{bf16\_10000m} ($20.28\,\text{dB}$), \texttt{int8\_tok\_1000m} ($20.28\,\text{dB}$), and \texttt{sage1\_200m} ($20.28\,\text{dB}$). Official \textsc{RayRoPE} scores $21.75\,\text{dB}$ at \texttt{int8\_tok\_0m} and $15.13\,\text{dB}$ at \texttt{bf16\_1000m}.\end{minipage}
\end{table}

\begin{figure}[!ht]
  \centering
  \includegraphics[width=0.85\textwidth]{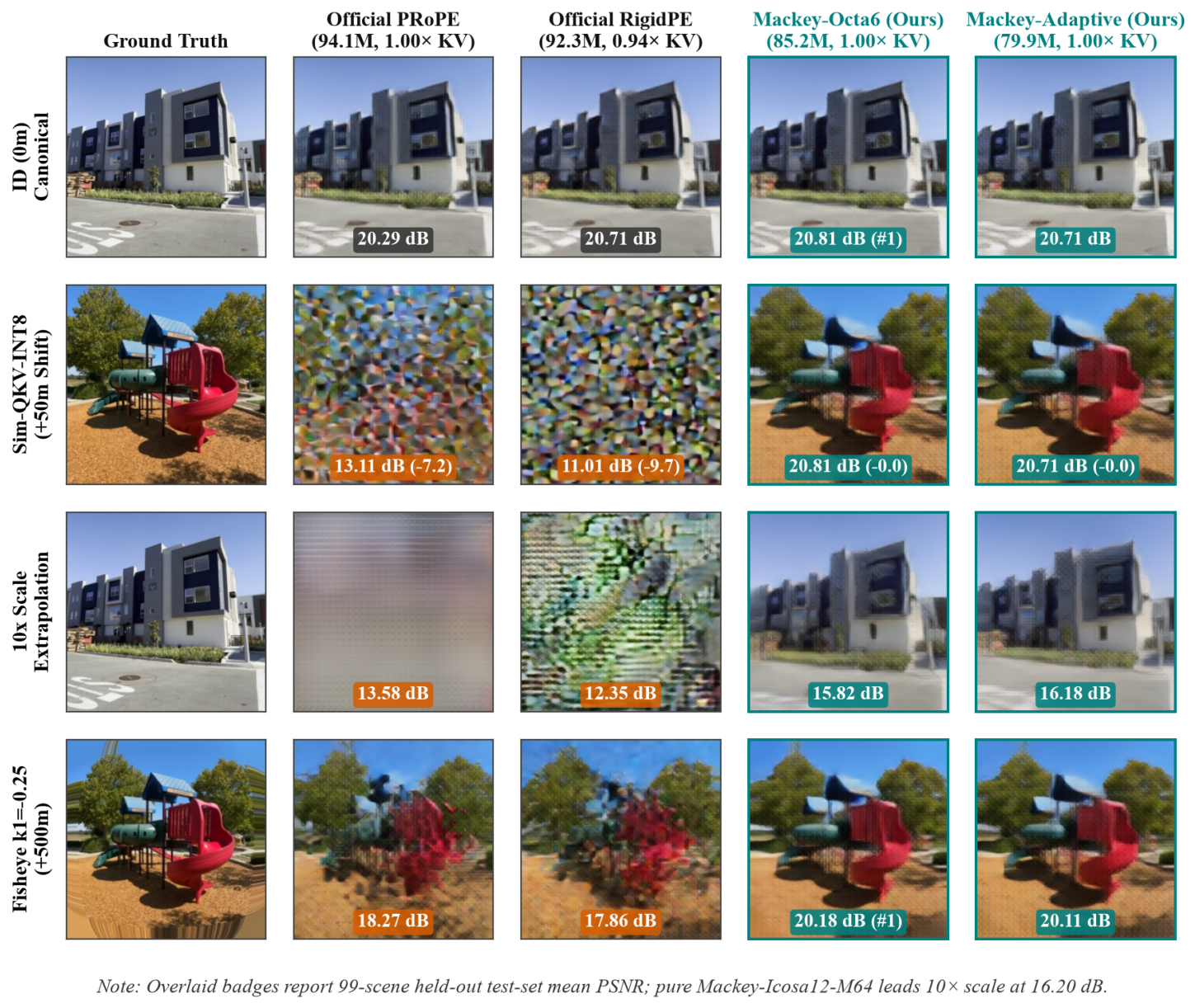}
  \caption{\textbf{Complete four-condition \textsc{DL3DV-256} qualitative comparison including controlled coordinate-shift and fisheye stress tests.} Companion to Table~\ref{tab:normal_tasks}B and Table~\ref{tab:supp_dl3dv}. Rows 2 and 4 evaluate controlled $+50\,\mathrm{m}$ (\texttt{Sim-QKV-INT8}) and $+500\,\mathrm{m}$ (fisheye $k_1=-0.25$) world-origin shifts; overlaid badges report 99-scene held-out test-set mean PSNRs.}
  \label{fig:supp_dl3dv_stress}
\end{figure}

\begin{table}[!ht]
  \centering
  \caption{\textbf{\textsc{DL3DV-256} controlled coordinate-shift stress test under per-token Sim-FP8 E4M3FN QKV ($99$ test scenes, shift $[s, -0.4s, 0.7s]$ with $\|v\|_2 = 1.2845s$).} Separates $0\,\text{m}$ baseline fidelity, coordinate-shift degradation, and additional BF16$\to$Sim-FP8 drop $Q = \mathrm{PSNR}_{\mathrm{BF16}} - \mathrm{PSNR}_{\mathrm{FP8}}$ (positive values indicate quantization loss).}
  \label{tab:supp_dl3dv_fp8}
  \scriptsize
  \setlength{\tabcolsep}{4.0pt}
  \begin{tabular}{@{}lccccccccc@{}}
    \toprule
    \textbf{Method} & \textbf{0m BF16} & \textbf{0m FP8} & \textbf{50m BF16} & \textbf{50m FP8} & \textbf{200m BF16} & \textbf{200m FP8} & \textbf{$Q$@200m} & \textbf{1km BF16} & \textbf{1km FP8} \\
    \midrule
    \textsc{PRoPE} & $20.288$ & $20.275$ & $20.209$ & $19.713$ & $19.548$ & $15.537$ & $+4.011$ & $17.096$ & $11.683$ \\
    \textsc{RigidPE} & $20.710$ & $20.701$ & $20.592$ & $17.992$ & $19.528$ & $12.175$ & $+7.353$ & $15.484$ & $10.600$ \\
    \textbf{\textsc{Mackey-Octa6}} & \best{$20.809$} & \best{$20.798$} & \best{$20.809$} & \best{$20.798$} & \best{$20.808$} & \best{$20.797$} & \best{$+0.011$} & \best{$20.809$} & \best{$20.799$} \\
    \textbf{\textsc{Mackey-Adaptive}} & $20.715$ & $20.710$ & $20.716$ & $20.707$ & $20.715$ & $20.707$ & \best{$+0.008$} & $20.716$ & $20.702$ \\
    \bottomrule
  \end{tabular}
\end{table}

\paragraph{Single-Frame Raw-Global \textsc{nuScenes} Mixed-Precision Diagnostic ($80$ frames, zero artificial shift).}
On single-frame 6-camera surround \textsc{nuScenes} (\texttt{scene-1094} $118.6\,\text{m}$ at $1.84\text{--}1.95\,\text{km}$ raw global norm; \texttt{scene-1100} $1.0\,\text{m}$ at $1.60\,\text{km}$), raw global \textsc{PRoPE} drops from $.6394$ (BF16) to $.5248$ (\texttt{Sim-QK-INT8}), $.2189$ (\texttt{Sim-QK-INT8+V-FP8}), $.0938$ (\texttt{Sim-QKV-INT8}), and \texttt{NaN/Inf} ($80/80$ frames in real \textsc{SageAttention}), while \textsc{RigidPE} drops $.5927 \to .4235$ (\texttt{Sim-QK-INT8+V-FP8}) $\to$ \texttt{NaN/Inf}. Both \textsc{Mackey-Octa6} ($.6578 \to .6578$), \textsc{Mackey-Adaptive} ($.6721 \to .6722$), and a simplified relative-ray \textsc{RayRoPE} baseline ($.6735 \to .6735$, not the official full implementation) remain invariant. Because single-frame surround clips can be ego-recentered in FP32, this serves as a raw-global diagnostic alongside our multi-frame causal benchmarks below.

\subsection{\textsc{RealEstate10K} Equal-Parameter and Equal-INT8-Cache Real Trajectory Extrapolation}
\label{app:re10k}
To separate artificial unit scaling from genuine physical camera motion under strictly matched capacity, we evaluate three seeds ($\{42, 43, 44\}$) across $408$ training and $87$ test clips with exact equal parameter counts ($41{,}650{,}764$ parameters) and equal INT8 KV cache budgets ($9.28\,\text{MiB}$).

Under raw unnormalized $10\times$ coordinate scaling, \textsc{PRoPE} drops from $20.66$ to $8.80\,\text{dB}$ versus $14.71\,\text{dB}$ for \textsc{Mackey+2D} ($+5.90\,\text{dB}$). Applying three-reference-camera normalization removes this artificial unit-scaling gap, leaving \textsc{PRoPE} at $21.13\,\text{dB}$, \textsc{Mackey+2D} at $20.91\,\text{dB}$, and \textsc{Mackey-Octa6} at $20.82\,\text{dB}$.

On genuine physical camera motion away from a frozen three-frame map, however, \textsc{Mackey-Octa6} outperforms \textsc{PRoPE} both before and after scale calibration: under training-median reference scale, \textsc{Mackey-Octa6} leads by $+1.86\,\text{dB}$ on stride-3 frames ($16.81$ versus $14.95\,\text{dB}$) and by $+2.99\,\text{dB}$ on first-3 frames ($14.75$ versus $11.76\,\text{dB}$). Even after per-model training-set optimal scale calibration (selecting one scale multiplier per model and seed on $48$ training clips across three equal-weight tasks), \textsc{Mackey-Octa6} leads \textsc{PRoPE} by $+0.53\,\text{dB}$ at $2\text{--}4\times$ relative displacement ($14.68$ versus $14.15\,\text{dB}$; \textsc{Mackey+2D} $14.62\,\text{dB}$) and by $+0.76\,\text{dB}$ at $\ge 4\times$ displacement ($13.41$ versus $12.65\,\text{dB}$; \textsc{Mackey+2D} $13.23\,\text{dB}$). Across the three scale-calibrated tasks---interpolation ($20.34$ versus $19.92$ for \textsc{Mackey+2D} and $20.11\,\text{dB}$ for \textsc{PRoPE}), stride-3 extrapolation ($17.39$ versus $16.67$ and $16.69\,\text{dB}$), and first-3 extrapolation ($16.16$ versus $16.41$ and $16.19\,\text{dB}$)---the equal-weight three-task mean is $17.96\,\text{dB}$ for \textsc{Mackey-Octa6} versus $17.67\,\text{dB}$ for both \textsc{Mackey+2D} and \textsc{PRoPE}.

\subsection{Complete \textsc{Mackey} vs.\ Generic Fourier Equal-Compute-Graph Ablation}
\label{app:fourier}

\begin{table}[!ht]
  \centering
  \caption{\textbf{Equal-compute-graph evaluation across 8 unseen global 3D rotations.} Distinct training groups and memory mechanisms (Softmax KV attention vs.\ 64 KiB fixed-state Delta-Rule memory) are explicitly separated. On \textsc{KITTI}, zeroing cached values (\texttt{Zero V}) or skipping the history residual (\texttt{Skip}) scores $60.32\%/60.10\%$ vs.\ $58.66\%$ full; on occluded landmarks, budget-matched Split-4 beats Last-4 by $+38.61\,\text{pp}$ ($50.13\%$ vs.\ $11.52\%$) and counterfactual swap shifts $6.64\% \to 49.41\%$.}
  \label{tab:supp_fourier}
  \scriptsize
  \setlength{\tabcolsep}{4.5pt}
  \begin{tabular}{@{}lcccccc@{}}
    \toprule
    \textbf{Method (Matched Compute Graph)} & \textbf{Landmark (8-rot)} & \textbf{KITTI $\delta_1$ (8-rot)} & \textbf{MC32 (64 KiB)} & \textbf{nu24 (64 KiB)} & \textbf{Oct.\ Drift} & \textbf{$\SO$ Drift} \\
    \midrule
    \textsc{Mackey-Octa6} & \best{$44.73 \pm 1.73$} & \best{$59.75 \pm 2.00$} & $88.49 \pm 0.32$ & $55.17 \pm 0.94$ & \best{$0.00\%$} & \best{$52.56\%$} \\
    \textsc{Mackey-H5} & $37.37 \pm 4.95$ & $55.25 \pm 3.02$ & $93.18 \pm 0.12$ & $83.82 \pm 2.39$ & $40.15\%$ & $54.20\%$ \\
    \textsc{Mackey-Hybrid} & $22.79 \pm 1.09$ & $54.99 \pm 2.05$ & \best{$94.84 \pm 0.43$} & \best{$88.18 \pm 1.36$} & $68.15\%$ & $71.17\%$ \\
    \textsc{Joint Fourier} & $19.15 \pm 3.40$ & $53.77 \pm 1.06$ & $94.45 \pm 0.37$ & $80.29 \pm 1.86$ & $68.90\%$ & $71.10\%$ \\
    \bottomrule
  \end{tabular}
  \vspace{-4pt}
\end{table}

\vspace{-4pt}
\paragraph{Cross-Dataset \textsc{Argoverse~2} Negative Transfer Boundary.}
To test whether \textsc{nuScenes}-trained depth checkpoints generalize unconditionally across different camera aspect ratios, we transfer the $2$-fold $\times$ $3$-seed models to the first $32$ hash-sorted \textsc{Argoverse~2} Sensor validation logs~\citep{wilson2023argoverse} ($256$ queries; vertical $1550\times 2048$ front camera resized to $280\times 168$).

On full-frame resized inputs, this produces a clear negative transfer result: fixed-INT8 \textsc{Mackey} scores \textbf{$19.99\%$} $\delta_1$ versus \textbf{$23.59\%$} for parameter-matched \textsc{PRoPE-d44} ($-3.60$ percentage points) and \textbf{$27.95\%$} for \textsc{PRoPE-d64} ($-7.96$ percentage points), while in the separate matched Fourier training group \textsc{Mackey}, \textsc{Joint Fourier}, and \textsc{Mackey-Hybrid} score $20.45\%$, $20.81\%$, and $21.10\%$. Center-cropping to $1550\times 872$ reverses the ranking (\textsc{Mackey} $30.68\%$ versus \textsc{PRoPE-d44} $29.14\%$ and \textsc{PRoPE-d64} $26.56\%$), confirming that single-camera cross-domain depth transfer depends strongly on target framing and is not a universal advantage of \textsc{Mackey-Octa6}.

\vspace{-3pt}
\subsection{Complete \textsc{nuScenes}, \textsc{MatrixCity}, \textsc{FMUR-8}, and Systems Summaries}
\label{app:systems}

\vspace{-2pt}
\paragraph{\textsc{nuScenes-mini} Dual-Protocol and $2\times 2$ Factorial.}
We verify both origin/quantization invariance and post-map revisit efficiency under two protocols:
\begin{itemize}[leftmargin=1.4em, itemsep=1.5pt, topsep=1.5pt]
  \item \textbf{Protocol~A (strictly causal $2\times 2$ factorial):} Across $323/323$ official timestamps ($0/56$ future leaks), our unified \textsc{Mackey} factorial (\texttt{SEB/Global} $\times$ \texttt{BF16/Phys-INT8}) shows $\le 0.004$ percentage points mean shift from coordinate origin or INT8 quantization ($p \ge .225$).
  \item \textbf{Protocol~B (post-map revisit benchmark):} On Seed~0 under the unified physical path ($11{,}520$ tokens, $34.81\,\text{MiB}$), write-once \textsc{Mackey} INT8 ($.5363$ Occ-5 $\delta_1$, $1.00\times$ writes, $6.22\,\text{ms}$ for all $64$ queries, $192/212\,\text{MiB}$ VRAM) outperforms all five \textsc{PRoPE} physical baselines ($.4963\text{--}.5082$, $1.00\text{--}9.21\times$ writes), whereas query-dependent \textsc{RayRoPE} scores $.5468$ at $68.30\,\text{MiB}$ and $65.35\,\text{ms}$ ($10.50\times$ slower).
\end{itemize}

\vspace{-2pt}
\paragraph{\textsc{MatrixCity} 18 Closed Routes and Cluster Sensitivity.}
We evaluate $18$ closed routes ($130\text{--}372\,\text{m}$) across $2$ seeds $\times$ $2$ spatially disjoint folds separated by a $137\,\text{m}$ cross-fold gap, with metric EXR scale certified via cross-camera 3D reprojection across $720$ cameras. Under physical INT8, write-once \textsc{Mackey} ($80.05\%$) beats \textsc{PRoPE-d44} $t_0$ INT8 ($66.81\%$, $+13.24$ percentage points, $17/18$ loops, Holm $p = 3.5\times 10^{-5}$), \textsc{PRoPE-d44} BF16+SEB ($67.09\%$), \textsc{PRoPE-d64} $D(\alpha^*)$ ($68.55\%$; $8$-connected-component cluster Holm $p=.078$), and \textsc{RayRoPE} ($77.56\%$, $+2.50$ percentage points, $14/18$ loops, with $6.71\times$ slower query latency at $41.33$ versus $6.16\,\text{ms}$).

\vspace{-2pt}
\paragraph{\textsc{FMUR-8} Retention Necessity and Conditional Coverage Upper Bound.}
Under uniform $C=8$ landmark states, label-blind whole-anchor selection (forbidding slot-index side-channel encoding), and conditional uniformity of uncovered target labels given the retained anchors and query, any policy retaining $B$ of $N=8$ anchors with visibility coverage fraction $p_{\mathrm{cov}}$ satisfies $\mathbb{E}[\mathrm{Acc}] \le p_{\mathrm{cov}} + (1-p_{\mathrm{cov}})/C$. Exhaustively enumerating all $\binom{8}{B}$ subsets across all $64$ \textsc{FMUR-8} maps under strict $\ge 1\,\text{px}$ visibility gives offline oracle ceilings of $40.47\%$ ($B=2$), $51.75\%$ ($B=3$), \textbf{$62.69\%$ ($B=4$)}, $73.62\%$ ($B=5$), $84.28\%$ ($B=6$), and $93.73\%$ ($B=7$).

Empirically, every tested query-blind finite-budget policy---\texttt{Thresh-2} ($24.61\%$), \texttt{Recent-2} ($27.08\%$), \texttt{Early-2} ($27.34\%$), \texttt{Min-Gap-3} ($33.12\%$), \texttt{Reservoir-4} ($42.3\text{--}44.1\%$), \texttt{Online-FPS-4} ($43.21\%$), and \texttt{First-6} ($58.20\%$)---falls below full $8$-anchor retention ($74.13\%$) on all $16/16$ loops. Full $8$-anchor retention exceeds the $4$-slot offline expected-accuracy ceiling overall ($62.69\%$) and on $14/16$ loops (two exceptions: \texttt{west\_01} $67.01\%$ versus $71.74\%$ and \texttt{west\_06} $70.14\%$ versus $73.57\%$). On H100, the amortized latency crossover between \textsc{Mackey} Frozen INT8 ($24.61\,\text{ms}$ build $+ 5.22Q\,\text{ms}$) and \textsc{Mackey} Raw-BF16 Local ($0.93\,\text{ms}$ build $+ 7.11Q\,\text{ms}$) occurs at $Q^* = 12.49$ queries ($9.55$ for \texttt{Full-8}).

\vspace{-2pt}
\paragraph{Wide-Span FP8-E4M3FN Quantization Interaction ($I = Q_{\mathrm{base}} - Q_{\mathrm{Mackey}}$) and Extended Matrices.}
We apply unified per-token last-dimension \texttt{float8\_e4m3fn} quantization ($s = \max(\operatorname{amax}|x|, 10^{-12})/448$) with bit-immutable \texttt{uint8} Physical-FP8 KV storage and BF16 SDPA, observing zero non-finite queries across all runs (full matrices in Table~\ref{tab:supp_fp8_full} and Table~\ref{tab:supp_fmur8_full}; R4 interactions use the SEB BF16 reference). Exact sign-flip tests yield:
\begin{itemize}[leftmargin=1.4em, itemsep=2pt, topsep=2pt]
  \item \textbf{\textsc{nuScenes-mini} ($3$ seeds $\times$ $2$ folds, causal):} True append-only prefix bit-immutability is verified across all $24/24$ scene-seeds (max $\delta_1$ difference $8.1\times 10^{-5}$). \emph{Quantization interaction:} under raw global coordinates (R0), \textsc{PRoPE-d44} suffers $I_{\text{Phys-FP8}} = +3.109$ percentage points ($7/7$ streets, $95\%$ CI $[+0.944, +5.274]$, exact $p=.0156$, Holm $p=.125$; All-8 sensitivity: $+2.933$ percentage points, $8/8$, exact $p=.0078$, Holm $p=.0625$) and $I_{\text{Sim-FP8}} = +3.343$ percentage points ($7/7$), while \textsc{PRoPE-d64} incurs $+2.456$ percentage points ($7/7$); after causal SEB recentering, the pure FP8 interaction between SEB-recentered \textsc{PRoPE-d44} and SEB-recentered \textsc{Mackey-Octa6} becomes small and statistically inconclusive ($+0.016$ percentage points, $p=.656$). \emph{Downstream accuracy:} \textsc{Mackey-Octa6} Global Phys-FP8 ($51.12\%$) leads recentered \textsc{PRoPE-d44} by $+4.45\text{--}4.47$ percentage points ($7/7$, exact $p=.0156$, Holm $p=.125$; All-8 $+3.56\text{--}3.60$ percentage points, $7/8$, exact $p=.031$, Holm $p=.219$) and leads recentered \textsc{PRoPE-d64} by $+3.42$ percentage points ($5/7$, $95\%$ CI $[+0.08, +6.75]$).
  \item \textbf{\textsc{MatrixCity} ($18$ held-out closed loops, $2$ seeds $\times$ $2$ folds):} Archived BF16 holdout baselines match to $0.000$ percentage points, evaluated via exact $2^{18}$ permutation tests. \emph{Quantization interaction:} under R0 on \texttt{occ3}, pure FP8 interaction is small and statistically inconclusive ($I_{\text{Phys-FP8}} = +0.332$ percentage points, $p=.738$, Holm $1.0$ for \textsc{PRoPE-d44}; $+0.866$ percentage points, $p=.294$ for \textsc{PRoPE-d64}), and remains inconclusive between SEB-recentered \textsc{PRoPE-d44} and SEB-recentered \textsc{Mackey-Octa6} ($-0.084$ percentage points, $p=.719$). \emph{Downstream accuracy:} \textsc{Mackey-Octa6} Global Phys-FP8 ($80.05\%$ \texttt{occ3} / $68.10\%$ \texttt{Strict-E01}) beats every \textsc{PRoPE-d44} baseline ($66.74\text{--}67.28\%$) on $17/18$ loops ($+12.77\text{--}13.31$ percentage points, Holm $p \le 2.2\times 10^{-4}$), \textsc{PRoPE-d64} SEB+$D(\alpha^*)$ ($68.51\%$) on $16/18$ loops ($+11.54$ percentage points, Holm $p = 2.2\times 10^{-4}$), and \textsc{RayRoPE} ($77.52\%$) on $14/18$ loops ($+2.53$ percentage points, Holm $p=.0104$).
\end{itemize}

\begin{table}[!ht]
  \centering
  \caption{\textbf{Wide-Span FP8-E4M3FN Evaluation Matrix (Including Sim-FP8, All-8, Strict-E01, R1/R2, and Single-Seed \textsc{nuScenes} \textsc{RayRoPE}).} Companion to Table~\ref{tab:lowprec_main}; R4 interactions are computed against the SEB BF16 reference.}
  \label{tab:supp_fp8_full}
  \scriptsize
  \setlength{\tabcolsep}{2.8pt}
  \resizebox{\textwidth}{!}{%
  \begin{tabular}{@{}llccccccccc@{}}
    \toprule
    \textbf{Method} & \textbf{Origin / Strategy} & \textbf{7-St BF16} & \textbf{7-St Phys-FP8} & \textbf{7-St Sim-FP8} & \textbf{All-8 Phys-FP8} & \textbf{occ3 BF16} & \textbf{occ3 Phys-FP8} & \textbf{occ3 Sim-FP8} & \textbf{E01 Phys-FP8} & \textbf{MC Wins} \\
    \midrule
    \textbf{\textsc{Mackey-Octa6}} & \textbf{R0: Raw Global (frozen)} & \best{$51.13$} & \best{$51.12$} & \best{$51.12$} & \best{$48.39$} & \best{$80.05$} & \best{$80.05$} & \best{$80.05$} & \best{$68.10$} & --- \\
    \midrule
    \textsc{PRoPE-d44} ($=$ params) & R0: Raw Global & $46.57$ & $43.44$ & $43.21$ & $41.78$ & $67.15$ & $66.81$ & $66.75$ & $43.36$ & $17/18$ \\
    \textsc{PRoPE-d44} ($=$ params) & R1: First-Frame $t_0$ & $46.66$ & $46.71$ & $46.70$ & $44.87$ & $67.05$ & $66.74$ & $66.69$ & $43.17$ & $17/18$ \\
    \textsc{PRoPE-d44} ($=$ params) & R2: Causal 3D SEB & $46.66$ & $46.65$ & $46.65$ & $44.80$ & $67.09$ & $67.19$ & $67.16$ & $43.88$ & $17/18$ \\
    \textsc{PRoPE-d44} ($=$ params) & R4: SEB + Train $D(\alpha^*)$ & --- & $46.67$ & $46.67$ & $44.83$ & --- & $67.28$ & $67.27$ & $44.18$ & $17/18$ \\
    \textsc{PRoPE-d44} ($=$ params) & R5: Raw-BF16 Local Re-enc. & $46.65$ & --- & --- & $44.81^*$ & $67.11$ & --- & --- & $44.77^*$ & $17/18$ \\
    \midrule
    \textsc{PRoPE-d64} ($+$ cap.) & R0: Raw Global & $47.84$ & $45.37$ & $44.82$ & $43.39$ & $68.36$ & $67.49$ & $67.45$ & $41.30$ & $17/18$ \\
    \textsc{PRoPE-d64} ($+$ cap.) & R4: SEB + Train $D(\alpha^*)$ & $47.74^\dagger$ & $47.71$ & $47.71$ & $45.75$ & $68.24^\dagger$ & $68.51$ & $68.53$ & $44.45$ & $16/18$ \\
    \midrule
    \textsc{RayRoPE} (Q-dep., slow) & Global (matched backend) & $53.25^s$ & $53.23^s$ & $53.25^s$ & $50.91^s$ & $77.56$ & $77.52$ & $77.53$ & $62.71$ & $14/18$ \\
    \bottomrule
  \end{tabular}}\par\vspace{2pt}
  \noindent\begin{minipage}{\textwidth}\scriptsize $^*$R5 runs in BF16. $^\dagger$SEB BF16 reference. $^s$\textsc{nuScenes} \textsc{RayRoPE} checkpoints exist only for Seed~0 (matched Seed~0 \textsc{Mackey} Global Phys-FP8 is $50.56\%$ on 7-St / $47.76\%$ on All-8, $\Delta = -2.66 / -3.15\,\mathrm{pp}$, $p = .17 / .086$).\end{minipage}
\end{table}

\begin{table}[!ht]
  \centering
  \caption{\textbf{Complete \textsc{FMUR-8} Isolated H100 Reusable Spatial Memory Pareto ($16$ disjoint loops, $3$ seeds $= 4{,}608$ evals/arm).} Companion to Figure~\ref{fig:pareto}(b) and Section~\ref{sec:exp_memory}.}
  \label{tab:supp_fmur8_full}
  \scriptsize
  \setlength{\tabcolsep}{5.0pt}
  \begin{tabular}{@{}lcccc@{}}
    \toprule
    \textbf{System (Matched Pose-KNN-2)} & \textbf{Top-1 (\%)$\uparrow$} & \textbf{Build (ms)} & \textbf{Query (ms)} & \textbf{Mem.\ (MiB)} \\
    \midrule
    \textsc{PRoPE} ($t/50$) Frozen INT8 & $27.76$ & $30.37$ & $5.10$ & $24.76$ \\
    \textsc{PRoPE} ($t/50$) Frozen BF16 & $27.99$ & --- & --- & --- \\
    \textsc{PRoPE} Raw-BF16 Local & $27.86$ & \best{$0.93$} & $7.50$ & \best{$12.01$} \\
    \midrule
    \textbf{\textsc{Mackey} Frozen INT8} & $74.13$ & $24.61$ & \best{$5.22$} & $24.76$ \\
    \textbf{\textsc{Mackey} Frozen BF16} & $74.09$ & --- & --- & --- \\
    \textbf{\textsc{Mackey} Raw-BF16 Local} & $74.02$ & \best{$0.93$} & $7.11$ & \best{$12.01$} \\
    \textsc{Mackey} Full-8 (No KNN) & $72.33$ & $24.27$ & $4.67$ & $24.76$ \\
    \midrule
    \textsc{RayRoPE} KNN-2 (Sage) & \best{$87.39$} & $16.34$ & $30.11$ & $48.57$ \\
    \bottomrule
  \end{tabular}
\end{table}

\vspace{-2pt}
\paragraph{Additional Benchmarks (\textsc{7-Scenes}/\textsc{TUM}, \textsc{robosuite}, and Operator Microbenchmarks).}
Three supplementary evaluations corroborate these findings across indoor geometry, robotic manipulation, and prefill latency:
\begin{itemize}[leftmargin=1.4em, itemsep=1.5pt, topsep=1.5pt]
  \item \textbf{Indoor \textsc{7-Scenes} and \textsc{TUM}:} Over a $500\,\text{m}$ synthetic span under real \textsc{SageAttention}, native \textsc{Mackey} holds $0.75\text{--}0.86\%$ error versus $74\text{--}113\%$ for \textsc{PRoPE} even with midpoint recentering.
  \item \textbf{Manipulation (\textsc{robosuite}):} Across $6\text{--}8$ camera views, \textsc{Mackey-Adaptive-6O2I} preserves accuracy across world coordinate shifts.
  \item \textbf{H100 prefill microbenchmarks:} In multi-view prefill ($C=32$, $32\text{k}$ tokens), fused Triton \textsc{Mackey-Octa6} runs $3.23\times$ faster than eager query-grouped \textsc{MeRoPE} ($13.91$ versus $44.88\,\text{ms}$), and in same-harness $64$-dimensional single-layer microbenchmarks reduces both latency and peak VRAM relative to official \textsc{PRoPE}.
\end{itemize}

\section{Real-World Campus Mobile Robot Navigation (\textsc{CAST/GNM}): Complete Tables, Quantization Probe, and Fused Triton Latency}
\label{app:cast_nav}

This section provides the experimental protocol, full FDE and native-distance bucket results, controlled translation-shift sweeps, single-layer quantization probe, and fused Triton kernel latency benchmarks accompanying Table~\ref{tab:cast_nav_main} and Figure~\ref{fig:cast_nav_qual} in Section~\ref{sec:exp_lowprec}.

\paragraph{Dataset, Split, and Controlled Shift Sweeps.}
We parse real-world campus robot trajectories from \textsc{CAST/GNM}~\citep{shah2023gnm,glossop2025cast} while preserving unmodified global SLAM coordinates: $804$ paired query points across $268$ held-out validation trajectories ($3$ queries per trajectory at relative fractions $0.25, 0.50, 0.75$; native query position norms span $<20\,\mathrm{m}$ to $1{,}216\,\mathrm{m}$, median $62.3\,\mathrm{m}$). Because trajectories share a campus split, the median distance from a validation start pose to the nearest training start pose is $4.5\,\mathrm{m}$ ($52.6\% < 5\,\mathrm{m}$); controlled global translation sweeps ($+0$, $+100$, and $+1{,}000\,\mathrm{m}$ in Table~\ref{tab:supp_cast_buckets}) isolate coordinate-offset sensitivity without removing shared-campus visual correlation.

\paragraph{Architecture, Training Recipe, and Pose-Dependence Check.}
All five methods share an identical \textsc{ResNet-18} visual encoder (frozen BatchNorm) and four-layer Transformer ($d=384, H=6$), trained for $8{,}000$ steps (batch size $32$, cosine learning rate $3\times 10^{-4}$, EMA $0.999$, unnormalized $L_1$ loss on five-step ego-frame $(\Delta x, \Delta y, \cos\Delta\psi, \sin\Delta\psi)$) on episode-start-recentered BF16 inputs with variable history length $h \in [2, 8]$ plus one goal image token. \textsc{Mackey-Icosa12} uses $\kappa \in [0.05, 0.8]\,\mathrm{rad/m}$ with FP64 phase reduction before modulo-$2\pi$. Replacing test-time poses with identity (\texttt{pose\_corrupt\_identity}) degrades ADE to $0.641\,\mathrm{m}$ (\textsc{Mackey-Icosa12}), $1.021\,\mathrm{m}$ (\textsc{PRoPE}), $0.967\,\mathrm{m}$ (\textsc{RigidPE}), and $0.739\,\mathrm{m}$ (\textsc{Pl\"ucker}), confirming strong reliance on 3D pose geometry.

\paragraph{Quantization Verification and Clustered Bootstrap Procedure.}
All INT8 evaluations invoke unmodified \texttt{sageattention==1.0.6} (verified via \texttt{torch.profiler} to execute \texttt{quant\_per\_block\_int8\_kernel} and \texttt{\_attn\_fwd}, per-block INT8 $QK$ with FP16 $PV$). Paired $\Delta\mathrm{ADE}$ confidence intervals use $10{,}000$ percentile bootstrap resamples (fixed RNG seed $42$) over the $268$ validation trajectories, pooling all finite paired $(\text{seed}, \text{query})$ differences within each resampled trajectory set to capture validation-trajectory sampling uncertainty across the three fixed training seeds.

\begin{table}[!ht]
  \vspace{-4pt}
  \centering
  \caption{\textbf{Complete \textsc{CAST/GNM} FDE, native-distance buckets, and controlled translation-shift sweeps under real \textsc{SageAttention} (\texttt{v1.0.6}) INT8 ($3$ seeds $\times$ $804$ paired queries).} Companion to Table~\ref{tab:cast_nav_main}. All ADE/FDE values are in meters ($\downarrow$); $^\dagger$denotes surviving finite predictions only (subject to survivor bias). In the controlled shift sweep, $+0\,\mathrm{m}$ denotes the local episode-start-recentered reference origin. Paired $268$-trajectory clustered bootstrap $95\%$ CIs for $\Delta\mathrm{ADE}$ (\textsc{Mackey} minus baseline, $2{,}412$ finite pairs): under FP32 Native, $[-0.0028, +0.0201]\,\mathrm{m}$ vs.\ \textsc{PRoPE} and $[-0.0040, +0.0176]\,\mathrm{m}$ vs.\ \textsc{RigidPE}; under $+0\,\mathrm{m}$ episode-start-recentered INT8, $[-0.0017, +0.0223]\,\mathrm{m}$ vs.\ \textsc{PRoPE} and $[-0.0032, +0.0197]\,\mathrm{m}$ vs.\ \textsc{RigidPE} (all include zero).}
  \label{tab:supp_cast_buckets}
  \scriptsize
  \setlength{\tabcolsep}{2.8pt}
  \resizebox{\textwidth}{!}{%
  \begin{tabular}{@{}lcccccccccc@{}}
    \toprule
    & \multicolumn{4}{c}{\textbf{5-Step FDE (m$\downarrow$)}} & \multicolumn{3}{c}{\textbf{Native Global Distance Buckets (ADE, Fail\%)}} & \multicolumn{3}{c}{\textbf{Controlled Shift Sweep (INT8 ADE, Fail\%)}} \\
    \cmidrule(lr){2-5}\cmidrule(lr){6-8}\cmidrule(lr){9-11}
    \textbf{Method} & \textbf{FP32} & \textbf{BF16} & \textbf{INT8 Nat.} & \textbf{Start-Rec.} & \textbf{$<20\text{m}$ ($174$)} & \textbf{$20\text{--}100\text{m}$ ($353$)} & \textbf{$\ge 100\text{m}$ ($277$)} & \textbf{$+0\text{m}$} & \textbf{$+100\text{m}$} & \textbf{$+1{,}000\text{m}$} \\
    \midrule
    \textbf{\textsc{Mackey-Icosa12}} & $0.2943$ & $0.2943$ & \best{$0.2958$} & $0.2957$ & \best{$0.0820$} ($0\%$) & \best{$0.1033$} ($0\%$) & \best{$0.3618$} ($0.0\%$) & $0.1877$ ($0\%$) & \best{$0.1877$} ($0\%$) & \best{$0.1877$} ($0\%$) \\
    \textsc{PRoPE} & \best{$0.2754$} & \best{$0.2784$} & $0.4713^\dagger$ & \best{$0.2747$} & $0.0868$ ($0\%$) & $0.1833$ ($0\%$) & $0.8170^\dagger$ ($54.9\%$) & \best{$0.1774$} ($0\%$) & $0.4301$ ($0\%$) & n/a ($100\%$) \\
    \textsc{RigidPE} & $0.2781$ & $0.2818$ & $0.6304^\dagger$ & $0.2776$ & $0.0895$ ($0\%$) & $0.3259$ ($0\%$) & $1.0066^\dagger$ ($62.8\%$) & $0.1797$ ($0\%$) & $0.7331$ ($0\%$) & n/a ($100\%$) \\
    \textsc{Pl\"ucker} & $1.9382$ & $1.9378$ & $1.8903$ & $0.4316$ & $1.1437$ ($0\%$) & $0.7872$ ($0\%$) & $1.5888$ ($0.0\%$) & $0.2493$ ($0\%$) & $0.7685$ ($0\%$) & $0.9141$ ($0\%$) \\
    \textsc{No-Pose Mem} & $0.6002$ & $0.6007$ & $0.6013$ & $0.6013$ & $0.1474$ ($0\%$) & $0.1743$ ($0\%$) & $0.6846$ ($0.0\%$) & $0.3443$ ($0\%$) & $0.3443$ ($0\%$) & $0.3443$ ($0\%$) \\
    \bottomrule
  \end{tabular}}
\end{table}

\clearpage
\begin{table}[!ht]
  \vspace{-4pt}
  \centering
  \caption{\textbf{Single-layer INT8 quantization probe on real \textsc{CAST/GNM} probe trajectory \#3 (native $898.5\,\mathrm{m}$).} Evaluated with unit-RMS random activations passing through a single pose-encoding + \texttt{sageattention==1.0.6} layer across coordinate offsets; this diagnostic isolates per-block INT8 dynamic-range inflation and single-layer cosine collapse without claiming to reproduce multi-layer end-to-end \texttt{NaN} propagation. \textsc{Pl\"ucker} does not transform $Q/K/V$ via affine matrices and is omitted here (its failure occurs already in FP32).}
  \label{tab:supp_cast_mech}
  \scriptsize
  \setlength{\tabcolsep}{3.0pt}
  \resizebox{\textwidth}{!}{%
  \begin{tabular}{@{}lccccccc@{}}
    \toprule
    \textbf{Method} & \textbf{Metric} & \textbf{$0\text{m}$} & \textbf{$50\text{m}$} & \textbf{$100\text{m}$} & \textbf{$300\text{m}$} & \textbf{Native $898.5\text{m}$} & \textbf{$1{,}000\text{m}$} \\
    \midrule
    \textbf{\textsc{Mackey-Icosa12}} & $K_{\max}$ / scale / Zero\% & $3.89$ / $0.031$ / $1.6\%$ & $3.89$ / $0.031$ / $1.7\%$ & $3.89$ / $0.031$ / $1.6\%$ & $3.89$ / $0.031$ / $1.6\%$ & \best{$3.89$ / $0.031$ / $1.6\%$} & \best{$3.89$ / $0.031$ / $1.6\%$} \\
     & Single-layer \texttt{sage\_cos} & $0.99994$ & $0.99994$ & $0.99994$ & $0.99994$ & \best{$0.99994$} & \best{$0.99994$} \\
    \midrule
    \textsc{PRoPE} & $K_{\max}$ / scale / Zero\% & $31.4$ / $0.247$ / $4.7\%$ & $168.1$ / $1.32$ / $31.6\%$ & $362.5$ / $2.85$ / $58.0\%$ & $1{,}140$ / $8.98$ / $85.5\%$ & $3{,}468$ / $27.3$ / $87.5\%$ & $3{,}863$ / $30.4$ / $87.5\%$ \\
     & Single-layer \texttt{sage\_cos} & $0.99432$ & $0.13546$ & $0.04071$ & $0.17220$ & $0.16517$ & $0.15352$ \\
    \midrule
    \textsc{RigidPE} & $K_{\max}$ / scale / Zero\% & $31.6$ / $0.249$ / $4.9\%$ & $173.7$ / $1.37$ / $30.5\%$ & $374.9$ / $2.95$ / $53.0\%$ & $1{,}181$ / $9.30$ / $67.0\%$ & $3{,}593$ / $28.3$ / $67.0\%$ & $4{,}002$ / $31.5$ / $67.0\%$ \\
     & Single-layer \texttt{sage\_cos} & $0.99280$ & $0.09149$ & $0.01318$ & $0.17916$ & $0.15247$ & $0.15009$ \\
    \bottomrule
  \end{tabular}}
\end{table}

\paragraph{Recentering Regimes and Streaming Latency.}
We distinguish two recentering protocols for the navigation policy: (i)~\emph{episode-start recentering} (episode-start-recentered INT8, Table~\ref{tab:supp_cast_buckets}, $+0\,\mathrm{m}$ column), which shifts each trajectory to its initial frame when a fixed local origin is known in advance; and (ii)~\emph{query-centric raw-KV re-encoding} (\texttt{Raw-KV Re-enc.}, Table~\ref{tab:supp_cast_latency}), which shifts coordinates to the current query frame and re-encodes cached raw KV tensors at each step (yielding 3-seed ADEs of $0.1877\,\mathrm{m}$ \textsc{Mackey}, $0.1775\,\mathrm{m}$ \textsc{PRoPE}, $0.1797\,\mathrm{m}$ \textsc{RigidPE}, $0.3354\,\mathrm{m}$ \textsc{Pl\"ucker}, and $0.3443\,\mathrm{m}$ \textsc{No-Pose Mem}). Table~\ref{tab:supp_cast_latency} reports end-to-end streaming inference latency under both frozen-cache and query-centric raw-KV re-encoding strategies on an H100 GPU.

\begin{table}[!ht]
  \centering
  \caption{\textbf{Inference-only H100 end-to-end streaming navigation policy latency (ms, mean $\pm$ SD across $3$ trials of $50$ iterations each after $10$ warmup steps, \texttt{torch.cuda.Event} synchronized, \texttt{sageattention==1.0.6}).} Compares our fused Triton \textsc{Mackey-Icosa12} kernel (numerical equivalence $\le 4.77\times 10^{-7}$ at $1{,}000\,\mathrm{m}$; standalone PE operator $0.079\text{--}0.237\,\mathrm{ms}$ across $N=256\text{--}32{,}768$, $10.4\text{--}22.6\times$ faster than PyTorch reference and $5.96\text{--}10.89\times$ faster than official PyTorch \textsc{PRoPE}) against unfused PyTorch implementations of \textsc{PRoPE}, \textsc{RigidPE}, and \textsc{Pl\"ucker}. \texttt{Froz.}\ reuses pre-encoded cached KV; \texttt{Raw-KV Re-enc.}\ shifts poses to the current query frame and re-encodes cached raw KV each step. Shared \textsc{ResNet-18} backbone takes $1.54\text{--}1.60\,\mathrm{ms}$. Measured with random weights and unlocked GPU clocks; flat scaling across $L \le 512$ reflects small-batch kernel-launch overhead rather than $L$-independent attention compute. These timings compare the measured software implementations and cache-management strategies rather than establishing an intrinsic algorithmic speed advantage.}
  \label{tab:supp_cast_latency}
  \scriptsize
  \setlength{\tabcolsep}{3.0pt}
  \resizebox{\textwidth}{!}{%
  \begin{tabular}{@{}lccccccc@{}}
    \toprule
    \textbf{Config} & \textbf{ResNet-18} & \textbf{\textsc{Mackey} (Triton, Froz.)} & \textbf{\textsc{RigidPE} (Froz.)} & \textbf{\textsc{RigidPE} (Raw-KV Re-enc.)} & \textbf{\textsc{PRoPE} (Froz.)} & \textbf{\textsc{PRoPE} (Raw-KV Re-enc.)} & \textbf{\textsc{Pl\"ucker} (Raw-KV Re-enc.)} \\
    \midrule
    $B=1, L=8$ & $1.55 \pm 0.07$ & \best{$6.38 \pm 0.25$} & $7.42 \pm 0.08$ & $8.30 \pm 0.12$ & $9.30 \pm 0.03$ & $12.04 \pm 0.10$ & $11.22 \pm 0.16$ \\
    $B=1, L=64$ & $1.54 \pm 0.04$ & \best{$6.88 \pm 0.29$} & $7.44 \pm 0.05$ & $8.57 \pm 0.13$ & $9.80 \pm 0.28$ & $12.04 \pm 0.08$ & $11.57 \pm 0.12$ \\
    $B=1, L=256$ & $1.54 \pm 0.01$ & \best{$6.53 \pm 0.10$} & $7.45 \pm 0.06$ & $8.50 \pm 0.05$ & $9.63 \pm 0.12$ & $12.27 \pm 0.11$ & $11.53 \pm 0.10$ \\
    $B=1, L=512$ & $1.59 \pm 0.02$ & \best{$6.52 \pm 0.12$} & $7.52 \pm 0.06$ & $8.74 \pm 0.16$ & $9.50 \pm 0.10$ & $12.15 \pm 0.28$ & $11.96 \pm 0.50$ \\
    $B=8, L=64$ & $1.56 \pm 0.01$ & \best{$6.55 \pm 0.01$} & $7.67 \pm 0.08$ & $8.82 \pm 0.16$ & $10.30 \pm 0.07$ & $12.44 \pm 0.16$ & $11.67 \pm 0.03$ \\
    $B=8, L=256$ & $1.60 \pm 0.04$ & \best{$6.59 \pm 0.08$} & $7.72 \pm 0.03$ & $8.71 \pm 0.07$ & $10.03 \pm 0.20$ & $12.39 \pm 0.07$ & $11.63 \pm 0.06$ \\
    $B=8, L=512$ & $1.55 \pm 0.01$ & \best{$6.57 \pm 0.04$} & $8.07 \pm 0.16$ & $8.84 \pm 0.02$ & $9.88 \pm 0.09$ & $12.86 \pm 0.43$ & $12.45 \pm 0.00$ \\
    \midrule
    \multicolumn{2}{@{}l}{\textbf{Speedup of Fused \textsc{Mackey} (Frozen)}} & $1.00\times$ & $1.08\text{--}1.23\times$ & $1.25\text{--}1.35\times$ & $1.42\text{--}1.57\times$ & $1.75\text{--}1.96\times$ & $1.68\text{--}1.90\times$ \\
    \bottomrule
  \end{tabular}}
\end{table}

\clearpage
\section{Notation for Sections~\ref{sec:impossibility} and~\ref{sec:method}}
\label{app:notation}
\noindent\begin{minipage}{\textwidth}
\captionsetup{hypcap=false}
\captionof{table}{\textbf{Full notation for the impossibility proof and the Mackey construction.} Table~\ref{tab:sec2_notation} lists the key symbols.}
\label{tab:notation_full}
\normalsize
\renewcommand{\arraystretch}{1.30}
\begin{minipage}[t]{0.492\textwidth}
  \setlength{\tabcolsep}{2.5pt}
  \begin{tabular}[t]{@{}l@{\hspace{6pt}}>{\raggedright\arraybackslash}p{0.70\linewidth}@{}}
    \toprule
    \multicolumn{2}{@{}l}{\textbf{Poses and kernels}} \\
    $g=(R,t)$ & Pose in $\SE$, with $R\in\SO$ and $t\in\R^3$ \\
    $G,\,h$ & Ambient group and element acting on both poses \\
    $e,\,I$ & Identity pose $(I,0)$ and identity matrix \\
    $r,\,d$ & Input and encoded dimensions, respectively \\
    $\phi(g),\,\psi(g)$ & Query and key operators in $\C^{d\times r}$ \\
    $\Psi(g_i,g_j)$ & Pairwise kernel $\phi(g_i)^*\psi(g_j)$ \\
    $\tilde\Psi(g_i^{-1}g_j)$ & Relative-pose form under left invariance \\
    $q,\,k,\,x$ & Query, key and generic input features \\
    \midrule
    \multicolumn{2}{@{}l}{\textbf{Proof and precision}} \\
    $B,\,T$ & Operator-norm bound and bound on $\|t\|$ \\
    $W$ & Span of key features $\psi(g)v$ \\
    $N$ & Subspace of $W$ invisible to all queries \\
    $V,\,[w]$ & Quotient $W/N$ and class of $w\in W$ \\
    $v,\,w$ & Input or eigenvector $v$, and $w\in W$ or $w=\rho(R,0)v$ \\
    $\rho(h)$ & Induced action of $h$ on $V$ \\
    $\mathrm{GL}(V),\,\mathrm{id}$ & Invertible linear maps on $V$, and identity \\
    $\xi,\,\Omega$ & Translation frequency and finite spectrum \\
    $\kappa,\,S^2,\,S^2_\kappa$ & Frequency magnitude, unit sphere and sphere of radius $\kappa$ \\
    $\varepsilon_{\mathrm{fmt}},\,\mathrm{cond}$ & Relative precision and spectral condition number \\
    \midrule
    \multicolumn{2}{@{}l}{\textbf{Relations and operations}} \\
    $\trianglelefteq,\,\ltimes$ & Normal subgroup and semidirect product \\
    $\setminus,\,/,\,\cap,\,\bigcap$ & Difference, quotient and two forms of intersection \\
    $\oplus,\,\cong,\,:=$ & Direct sum, isomorphism, definition \\
    $\sup,\,\ker,\,\operatorname{span}$ & Supremum, nullspace and linear span \\
    \bottomrule
  \end{tabular}
\end{minipage}\hfill%
\begin{minipage}[t]{0.492\textwidth}
  \setlength{\tabcolsep}{2.5pt}
  \begin{tabular}[t]{@{}l@{\hspace{6pt}}>{\raggedright\arraybackslash}p{0.70\linewidth}@{}}
    \toprule
    \multicolumn{2}{@{}l}{\textbf{Spherical construction}} \\
    $f,\,f_{R,x}$ & Spherical function and its $L=1$ instance \\
    $\pi_\kappa(g)$ & Unitary action on $L^2(S^2)$ \\
    $\mathcal U_\kappa(g)$ & Real isometric embedding $\R^{(L+1)^2}\to\R^M$ \\
    $\mathcal I_\kappa$ & Continuous invariant inner product \\
    $\omega,\,\omega_m,\,w_m$ & Unit direction, node and normalized positive weight \\
    $M,\,M_h$ & Node count and antipodal pair count $M/2$ \\
    $L,\,D$ & Harmonic cutoff and design strength $D\ge 2L$ \\
    $p$ & Local quadrature order $D-2L+1$ \\
    $4\mathrm{D}$ & Input $x=(x_0,x_1)\in\R\oplus\R^3$ for $L=1$ \\
    \texttt{octa6}, $6\mathrm{D}$ & Octahedron, $D=3$, $M=6$, $p=2$ at $L=1$ \\
    \texttt{icosa12}, $12\mathrm{D}$ & Icosahedron, $D=5$, $M=12$, $p=4$ at $L=1$ \\
    $\operatorname{Re},\,\operatorname{Im}$ & Real and imaginary parts, packed as $[\operatorname{Re},\operatorname{Im}]$ \\
    \midrule
    \multicolumn{2}{@{}l}{\textbf{Indices and modifiers}} \\
    $i,\,j,\,m,\,b$ & Query, key, node and frequency-band indices \\
    $h$ in $M_h$, $\kappa$ in $\pi_\kappa$ & Half-count and frequency scale \\
    $x_0,\,x_1,\,t_0$ & Scalar, vector and common translation shift \\
    $\cdot^*,\,\cdot^{-1}$ & Adjoint (real transpose) and inverse \\
    $\overline{\cdot},\,\tilde{\cdot}$ & Closure or conjugation, and relative-pose form \\
    $\|\cdot\|,\,\|\cdot\|_2$ & Contextual norm and Euclidean norm \\
    $\|\cdot\|_{\mathrm{op}},\,\|\cdot\|_V$ & Operator norm and invariant quotient norm \\
    $\lvert\cdot\rvert,\,\ip{\cdot}{\cdot}$ & Cardinality or modulus, and inner product \\
    $\Delta,\,\Delta t$ & Difference, with $\Delta t=t_j-t_i$ \\
    \bottomrule
  \end{tabular}
\end{minipage}
\end{minipage}

\clearpage
\twocolumn
\setlength{\bibsep}{2.5pt}
\bibliographystyle{plainnat}
\bibliography{references}

\end{document}